\documentclass[a4paper,fleqn]{cas-sc}

\renewcommand{\ttdefault}{lmtt}
\ExplSyntaxOn
\bool_gset_true:N \g_stm_nologo_bool
\ExplSyntaxOff

\usepackage[numbers,sort&compress]{natbib}
\usepackage{amsthm}
\usepackage{mathtools}
\usepackage[expansion=false]{microtype}
\usepackage{adjustbox}
\usepackage{algorithm}
\usepackage{placeins}

\usepackage{multirow}

\newtheoremstyle{spplain}{8pt}{8pt}{\itshape}{}{\bfseries}{.}{0.5em}{}
\newtheoremstyle{spremark}{8pt}{8pt}{\normalfont}{}{\bfseries}{.}{0.5em}{}
\theoremstyle{spplain}
\newtheorem{theorem}{Theorem}
\newtheorem{proposition}{Proposition}
\newtheorem{lemma}{Lemma}
\newtheorem{corollary}{Corollary}
\theoremstyle{spremark}
\newtheorem{remark}{Remark}

\providecommand{\R}{\mathbb{R}}
\providecommand{\E}{\mathbb{E}}
\providecommand{\I}{\mathcal{I}}

\providecommand{\dd}{\mathrm{d}}
\renewcommand{\dd}{\mathrm{d}}

\begin{document}

\shorttitle{Tail-Matched Neural Operators for L\'evy--Fokker--Planck Equations}
\shortauthors{H. H. Le, K.-A. Nguyen, and G. Lin}

\title[mode=title]{Tail-Matched Structure-Preserving Neural Operators for L\'evy--Fokker--Planck Equations}

\author[1]{Huy Hoang Le}[orcid=0009-0009-2138-5468]
\ead{lhhoang@powermore.vn}

\author[2]{Kim-Anh Nguyen}[orcid=0000-0002-0976-1987]
\cormark[1]
\ead{nkanh@dut.udn.vn}

\author[3]{Guang Lin}[orcid=0000-0003-3408-847X]
\cormark[1]
\ead{guanglin@purdue.edu}

\cortext[cor1]{Authors to whom any correspondence should be addressed.}

\affiliation[1]{organization={R\&D Department, PowerMore Ltd.}, city={Da Nang}, postcode={550000}, country={Vietnam}}
\affiliation[2]{organization={Department of Electrical Engineering, University of Science and Technology, the University of Danang}, city={Da Nang}, postcode={550000}, country={Vietnam}}
\affiliation[3]{organization={Department of Mathematics, Purdue University}, city={West Lafayette}, state={IN}, postcode={47907}, country={USA}}

\begin{abstract}
Learning probability-density operators for L\'evy--Fokker--Planck equations presents a fundamental challenge because probability conservation alone cannot ensure accurate tail representation, while conventional nonlocal residual estimators suffer from rapidly increasing relative variance in extreme regions. We develop a tail-matched structure-preserving neural operator framework that jointly addresses these limitations. We establish the asymptotic limitations of truncated and distributionally mismatched representations and construct complementary architectures combining stereographic compactification with analytical tail envelopes in low dimensions and index-matched mixture distributions with localized reversible transformations in higher dimensions. Both architectures preserve positivity, continuous whole-space normalization, and prescribed asymptotic decay. For physics-informed training, we derive a gauge-invariant logarithmic residual and establish spatially uniform relative-variance control for a dual-defensive multiple importance sampling estimator under explicit analytical conditions. Numerical experiments across linear, bistable, asymmetric, and multidimensional stochastic systems demonstrate improved tail fidelity, non-separable distributional accuracy, and generalization across unseen configurations. The learned operators further enable parameter calibration, directional rare-event estimation, and differentiable risk sensitivity analysis without retraining. These findings highlight the complementary roles of asymptotic structure, stable nonlocal estimation, and finite-radius learning in reliable stochastic inference.
\end{abstract}


\maketitle

\section{Introduction}
\label{sec:intro}

Confined stochastic dynamical systems driven simultaneously by Brownian diffusion and non-Gaussian L\'evy jumps govern superdiffusive particle transport~\cite{metzler2000random}, abrupt paleoclimate transitions~\cite{ditlevsen1999observation}, extreme structural excursions~\cite{chechkin2003bifurcation,gao2014mean}, and discontinuous asset returns~\cite{merton1976option,kou2002jump}. In each of these settings, rare excursions far from the modal core dominate escape rates and tail risk, yet pathwise Monte Carlo simulation must regenerate large ensembles of stochastic trajectories whenever drift parameters, jump laws, or initial distributions change~\cite{kanter1975stable,chambers1976simulating,cohen2007gaussian}. The deterministic L\'evy--Fokker--Planck equation avoids trajectory resampling by evolving the full probability density function directly over unbounded space and time~\cite{metzler2000random,jespersen1999levy}. Because jumps couple every state to arbitrarily distant regions, this conservation law forms a nonlocal partial integro-differential equation (PIDE) whose density decays algebraically under symmetric stable noise~\cite{chechkin2003bifurcation,chechkin2004steep} or as asymmetric exponentials under skewed compound jumps~\cite{kou2002jump}.

Classical finite-difference and quadrature schemes discretize this PIDE accurately for one fixed configuration~\cite{gao2014mean,cont2005finite}, and rational-basis spectral methods handle infinite intervals in low dimensions~\cite{boyd1987spectral}. Even so, grid-based solvers truncate unbounded domains or assemble dense jump-coupling matrices, scale poorly as dimension grows, and must be rerun from scratch whenever physical parameters or initial states shift. Neural operators address this repeated-query bottleneck by learning a single parametric map from admissible initial profiles and physical coefficients to the evolving solution at arbitrary space--time coordinates~\cite{chen1995universal,kovachki2023neural}. Whereas Fourier neural operators rely on uniform periodic grids over bounded boxes~\cite{li2021fourier,lu2022comprehensive}, the mesh-free Deep Operator Network (DeepONet) and its multi-input physics-informed extensions evaluate continuous coordinates directly from the governing equation without pre-simulated trajectory data~\cite{lu2021deeponet,jin2022mionet,karniadakis2021physics,moya2024conformalized}. Recent physics-informed and structure-aware surrogates extend this paradigm to stiff constrained dynamics~\cite{le2026stiffdae}, sparse-measurement graph operators~\cite{le2026pmu_gno}, transient forecasting~\cite{wang2026mambamoe}, and conformalized uncertainty quantification for stochastic partial differential equations~\cite{le2026resolvent}. For nonlocal density evolution, however, a reliable parametric operator must satisfy three coupled structural requirements simultaneously: strict positivity and unit probability mass over the whole unbounded space, exact matching of Chechkin--Klafter--Metzler (CKM) or skewed-exponential tail asymptotics~\cite{chechkin2003bifurcation,kou2002jump,chechkin2004steep}, and variance-controlled nonlocal jump evaluation in the far tail.

First-generation physics-informed neural networks (PINNs)~\cite{raissi2019pinn,pang2019fpinns} and soft-constrained operator extensions do not enforce these probability laws by construction. Soft-penalty architectures such as PI-DeepONet~\cite{wang2021pideeponet}, fPINN-DeepONet for multi-term time-fractional diffusion-wave equations~\cite{lu2026fpinndeeponet}, and asymptotic-preserving multi-input networks (AP-MIONet) for collisional kinetic limits~\cite{zhang2024apmionet} penalize negative outputs and finite-box integral errors alongside the differential residual. Gradient-flow and loss-landscape analyses of physics-informed training~\cite{wang2021understanding,rathore2024challenges} show that competing penalty terms induce conflicting gradient scales across regions of vastly different magnitude. In outer tails where probability density decays by several orders of magnitude, residual penalties lose leverage and predicted densities frequently turn negative, leak total mass, or collapse toward zero. Meanwhile, neural jump-diffusion solvers in quantitative finance approximate discounted option values instead of normalized probability densities~\cite{merton1976option,gonon2021deep,lu2024temporal}, while exponentiating a network output and normalizing inside a truncated box forces omitted exterior tail mass inward and severs long jumps across the boundary.

A second line of work enforces positivity or mitigates underflow for one fixed physical system through invertible transport maps or score equations, yet does not provide a general parametric operator across drift regimes and skewed jumps. Normalizing field flows~\cite{guo2022normalizing}, adaptive triangular flows such as KRnet and Fractional-KRnet~\cite{tang2022krnet,zeng2023frackrnet}, probability-flow dynamics~\cite{boffi2023probability}, and variational transport maps~\cite{han2025transport} preserve unit mass through exact volume-change factors or transport inference. These solvers nevertheless require retraining whenever drift stiffness, jump intensity, or initial conditions vary; in particular, Fractional-KRnet~\cite{zeng2023frackrnet} anchors heavy tails to a fixed Cauchy base that cannot adapt to arbitrary stability indices or steeper nonlinear confining potentials~\cite{chechkin2003bifurcation,chechkin2004steep}. Score-based and particle approaches, including Score-PINN~\cite{hu2025scorepinn}, Score-fPINN~\cite{hu2024scorefpinn}, and L\'evy Score Particle Flow~\cite{huang2026levyscore}, avoid pointwise density underflow by modeling logarithmic gradients or evolving deterministic interacting particles. However, Score-fPINN omits closed-form whole-space normalization constants and relies on symmetric fractional-Laplacian identities that break down for skewed Kou jumps~\cite{kou2002jump}, while particle methods evolve trajectories anew for each query.

Two Gaussian-based operator strategies preserve exact unit mass across varying inputs, yet both fail to reproduce heavy-tailed L\'evy asymptotics. Building on Gaussian-mixture Fokker--Planck approximations~\cite{chen2018efficient,xu2020solving}, a pseudo-analytical probability solution Gaussian mixture density (PAPS-GMD) operator evolves the weights, centers, and widths of finite normal components to guarantee unit mass. Extending Gaussian-base normalizing flows~\cite{grathwohl2019ffjord,papamakarios2021normalizing,liu2022neural}, a transition conditional normalizing flow (Transition-CNF) operator pushes a Gaussian base forward through smooth invertible layers. By the Lipschitz triangular tail theorem~\cite{jaini2020tails}, finite Gaussian sums and bounded-stretch transformations of light-tailed bases reshape the interior core freely, yet their outer wings still decay at least exponentially and structurally mispredict algebraic CKM tails. Data-driven marginal tail-adaptive flows~\cite{laszkiewicz2022marginal} estimate power laws from empirical samples instead of embedding analytical physical exponents directly from the governing PIDE without trajectory data.

Even when an operator guarantees positivity, whole-space unit mass, and matched tail decay by construction, physics-informed training still breaks down in the far tail without specialized residual and quadrature design. Squared pointwise density errors weight high-density peaks heavily while leaving rare-event wings with negligible gradient signal. Switching to logarithmic coordinates equalizes relative sensitivity across peaks and extreme tails, yet differentiating an unnormalized log-density introduces an unphysical time drift from the evolving normalization constant. A deeper statistical obstacle arises when evaluating the nonlocal jump integral at a distant tail query: drawing jump offsets from the jump measure alone rarely lands inside the high-density core, and any rare draw that reaches the core produces an unbounded density ratio whose Monte Carlo variance diverges rapidly with distance from the origin. Prescribing an asymptotic tail index resolves a foundational representation barrier, yet directional tail amplitudes, finite-radius transitions, nonlocal variance stability, and downstream rare-event accuracy must be handled together.

These coupled requirements motivate the unified structure-preserving (SP) operator family (SP-Levy-DeepONet and SP-Levy-Flow) developed in this work. In low dimensions, stereographic compactification~\cite{boyd1987spectral} maps unbounded space smoothly onto the open unit ball and pairs a bounded neural core with an analytical CKM or skewed-exponential tail envelope, which cancels the boundary Jacobian singularity and yields a nonsingular whole-space normalization integral. In higher dimensions where deterministic unit-ball grids grow prohibitively, SP-Levy-Flow warps a continuous mixture of Gaussian and heavy-tailed base components calibrated to the analytical tail exponent through center-localized reversible coupling layers~\cite{dinh2017realnvp}. For stable physics-informed training over the whole space, expectation-centered log-density time rates remove partition-function drift, small-jump splitting~\cite{cohen2007gaussian} absorbs unresolved short jumps into an effective diffusivity, and defensive multiple importance sampling (MIS)~\cite{owen2000safe} pairs local jump draws with shared core-density samples. Across Ornstein--Uhlenbeck, double-well bistable Duffing, asymmetric Kou, and coupled multi-dimensional oscillator suites, these operators reduce tail error and improve joint characteristic fidelity relative to heavy-tailed mixture and adaptive flow baselines while supporting single-pass parametric evaluation, frozen-operator parameter calibration, and bounded-weight rare-event sampling.

Our central thesis is that tail-matched probability representation, spatially uniform relative-variance control, and bounded-weight tail inference form a single coupled design problem. We organize the resulting theoretical and empirical developments into four contributions:
\begin{enumerate}
  \item We establish structural impossibility bounds showing why bounded-box normalization, sub-Gaussian mixtures or flows, and fixed-index heavy-tailed surrogates mispredict confining L\'evy--Fokker--Planck tails (Proposition~\ref{prop:impossibility}).
  \item We construct a dual-regime operator framework (Section~\ref{sec:arch}) combining stereographic unit-ball integration in low dimensions (SP-Levy-DeepONet) with center-localized heavy-tailed mixture coupling flows in higher dimensions (SP-Levy-Flow); both preserve strict positivity, whole-space normalization, and prescribed directional regular-variation or asymmetric exponential tail classes (Proposition~\ref{prop:arch_invariants}).
  \item We derive a gauge-invariant mean-centered log-PIDE residual (Proposition~\ref{prop:gauge}), prove unbiased differentiation of the frozen-proposal MIS estimator across parameter neighborhoods under stated dominance conditions (Lemma~\ref{lem:mis_grad}), and establish a singularity-split defensive MIS estimator for symmetric stable outer jumps with spatially uniform inverse-budget relative variance (Theorem~\ref{thm:mis}).
  \item We derive threshold-invariant angular excursion laws, fractional and higher-order severity moments, star-shaped limit-state reliability laws, and bounded-weight concentration guarantees (Corollaries~\ref{cor:mean_excess}--\ref{cor:star_shaped_reliability} and Proposition~\ref{prop:bounded_is}); we validate forward accuracy, amortized multi-query speedups, frozen-operator calibration, directional risk, and differentiable sensitivities across five benchmark suites (Section~\ref{sec:experiments}).
\end{enumerate}

The remainder of the paper is organized as follows. Section~\ref{sec:setup} formulates the parametric L\'evy--Fokker--Planck PIDE, reviews parametric operator-learning representations, and proves the structural failure modes of truncated and tail-mismatched surrogates. Section~\ref{sec:arch} develops the low-dimensional compactified Gibbs-DeepONet and high-dimensional mixture coupling flow. Section~\ref{sec:quadrature} derives the gauge-centered log-PIDE residual and bounded-variance MIS quadrature scheme. Section~\ref{sec:experiments} evaluates accuracy, conservation, amortized runtime, inverse calibration, and generative rare-event estimation across five benchmark suites, while Section~\ref{sec:ablations} examines ablation studies, scaling trade-offs, and broader implications. Section~\ref{sec:conclusions} concludes with the principal findings.

\section{Mathematical Setting and Structural Challenges}
\label{sec:setup}

\subsection{Parametric L\'evy--Fokker--Planck Dynamics}

To ground the density equation physically, consider a $d$-dimensional particle trajectory $X_t \in \R^d$ driven by deterministic restoring forces alongside Brownian and jump randomness. Over an infinitesimal step $\dd t$, its state increment $\dd X_t$ obeys
\begin{equation}
  \dd X_t = f(X_t; \theta)\,\dd t + \sqrt{D(\theta)}\,\dd W_t + \dd L_t^{(\alpha, \lambda)}, \qquad X_0 \sim p_0.
  \label{eq:sde}
\end{equation}
In Eq.~\eqref{eq:sde}, $\theta$ collects the physical drift and diffusion parameters, and $p_0$ specifies the initial probability density of $X_0$. The drift $f: \R^d \to \R^d$ acts as a confining restoring force: linear springs ($\gamma = 1$) take $f(x; \theta) = A(\theta)x$ for a Hurwitz matrix $A(\theta)$ whose eigenvalues all have negative real part. Nonlinear springs ($\gamma > 1$, including cubic $\gamma = 3$) obey $f(x; \theta) = -b\,\|x\|_2^{\gamma - 1}x + o(\|x\|_2^\gamma)$ ($b > 0$), allowing local double-well repulsion while pulling distant states inward. Finally, scalar diffusivity $D(\theta) > 0$ scales standard Brownian motion $W_t$, while $L_t^{(\alpha, \lambda)}$ introduces L\'evy jumps with rate $\lambda \ge 0$ and step-size measure $\nu(\dd y)$.

For symmetric $\alpha$-stable noise with stability index $\alpha \in (0, 2)$, jump sizes follow a power-law density $\nu(y) = C_{d,\alpha}\,\|y\|_2^{-(d+\alpha)}$ calibrated by the Riesz normalization factor (with Euler's Gamma function $\Gamma$)
\begin{equation}
  C_{d,\alpha} = \frac{2^\alpha\,\Gamma\big((d+\alpha)/2\big)\,\Gamma(1 + \alpha/2)\,\sin(\pi\alpha/2)}{\pi^{d/2 + 1}}.
  \label{eq:riesz_const}
\end{equation}
Smaller stability indices $\alpha$ produce more frequent long-range leaps; conversely, as $\alpha \to 2^-$, the factor $\sin(\pi\alpha/2)$ drives Eq.~\eqref{eq:riesz_const} to zero and smoothly recovers ordinary Gaussian diffusion.
Equation~\eqref{eq:riesz_const} defines the isotropic multivariate symmetric $\alpha$-stable jump kernel whose L\'evy--Khintchine characteristic exponent at Fourier frequency $\xi \in \R^d$ is $\Psi(\xi) = \lambda \|\xi\|_2^\alpha$, distinct from an axis-aligned separable sum $\sum_{i=1}^d |\xi_i|^\alpha$.
Physically, isotropic leaps couple all coordinates jointly whenever $d \ge 2$ and $\alpha < 2$, so the $d$-dimensional density cannot factor into independent marginal distributions.
Under linear drift $f(x) = a x$ ($a < 0$), the asymmetric 1D Kou double-exponential kernel~\cite{kou2002jump} introduces directional finite-rate jumps,
\begin{equation}
  \nu_{\mathrm{Kou}}(y) = p_{\mathrm{up}}\,\eta_+\,e^{-\eta_+ y}\,\mathbf{1}_{\{y > 0\}} + (1 - p_{\mathrm{up}})\,\eta_-\,e^{\eta_- y}\,\mathbf{1}_{\{y < 0\}}.
  \label{eq:kou_measure}
\end{equation}
In Eq.~\eqref{eq:kou_measure}, $p_{\mathrm{up}} \in (0, 1)$ gives the upward jump fraction, and $\eta_+, \eta_- > 0$ set the right and left decay rates ($\eta_+ > 1$ when finite exponential moments $\E[e^Y] < \infty$ are required~\cite{kou2002jump}). Here $\mathbf{1}_{\{\cdot\}}$ equals $1$ when its condition holds and $0$ otherwise.

Given $\Phi = (p_0, \theta, \alpha, \lambda)$ and horizon $T > 0$, the ensemble density $p(x, t; \Phi)$ on $\R^d \times (0, T]$ satisfies the forward L\'evy--Fokker--Planck PIDE~\cite{jespersen1999levy},
\begin{equation}
  \partial_t p = -\nabla_x \cdot (f p) + \frac{1}{2}D\,\Delta_x p + \I_{\nu}[p], \qquad p(x, 0) = p_0(x).
  \label{eq:lfp_pide}
\end{equation}
On the right-hand side of Eq.~\eqref{eq:lfp_pide}, $-\nabla_x \cdot (fp)$ sweeps probability along the drift $f$ and $(1/2)D\Delta_x p$ spreads it smoothly through diffusion.
The third term is the nonlocal jump operator, which balances arrivals from $x - y$ against departures at $x$ via
\begin{equation}
  \I_{\nu}[p](x, t) = \lambda \int_{\R^d \setminus \{0\}} \Big[p(x - y, t) - p(x, t) + \mathbf{1}_{\{\|y\|_2 \le 1\}}\,y \cdot \nabla_x p(x, t)\Big]\,\nu(\dd y).
  \label{eq:nonlocal_op}
\end{equation}
Inside Eq.~\eqref{eq:nonlocal_op}, the indicator compensator $\mathbf{1}_{\{\|y\|_2 \le 1\}}\,y \cdot \nabla_x p(x, t)$ provides first-order Taylor cancellation near $y = 0$ and reduces the integrand to $\mathcal{O}(\|y\|_2^2)$, which remains integrable over $\|y\|_2 \le 1$ for infinite-activity jumps with $\alpha \in [1, 2)$.
Whenever $\nu(-y) = \nu(y)$, opposite shifts $x - y$ and $x + y$ carry equal weight. This odd compensator therefore integrates to zero over every annulus $\varepsilon < \|y\|_2 \le 1$ (and as a Cauchy principal value at $y = 0$ when $\alpha \ge 1$), so Eq.~\eqref{eq:nonlocal_op} introduces zero net drift.
Conversely, finite-activity compound Poisson kernels such as Eq.~\eqref{eq:kou_measure} satisfy $\int_{\R\setminus\{0\}} \nu_{\mathrm{Kou}}(\dd y) = 1 < \infty$ and require no small-jump compensator, so the gradient term is omitted.
The nonlocal jump operator couples every query point $x$ directly to high-density regions across $\R^d$. Balancing outward jumps against confining drift produces analytical tail asymptotics: stronger confinement steepens algebraic decay under symmetric stable forcing, whereas asymmetric Kou jumps induce distinct directional exponential rates. Under confining forces of degree $\gamma \ge 1$ with $\alpha \in (0, 2)$ and $\lambda > 0$, CKM asymptotics~\cite{chechkin2003bifurcation,chechkin2004steep} govern the far field whenever $p_0$ lies in the sub-CKM tail class
\[
  \mathcal{P}_\kappa := \left\{p_0 \in L^1(\R^d) : p_0 \ge 0,\ \int_{\R^d} p_0\,\dd x = 1,\ \sup_{x \in \R^d} \big(1 + \|x\|_2^{d+\kappa}\big)p_0(x) < \infty\right\}.
\]
For every $t > 0$, the solution then exhibits algebraic tail decay with exponent $\kappa = \alpha + \gamma - 1$,
\begin{equation}
  p(x, t) = \Theta\big(\|x\|_2^{-(d + \alpha + \gamma - 1)}\big), \qquad \|x\|_2 \to \infty.
  \label{eq:ckm_law}
\end{equation}
Radial flux balance extends Eq.~\eqref{eq:ckm_law} to isotropic radial confinement in $d \ge 2$, steepening decay from $\kappa = \alpha$ in linear Ornstein--Uhlenbeck (OU) drift ($\gamma = 1$) to $\kappa = \alpha + 2$ under quartic Duffing confinement ($\gamma = 3$).

\begin{remark}[Heavy-Tailed Initial Conditions Outside $\mathcal{P}_\kappa$]
\label{rem:ic_tail}
When an initial profile violates $\mathcal{P}_\kappa$ by decaying algebraically as $p_0(x) = \Theta(\|x\|_2^{-(d+\beta_0)})$ with $\beta_0 > 0$, linear drift $f(x) = A x$ preserves the initial heavy tail as a damped pushforward $e^{tA} X_0$ independent of future L\'evy increments over $[0, t]$.
Multiplying the initial and transition characteristic functions $\phi_0(e^{tA^\top}\xi)\,\exp(-\Psi_t(\xi))$ yields the total asymptotic exponent $\kappa_{\mathrm{eff}} = \min(\beta_0, \alpha)$ for all finite $t > 0$, because the heavier wing dominates Fourier regularity near $\xi = 0$.
By contrast, under superlinear radial confinement ($\dot{r} = -b\,r^\gamma$ with $\gamma > 1$), arbitrarily distant initial states contract inside the radius $R(t) \lesssim ((\gamma - 1)bt)^{-1/(\gamma - 1)}$ in finite time, restoring $\kappa = \alpha + \gamma - 1$ instantaneously for $t > 0$.
Therefore, our framework assigns the static asymptotic tail index via the piecewise rule
\[
  \kappa_{\mathrm{eff}} =
  \begin{cases}
    \min(\beta_0, \alpha), & \gamma = 1 \text{ (linear drift, Section~\ref{subsec:bench0})}, \\
    \alpha + \gamma - 1, & \gamma > 1 \text{ (superlinear confinement, } t > 0\text{)}.
  \end{cases}
\]
\end{remark}

\subsection{Learning the Probability Evolution Operator}

\begin{figure}[pos=!t]
  \centering
  \includegraphics[width=\linewidth]{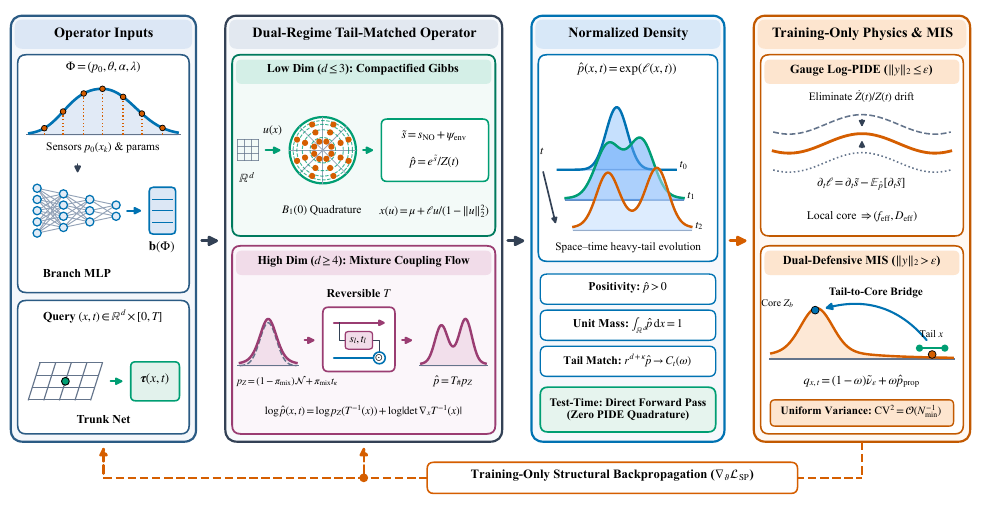}
  \caption{Dual-regime SP-Levy-DeepONet ($d \le 3$, gauge-centered log-PIDE) and SP-Levy-Flow ($d \ge 4$, direct normalized log-PIDE) with training-only nonlocal MIS quadrature.}
  \label{fig:architecture}
\end{figure}

We approximate the solution operator $\Phi = (p_0, \theta, \alpha, \lambda) \mapsto p(\cdot, \cdot; \Phi)$ while enforcing positivity, whole-space normalization, and asymptotic decay across varying parameters and initial states~\cite{chen1995universal,lu2021deeponet,jin2022mionet}. Figure~\ref{fig:architecture} contrasts our dual-regime pipelines and separates offline nonlocal MIS quadrature from single-pass inference. In low dimensions, DeepONet combines branch features $\mathbf{b}(\Phi; \vartheta) \in \R^r$ (encoding $m$ initial-density sensors and physical parameters, or $(p_{\mathrm{up}}, \eta_+, \eta_-)$ under Kou jumps) with coordinate trunk functions $\boldsymbol{\tau}(x, t; \vartheta) \in \R^r$ via
\[
  s_{\mathrm{NO}}(x, t; \Phi) = \sum_{k=1}^r b_k(\Phi; \vartheta)\,\tau_k(x, t; \vartheta).
\]
Here $\vartheta$ denotes trainable weights, while $\theta$ collects the drift and diffusion parameters inside $\Phi$. Because unconstrained $s_{\mathrm{NO}}$ violates positivity and conservation, we first establish why bounded-box normalization and standard generative pushforwards fail structurally in the tails before designing tail-matched operators in Section~\ref{sec:arch}.

\subsection{Asymptotic Limitations of Density Representations}

Before presenting our dual-regime design, we formalize why bounded-box normalization and two restricted surrogate classes fail under heavy-tailed or skewed jumps.
Intuitively, (i)~box normalization forces omitted tail mass back into the interior, (ii)~Gaussian mixtures and bi-Lipschitz Gaussian flows remain exponentially light-tailed, and (iii)~fixed-index Cauchy flows lock onto one power law regardless of the true exponent.
In the statement below, $T_\# q$ denotes the pushforward of a base density $q$ through an invertible map $T$ whose forward and inverse stretch factors are uniformly bounded by $L_T < \infty$. Transformations with unbounded asymptotic stretch lie outside this class.
Throughout these asymptotic comparisons, a relative error $|\hat{p} - p|/p \to 1$ indicates complete tail underprediction, whereas a diverging ratio $\hat{p}/p \to \infty$ signals unbounded overprediction.
Proposition~\ref{prop:impossibility} makes these structural limitations precise.

\begin{proposition}[Structural Mass and Tail Failure of Truncated, Sub-Gaussian, and Fixed-Exponent Surrogates]
\label{prop:impossibility}
Fix $t > 0$ and let $p(\cdot, t) > 0$ solve Eq.~\eqref{eq:lfp_pide} with $\lambda > 0$, assuming $p_0 \in \mathcal{P}_\kappa$ under $\alpha$-stable noise or faster-than-$\exp(-\max(\eta_+, \eta_-)|x|)$ initial decay under the Kou law in Eq.~\eqref{eq:kou_measure}.
\begin{enumerate}
  \item[(i)] Let $\hat{p}_{\mathrm{box}}(x, t) = \mathbf{1}_{[-L, L]^d}(x)\,e^{\tilde{s}(x, t)} / \int_{[-L,L]^d} e^{\tilde{s}(x', t)}\,\dd x'$ be any density with real-valued log-potential $\tilde{s}$ normalized on a bounded box $[-L, L]^d$ with $L > 0$. Under $\alpha$-stable noise obeying Eq.~\eqref{eq:ckm_law} with exponent $\kappa = \alpha + \gamma - 1$, the omitted exterior mass $p_{\mathrm{ext}}(t) = \int_{\R^d \setminus [-L,L]^d} p(x,t)\,\dd x > 0$ satisfies $p_{\mathrm{ext}}(t) = \Theta(L^{-\kappa})$ as $L \to \infty$, forcing
  \[
    \int_{[-L,L]^d}\big(\hat{p}_{\mathrm{box}} - p\big)\,\dd x = p_{\mathrm{ext}}(t) > 0, \qquad
    \frac{|\hat{p}_{\mathrm{box}}(x, t) - p(x, t)|}{p(x, t)} = 1 \quad \big(x \notin [-L, L]^d\big),
  \]
  while matching $p$ up to proportionality inside $[-L, L]^d$ inflates interior density uniformly by $\hat{p}_{\mathrm{box}}(x, t)/p(x, t) = (1 - p_{\mathrm{ext}}(t))^{-1} > 1$.
  \item[(ii)] Consider any normalized Gaussian mixture $\hat{p}_{\mathrm{GMD}}(x, t) = \sum_{m=1}^{M_{\mathrm{comp}}} w_m \mathcal{N}(x; \mu_m, \Sigma_m)$ with weights $w_m \ge 0$ summing to $\sum_m w_m = 1$ and covariances $\Sigma_m \succ 0$ (PAPS-GMD~\cite{chen2018efficient,xu2020solving}), or any $C^1$ and $L_T$-bi-Lipschitz Gaussian flow $\hat{p}_{\mathrm{CNF}} = T_\# \mathcal{N}(0, I_d)$ (Transition-CNF~\cite{papamakarios2021normalizing,liu2022neural}). Both surrogates force $|\hat{p} - p|/p \to 1$ as $\|x\|_2 \to \infty$ under any $\alpha$-stable (Eq.~\eqref{eq:ckm_law}) or Kou (Eq.~\eqref{eq:kou_measure}) jump process.
  \item[(iii)] Let $\hat{p}_{\mathrm{FKR}} = T_\# t_{\nu_{\mathrm{df}}}$ be any $C^1$ and $L_T$-bi-Lipschitz flow pushing forward a fixed Student-$t_{\nu_{\mathrm{df}}}$ base (Fractional-KRnet~\cite{zeng2023frackrnet} with $\nu_{\mathrm{df}} = 1$). Then $\hat{p}_{\mathrm{FKR}}(x, t) = \Theta(\|x\|_2^{-(d+\nu_{\mathrm{df}})})$ everywhere as $\|x\|_2 \to \infty$, which gives $\hat{p}_{\mathrm{FKR}}/p \to \infty$ for every $\nu_{\mathrm{df}} > 0$ under the Kou law in Eq.~\eqref{eq:kou_measure}, while under Eq.~\eqref{eq:ckm_law} with $\kappa \neq \nu_{\mathrm{df}}$,
  \[
    \frac{\hat{p}_{\mathrm{FKR}}(x, t)}{p(x, t)} \to \infty \quad (\nu_{\mathrm{df}} < \kappa), \qquad
    \frac{|\hat{p}_{\mathrm{FKR}}(x, t) - p(x, t)|}{p(x, t)} \to 1 \quad (\nu_{\mathrm{df}} > \kappa).
  \]
\end{enumerate}
\end{proposition}

\begin{proof}[Proof sketch]
Domain truncation pushes omitted exterior mass $p_{\mathrm{ext}}(t) = \Theta(L^{-\kappa})$ inward over $[-L, L]^d$ while setting $\hat{p}_{\mathrm{box}} = 0$ outside. Finite Gaussian mixtures retain quadratic-exponential upper decay, and any continuously differentiable $L_T$-bi-Lipschitz map preserves the asymptotic class of its base distribution via $L_T^{-1}\|x - T(0)\|_2 \le \|T^{-1}(x)\|_2 \le L_T\|x - T(0)\|_2$ and bounded Jacobians~\cite{jaini2020tails}. Because Kou OU densities decay strictly slower than quadratic exponentials ($c_1 e^{-c_2 |x|} \le p(x,t) = \mathcal{O}(e^{-\tilde{\eta}|x|})$, derived in Appendix~\ref{app:envelopes}), both light-tailed and fixed-index heavy-tailed surrogates diverge asymptotically from Eqs.~\eqref{eq:ckm_law} and~\eqref{eq:kou_measure}. Complete proof details appear in Appendix~\ref{sec:S1_1}.
\end{proof}

Proposition~\ref{prop:impossibility} identifies structural tail errors that persist within mismatched representation classes regardless of network capacity or optimization accuracy. Accurate heavy-tailed surrogates must therefore embed the asymptotic decay of the governing PIDE directly into the approximation space.

\section{Tail-Matched Structure-Preserving Representations}
\label{sec:arch}

We construct complementary probability representations for low-dimensional ($d \le 3$, Architecture~A, Section~\ref{subsec:archA}) and higher-dimensional ($d \ge 4$, Architecture~B, Section~\ref{subsec:archB}) spaces and establish unified structural invariants in Section~\ref{subsec:unified_guarantees}. Both constructions separate prescribed asymptotic decay from probability structure learned at finite radii.

\subsection{Compactified Probability Representations}
\label{subsec:archA}

Architecture~A combines stereographic compactification, an analytical tail envelope, and unit-ball quadrature.

\subsubsection{Whole-Space Stereographic Compactification}

Using the shifted coordinate $\tilde{r} = (x - \mu(\Phi, t)) / \ell_s$ around the distribution center $\mu(\Phi, t)$ with scale $\ell_s > 0$, Boyd's Euclidean ball compactification~\cite{boyd1987spectral} maps $\R^d$ bijectively onto the open unit ball $B_1(0) = \{u \in \R^d : \|u\|_2 < 1\}$ via
\begin{equation}
  u(x) = \frac{2\,\tilde{r}}{1 + \sqrt{1 + 4\|\tilde{r}\|_2^2}}, \qquad x(u) = \mu(\Phi, t) + \frac{\ell_s\,u}{1 - \|u\|_2^2}.
  \label{eq:stereo_map}
\end{equation}
Its Jacobian is strictly positive, $|\det(\partial x / \partial u)| = \ell_s^d\,(1 + \|u\|_2^2)(1 - \|u\|_2^2)^{-(d+1)}$ (derived in Appendix~\ref{app:stereo_jac}).

\subsubsection{Asymptotic Tail Envelope and Boundary-Gated Residual}

Under the Gibbs--Boltzmann representation $\hat{p} = e^{\tilde{s}}/Z$ with $\tilde{s}(x, t; \Phi) = s_{\mathrm{NO}}(u(x), t; \Phi) + \psi_{\mathrm{env}}(x, t; \Phi)$, the analytical envelope $\psi_{\mathrm{env}}$ fixes far-field decay from physics while the bounded residual $s_{\mathrm{NO}}$ captures modal structure and transition barriers. With transition radius $r_{\mathrm{tail}} = \|x - \mu\|_2 / \ell_{\mathrm{tail}}(\Phi, t)$ and sharpness $m_{\mathrm{tr}} \in \{2, 4\}$ ($2$ for linear OU, $4$ for quartic Duffing), the symmetric $\alpha$-stable envelope reads
\begin{equation}
  \exp\big(\psi_{\mathrm{env}}(x, t; \Phi)\big) = \exp\big(-E_{\mathrm{core}}(\tilde{r}, t; \Phi)\big) + \pi_{\mathrm{tail}}(\Phi, t)\,\big(1 + r_{\mathrm{tail}}^{m_{\mathrm{tr}}}\big)^{-(d + \kappa)/m_{\mathrm{tr}}}.
  \label{eq:ckm_envelope}
\end{equation}
This envelope pairs a quadratic or quartic confining potential $E_{\mathrm{core}}(\tilde{r})$ with a tail amplitude $\pi_{\mathrm{tail}}(\Phi, t) \ge 0$ gated to vanish when $\alpha = 2$ or $\lambda = 0$. Asymmetric Kou models replace the power-law tail with unequal left and right exponential wings in Eq.~\eqref{eq:kou_env_full} (pre-conditioning, stabilization constants, and Kou bounds in Appendix~\ref{app:envelopes}).

Two-stream branch encoding~\cite{jin2022mionet} separates $64$-sensor initial-density features $\mathbf{b}_{p_0}(p_0)$ (plus explicit $\beta_0$ conditioning via Remark~\ref{rem:ic_tail} to prevent central-window sensor aliasing) from parameter features $\mathbf{b}_{\mathrm{par}}(\theta, \alpha, \lambda)$. A causal time gate $g_{\mathrm{time}}(t) = 1 - e^{-3.5t}$ combines both streams via $\mathbf{b}_{\mathrm{eff}} = \mathbf{b}_{p_0} + g_{\mathrm{time}}(t)(\mathbf{b}_{\mathrm{par}} + \mathbf{b}_{p_0} \odot \mathbf{b}_{\mathrm{par}} + \Delta\mathbf{b}(\Phi, t))$. Multiplying by a quartic boundary gate near $\|u\|_2 = 1$ with cap $s_{\mathrm{bound}} > 0$ yields
\begin{equation}
  s_{\mathrm{NO}}(u, t; \Phi) = \frac{(1 - \|u\|_2^2)^4}{1 + 0.04\,\mathbf{1}_{\{\gamma \ge 3\}}\|x - \mu\|_2^4/\ell_s^4}\,s_{\mathrm{bound}}\,\tanh\left(\frac{\langle \mathbf{b}_{\mathrm{eff}}(\Phi, t), \boldsymbol{\tau}(u, t)\rangle}{s_{\mathrm{bound}}}\right).
  \label{eq:sno_gate}
\end{equation}
This gate drives $s_{\mathrm{NO}} \to 0$ at infinity so learned interior adjustments cannot alter the asymptotic law of Eq.~\eqref{eq:ckm_envelope}.

\subsubsection{Analytically Regularized Whole-Space Normalization}

Changing variables onto $B_1(0)$ via Eq.~\eqref{eq:stereo_map} expresses whole-space normalization without domain truncation as
\begin{equation}
  Z(t; \Phi) = \int_{\R^d} e^{\tilde{s}(x, t; \Phi)}\,\dd x = \int_{B_1(0)} \exp\big(s_{\mathrm{NO}}(u, t; \Phi) + \psi_{\mathrm{env}}(x(u), t; \Phi)\big)\,\ell_s^d \frac{1 + \|u\|_2^2}{(1 - \|u\|_2^2)^{d+1}}\,\dd u.
  \label{eq:exact_z}
\end{equation}
Inside Eq.~\eqref{eq:exact_z}, the CKM factor contributes $(1 - \|u\|_2^2)^{d+\kappa}$ and cancels the $(1 - \|u\|_2^2)^{-(d+1)}$ Jacobian singularity identically (Appendix~\ref{app:stereo_jac}). The remaining integrand equals $(1 - \|u\|_2^2)^{\kappa - 1}$ times a strictly positive smooth factor on $\overline{B_1(0)}$. Composite Gauss--Legendre rules ($d = 1$) and polar quadrature ($d = 2$) compute $Z_Q(t; \Phi)$ in one pass, converging algebraically for non-integer $\kappa \ge 1$ and handling monotonic endpoint singularities for $\kappa \in (0, 1)$ (quadrature convergence audited in Appendix~\ref{sec:S5}).

\subsection{Reversible Tail-Matched Probability Transformations}
\label{subsec:archB}

Architecture~B pairs an index-matched Gaussian--Student-$t$ base with core-localized coupling layers.

\subsubsection{Index-Matched Gaussian and Student-\texorpdfstring{$t$}{t} Base Distribution}

Beyond three dimensions, tensor-product quadratures on $B_1(0)$ scale as $\mathcal{O}(Q^d)$. Architecture~B therefore constructs an invertible map $x = T_{\psi(\Phi, t)}(z)$ from an index-matched base distribution whose change-of-variables Jacobian normalizes densities identically over $\R^d$~\cite{dinh2017realnvp}. Matching Eq.~\eqref{eq:ckm_law}, the base blends an isotropic Gaussian core with a Student-$t_{\nu_{\mathrm{df}}}$ distribution of degrees of freedom $\nu_{\mathrm{df}}(\Phi) = \alpha + \gamma - 1$,
\begin{equation}
  p_Z(z; \Phi, t) = (1 - \pi_{\mathrm{mix}}(\Phi, t))\,\mathcal{N}(z; 0, I_d) + \pi_{\mathrm{mix}}(\Phi, t)\,\frac{\Gamma\big((d+\nu_{\mathrm{df}})/2\big)}{\Gamma(\nu_{\mathrm{df}}/2)\,(\pi\nu_{\mathrm{df}})^{d/2}}\left(1 + \frac{\|z\|_2^2}{\nu_{\mathrm{df}}}\right)^{-(d+\nu_{\mathrm{df}})/2}.
  \label{eq:mixture_base}
\end{equation}
Here $\pi_{\mathrm{mix}}(\Phi, 0) = 0$ at $t = 0$, while $\pi_{\mathrm{mix}} \in (0, 0.95)$ for $t > 0$ whenever $\alpha \in (0, 2)$ and $\lambda > 0$; Gaussian decay is recovered continuously as $\alpha \to 2^-$ or $\lambda \to 0$. An invertible Fourier mode-scaling layer under linear ring drift ($\gamma = 1$) equalizes eigenmode jump spreads prior to outer affine scaling $x = \mu_t(\Phi) + \sigma_t(\Phi) \odot \tilde{y}$ (Appendix~\ref{app:circulant_twin}).

\subsubsection{Core-Localized Reversible Coupling Layers}

Across $l = 1, \dots, L_{\mathrm{flow}}$ alternating split layers $z = (z_A, z_B)$ conditioned on the branch--time context $c_{\Phi, t}$, each coupling block leaves $z_A$ fixed and updates $z_B$ via
\begin{equation}
  y_{A} = z_{A}, \qquad y_{B} = z_{B} \odot \exp\big(g_{\mathrm{rad}}(z_A)\,s_l(\tilde{z}_A, c_{\Phi,t})\big) + g_{\mathrm{rad}}(z_A)\,t_l(\tilde{z}_A, c_{\Phi,t}).
  \label{eq:coupling_block}
\end{equation}
Each block uses bounded features $\tilde{z}_A = 4\tanh(z_A/4)$, radial cutoff $g_{\mathrm{rad}}(z_A) = (1 + (\|z_A\|_2/4)^6)^{-1}$, and time-gated bounds $|s_{l,j}| \le 0.55\tanh(2.5t)$ and $|t_{l,j}| \le 2.0\tanh(2.5t)$ (details in Appendix~\ref{sec:S4}). At $t = 0$, vanishing time gates and $\pi_{\mathrm{mix}} = 0$ enforce $p_0 = \mathcal{N}(m_0, \operatorname{diag}(s_0^2))$ identically. As $\|z_A\|_2 \to \infty$, the gate $g_{\mathrm{rad}} \to 0$ restores an identity tail map. Combining the coupling, Fourier scaling, and affine determinants yields the normalized density
\begin{equation}
  \log \hat{p}(x, t; \Phi) = \log p_Z\big(T^{-1}(x); \Phi, t\big) + \log \left|\det \nabla_x T^{-1}(x)\right|.
  \label{eq:flow_log_prob}
\end{equation}
Thus the mixture base fixes the asymptotic tail index, the outer transformations govern directional amplitudes along generic rays, and localized coupling layers resolve finite-radius nonlinear dependence without corrupting far-field decay.

\subsection{Structural Properties and Asymptotic Behavior}
\label{subsec:unified_guarantees}

Both architectures enforce positivity, continuous whole-space mass conservation, and directional regular variation of index $-(d + \kappa)$, separating prescribed asymptotics from finite-radius modal learning (summarized in Table~\ref{tab:arch_compare}).

\begin{proposition}[Structural Invariants and Directional Regular Variation]
\label{prop:arch_invariants}
Under both Architecture~A ($\hat{p} = e^{\tilde{s}}/Z$) and Architecture~B ($\hat{p}(x, t) = p_Z(T^{-1}(x))|\det \nabla_x T^{-1}(x)|$), two structural guarantees hold when $p_0 \in \mathcal{P}_\kappa$ (with Architecture~A also covering heavy-tailed initial profiles via the linear-drift rule $\kappa_{\mathrm{eff}} = \min(\beta_0, \alpha)$ in Remark~\ref{rem:ic_tail}, and Architecture~B anchored at Gaussian $p_0 = \mathcal{N}(m_0, \operatorname{diag}(s_0^2))$).
\begin{enumerate}
  \item[(i)] Positivity $\hat{p}(x, t; \Phi) > 0$ holds everywhere on $\R^d \times [0, T]$, and in the continuous limit $\int_{\R^d}\hat{p}(x, t; \Phi)\,\dd x = 1$ identically without domain truncation. Numerically, Architecture~B enforces whole-space unit mass to machine roundoff via exact triangular Jacobians, whereas replacing $Z(t)$ in Architecture~A with a $Q$-node composite Gauss--Legendre quadrature $Z_Q(t)$ yields finite mass and error
  \[
    \left|\int_{\R^d}\hat{p}_Q\,\dd x - 1\right| = \left|\frac{Z(t)}{Z_Q(t)} - 1\right| = \mathcal{E}_{\mathrm{quad}}(Q) \to 0
  \]
  under composite panel refinement, since the canceled integrand is continuous on $\overline{B_1(0)}$ for $\kappa \ge 1$ and integrable with a monotonic endpoint singularity for $\kappa \in (0, 1)$.
  \item[(ii)] For fixed $t > 0$ with $\alpha \in (0, 2)$ and $\lambda > 0$ ($\kappa = \alpha + \gamma - 1$), both architectures exhibit directional regular variation of index $-(d + \kappa)$: there exist constants $0 < C_{\min} \le C_{\max} < \infty$ (depending on $\Phi, t$) and an angular limit function $C_t(\cdot; \Phi) : \mathbb{S}^{d-1} \to [C_{\min}, C_{\max}]$ on the unit sphere $\mathbb{S}^{d-1} := \{\omega \in \R^d : \|\omega\|_2 = 1\}$ such that
  \begin{equation}
    \lim_{r \to \infty} r^{d+\kappa}\hat{p}(r\omega, t; \Phi) = C_t(\omega; \Phi) \qquad (\omega \in \mathbb{S}^{d-1}),
    \label{eq:dir_rv}
  \end{equation}
  together with the uniform large-radius envelope $C_{\min} \le r^{d+\kappa}\hat{p}(r\omega, t; \Phi) \le C_{\max}$ across all $\omega \in \mathbb{S}^{d-1}$. Specifically, Architecture~A attains Eq.~\eqref{eq:dir_rv} uniformly over $\mathbb{S}^{d-1}$ with $C_t(\omega; \Phi) = \pi_{\mathrm{tail}}(\Phi, t)\,\ell_{\mathrm{tail}}(\Phi, t)^{d+\kappa}/Z(t; \Phi)$ (replacing $Z$ by $Z_Q$ for discrete normalization), while Architecture~B attains Eq.~\eqref{eq:dir_rv} along every ray $\omega \in \mathbb{S}^{d-1}$. As $\alpha \to 2^-$ or $\lambda \to 0$, the heavy-tailed mixture weight vanishes continuously and the zero-weight limit recovers light-tailed behavior; in 1D under the asymmetric Kou envelope in Eq.~\eqref{eq:kou_env_full} (Appendix~\ref{app:envelopes}) with $\lambda > 0$, Architecture~A preserves unit-ball integrability with directional logarithmic slopes $\lim_{x \to \pm\infty} |x|^{-1}\log\hat{p}(x, t; \Phi) = -\eta_\pm$.
\end{enumerate}
\end{proposition}

\begin{proof}
We establish whole-space probability structure first and then derive the exact ray-wise asymptotic limits for both regimes.
\begin{enumerate}
  \item[(i)] In Architecture~A, $\hat{p}_Q = \exp(\tilde{s})/Z_Q > 0$ everywhere and the stereographic change of variables in Eq.~\eqref{eq:exact_z} integrates to $\int_{\R^d}(e^{\tilde{s}}/Z)\,\dd x = 1$. Canceling $(1 - \|u\|_2^2)^{-(d+1)}$ inside Eq.~\eqref{eq:exact_z} leaves $(1 - \|u\|_2^2)^{\kappa - 1}$ times a strictly positive smooth factor on $\overline{B_1(0)}$. Composite Gauss--Legendre panel refinement therefore converges algebraically for non-integer $\kappa \ge 1$ and integrates monotonic algebraic endpoint singularities for $\kappa \in (0, 1)$ (verified in Section~\ref{subsec:ablations_results}). For Architecture~B, the base density in Eq.~\eqref{eq:mixture_base} is strictly positive and pre-normalized ($\int_{\R^d} p_Z\,\dd z = 1$), while each coupling block in Eq.~\eqref{eq:coupling_block} has triangular determinant $\exp(-\sum_j g_{\mathrm{rad}}(z_A)s_{l,j}) > 0$ and the Fourier--affine outer map is bijective, so Eq.~\eqref{eq:flow_log_prob} yields $\hat{p} > 0$ and $\int_{\R^d}\hat{p}\,\dd x = 1$ identically.

  \item[(ii)] In Architecture~A along any ray $x = r\omega$, positive confinement stiffness $\beta_{\mathrm{conf}} > 0$ ensures $\exp(-E_{\mathrm{core}}(\tilde{r}, t)) = o(r^{-(d+\kappa)})$ uniformly over $\omega \in \mathbb{S}^{d-1}$, while $1 - \|u(r\omega)\|_2^2 = \Theta(r^{-1})$ forces $s_{\mathrm{NO}}(u(r\omega), t; \Phi) = \mathcal{O}(r^{-4}) \to 0$ uniformly by Eq.~\eqref{eq:sno_gate}. Because $(1 + r_{\mathrm{tail}}^{m_{\mathrm{tr}}})^{-(d+\kappa)/m_{\mathrm{tr}}} = (\ell_{\mathrm{tail}}/r)^{d+\kappa}(1 + \mathcal{O}(r^{-1}))$ uniformly in $\omega$, Eq.~\eqref{eq:ckm_envelope} gives Eq.~\eqref{eq:dir_rv} uniformly over $\mathbb{S}^{d-1}$ with limit $\pi_{\mathrm{tail}}(\Phi, t)\,\ell_{\mathrm{tail}}(\Phi, t)^{d+\kappa}/Z(t; \Phi) > 0$ whenever $\pi_{\mathrm{tail}} > 0$. Under the Kou envelope in Eq.~\eqref{eq:kou_env_full} with positive jump intensity ($\lambda > 0$), exponential decay dominates the stereographic Jacobian singularity $(1 - \|u\|_2^2)^{-(d+1)}$ at $|u| = 1$, while $|x|^{-1}(\beta_\pm - 1)\log|x| \to 0$ and $s_{\mathrm{NO}} \to 0$ establish exact directional logarithmic slopes $\lim_{x \to \pm\infty} |x|^{-1}\log\hat{p}(x, t; \Phi) = -\eta_\pm$. When the heavy-tail weight vanishes ($\pi_{\mathrm{tail}} = 0$ at $\alpha = 2$ or $\lambda = 0$), the light-tailed core likewise ensures unit-ball integrability.

  In Architecture~B, group the outer affine scaling and invertible discrete Fourier transform mode-scaling layer as $y(x) = M_t^{-1}(x - \mu_t)$ ($s_m \equiv 1$ for $\gamma \ge 3$), so that $y(r\omega) = r v_0(\omega) - c_0$ with $v_0(\omega) := M_t^{-1}\omega \neq 0$ and $c_0 := M_t^{-1}\mu_t$. Backward induction over the alternating coupling blocks $l = L_{\mathrm{flow}}, \dots, 1$ splits rays $\omega \in \mathbb{S}^{d-1}$ into two coordinate regimes. Whenever the kept half $A_l$ grows linearly, the radial cutoff $g_{\mathrm{rad}}(z_{A_l}) = \mathcal{O}(r^{-6})$ drives $e^{-g_{\mathrm{rad}} s_l} = 1 + \mathcal{O}(r^{-6})$ and $g_{\mathrm{rad}} t_l = \mathcal{O}(r^{-6})$ via bounded $s_l, t_l$. Whenever the kept half stays bounded (which occurs only on the two measure-zero subspaces where the even or odd half of $M_t^{-1}\omega$ vanishes), the complementary non-zero half fixes those coordinates within $\mathcal{O}(r^{-6})$ of a constant vector. Smoothness of $g_{\mathrm{rad}}, s_l, t_l$ then ensures $\mathcal{O}(r^{-6})$ convergence. Both cases together yield $w_t(\omega) \neq 0$ and $J_t(\omega) \in [J_{\min}, J_{\max}]$ for every $\omega \in \mathbb{S}^{d-1}$ (reducing to $M_t^{-1}\omega$ and $|\det M_t^{-1}|$ outside those two subspaces) such that
  \[
    T^{-1}(r\omega) = r\,w_t(\omega) + \mathcal{O}(1), \qquad
    \big|\det\nabla_x T^{-1}(r\omega)\big| = J_t(\omega) + \mathcal{O}(r^{-6}).
  \]
  The componentwise bounds $|g_{\mathrm{rad}} s_{l,j}| \le 0.55$ and $|g_{\mathrm{rad}} t_{l,j}| \le 2.0$, together with $s_m \in [\sqrt{0.1}, \sqrt{10}]$, further imply the global uniform bounds $c_1\|x\|_2 - c_0 \le \|T^{-1}(x)\|_2 \le c_2\|x\|_2 + c_0$ and $0 < J_{\min} \le |\det\nabla_x T^{-1}(x)| \le J_{\max} < \infty$. Inserting these ray asymptotics into Eqs.~\eqref{eq:mixture_base} and~\eqref{eq:flow_log_prob} with $\nu_{\mathrm{df}} = \kappa$, the Gaussian term decays as $\mathcal{O}(e^{-c_1^2 r^2 / 4}) = o(r^{-(d+\kappa)})$ and gives Eq.~\eqref{eq:dir_rv} for every $\omega \in \mathbb{S}^{d-1}$ as
  \[
    \lim_{r \to \infty} r^{d+\kappa}\hat{p}(r\omega, t; \Phi)
    = \pi_{\mathrm{mix}}(\Phi, t)\,\frac{\Gamma((d+\kappa)/2)\,\kappa^{\kappa/2}}{\Gamma(\kappa/2)\,\pi^{d/2}}\,\|w_t(\omega)\|_2^{-(d+\kappa)}\,J_t(\omega)
    =: C_t(\omega; \Phi).
  \]
  The global radial and Jacobian constants then ensure $C_{\min} \le r^{d+\kappa}\hat{p}(r\omega, t; \Phi) \le C_{\max}$ uniformly across $\omega \in \mathbb{S}^{d-1}$ for all large $r$. Finally, as $\alpha \to 2^-$ or $\lambda \to 0$, the mixture weight $\pi_{\mathrm{mix}}$ vanishes continuously and recovers the Gaussian-base representation at $\pi_{\mathrm{mix}} = 0$, whereas every strictly positive $\pi_{\mathrm{mix}} > 0$ retains the prescribed far-field power-law decay. \qedhere
\end{enumerate}
\end{proof}

These structural guarantees establish the admissible probability class of the learned operators. Finite-radius modal geometry, transition profiles, and directional amplitudes remain governed by physics-informed optimization (summarized across regimes in Table~\ref{tab:arch_compare}).

\begin{table}[width=\linewidth,pos=!htbp]
\centering
\caption{Comparison of Architecture~A and Architecture~B across dimensionality, initial-condition scope, normalization, training residual, and distinctive computational strength.}
\label{tab:arch_compare}
\footnotesize
\setlength{\tabcolsep}{5.0pt}
\begin{adjustbox}{max width=\linewidth}
\begin{tabular}{lll}
\toprule
\relax Property & Architecture~A (SP-Levy-DeepONet) & Architecture~B (SP-Levy-Flow) \\
\midrule
\relax Dimension regime & $d \le 3$ & $d \ge 4$ \\
\relax Initial density class & Sensor-encoded profiles (plus $\beta_0$ per Remark~\ref{rem:ic_tail}) & Diagonal Gaussian $\mathcal{N}(m_0, \operatorname{diag}(s_0^2))$ \\
\relax Initial enforcement & Optimization-based ($t = 0$ loss) & Exact identity gates at $t = 0$ \\
\relax Normalization & Unit-ball quadrature $Z_Q(t; \Phi)$ once per $(\Phi, t)$ & Exact change of variables ($\log Z \equiv 0$) \\
\relax Log-PIDE training & Gauge-centered log-PIDE + MIS / twin Kou & Direct normalized log-PIDE + MIS \\
\relax Tail representation & Analytical CKM or asymmetric Kou envelope & Index-matched Student-$t$ mixture base \\
\relax Distinctive strength & Convergent unit-ball normalization; flexible bimodal/skewed Gibbs & Exact flow normalization; reversible sampling and high-$d$ coupling \\
\bottomrule
\end{tabular}
\end{adjustbox}
\end{table}

\section{Physics-Informed Learning and Nonlocal Integration}
\label{sec:quadrature}

A structurally consistent density representation still demands stable enforcement of the governing dynamics. In the low-probability wings of L\'evy-driven systems, conventional pointwise density residuals produce weak optimization signals ($\mathcal{O}(\hat{p}^2)$ gradient attenuation) while nonlocal interactions span large probability-density ratios~\cite{hu2025scorepinn}. Overcoming both barriers requires a normalization-consistent logarithmic residual (Section~\ref{subsec:gauge}) paired with a statistically stable far-field jump estimator (Section~\ref{subsec:mis}).

\subsection{Gauge-Invariant Logarithmic Residuals}
\label{subsec:gauge}

Writing the normalized log-density $\ell(x, t; \Phi) = \log \hat{p}(x, t; \Phi) = \tilde{s}(x, t; \Phi) - \log Z(t; \Phi)$ gives the chain-rule identities $\nabla_x \cdot (f\hat{p})/\hat{p} = \nabla_x \cdot f + f \cdot \nabla_x \ell$ and $\Delta_x \hat{p}/\hat{p} = \Delta_x \ell + \|\nabla_x \ell\|_2^2$.
Dividing Eq.~\eqref{eq:lfp_pide} by $\hat{p} > 0$ converts absolute density errors into uniform relative errors and defines the relative log-PIDE residual
\begin{equation}
  \mathcal{R}_{\log}(x, t; \Phi) := \partial_t \ell + \nabla_x \cdot f + f \cdot \nabla_x \ell - \frac{1}{2} D_{\mathrm{eff}} \big(\Delta_x \ell + \|\nabla_x \ell\|_2^2\big) - \frac{\I_{\nu, >\varepsilon}[\hat{p}](x, t)}{\hat{p}(x, t)}.
  \label{eq:log_pide_res}
\end{equation}
Here $\varepsilon \in [0, 1]$ is the small-jump split cutoff derived in Section~\ref{subsec:mis}; it absorbs tiny steps $\|y\|_2 \le \varepsilon$ into $D_{\mathrm{eff}} = D + \sigma_\varepsilon^2$ and leaves nonsingular outer jumps $\I_{\nu, >\varepsilon}[\hat{p}]$ (with $\varepsilon = 0$ and $D_{\mathrm{eff}} = D$ for Kou jumps).
In Architecture~A, the neural network outputs an unnormalized log-density $\tilde{s}$ that is exponentiated and normalized by $Z(t)$.
Any spatially uniform offset $c(t)$ added to $\tilde{s}(x, t)$ cancels after normalization (a gauge symmetry analogous to shifting a reference potential) and leaves $\hat{p}(x, t)$ unchanged.
However, differentiating $\tilde{s}$ in time while omitting $\partial_t \log Z(t) = \dot{Z}(t)/Z(t)$ injects an unphysical bias $c'(t)$ across all of $\R^d$.
Proposition~\ref{prop:gauge} shows that subtracting the density-weighted average of $\partial_t \tilde{s}$ recovers $\partial_t \log \hat{p}$ identically.

\begin{proposition}[Gauge Invariance via Mean-Centered Time Derivatives]
\label{prop:gauge}
Let $\hat{p} = e^{\tilde{s}}/Z(t)$ have time derivative dominated locally in $t$ by an integrable majorant $\bar{M} \in L^1(\R^d)$, meaning $|\partial_t \tilde{s}(x, t)|\,e^{\tilde{s}(x, t)} \le \bar{M}(x)$ (verified by bounded neural derivatives in Eq.~\eqref{eq:sno_gate} and integrable tails in Eqs.~\eqref{eq:ckm_envelope} and~\eqref{eq:kou_env_full}). Then
\[
  \partial_t \log \hat{p}(x, t) = \partial_t \tilde{s}(x, t) - \E_{\hat{p}(\cdot, t)}[\partial_t \tilde{s}],
\]
which is invariant under any spatially constant gauge shift $\tilde{s}(x, t) \mapsto \tilde{s}(x, t) + c(t)$ and enforces instantaneous compatibility with $\partial_t \int_{\R^d}\hat{p}\,\dd x = 0$.
\end{proposition}

\begin{proof}
Because $\bar{M} \in L^1(\R^d)$ dominates $|\partial_t \tilde{s}|\,e^{\tilde{s}}$ locally in $t$, differentiating $Z(t) = \int_{\R^d} e^{\tilde{s}(x, t)}\,\dd x$ under the integral sign by dominated convergence expresses $\partial_t \log Z(t)$ as the normalized average
\[
  \partial_t \log Z(t) = \frac{1}{Z(t)}\int_{\R^d} e^{\tilde{s}(x, t)}\,\partial_t \tilde{s}(x, t)\,\dd x = \E_{\hat{p}}[\partial_t \tilde{s}].
\]
Subtracting this term cancels $c'(t)$ identically, whereas omitting it leaves a global residual drift $\int_{\R^d}\hat{p}\,\partial_t \tilde{s}\,\dd x = \dot{Z}(t)/Z(t)$. Integrating $\hat{p}\,\partial_t \ell$ over $\R^d$ then confirms zero total-mass change,
\[
  \frac{\dd}{\dd t}\int_{\R^d}\hat{p}\,\dd x = \int_{\R^d}\hat{p}\big(\partial_t\tilde{s} - \partial_t\log Z\big)\,\dd x \equiv 0. \qedhere
\]
\end{proof}

\begin{remark}[Tangent-Space Projection and Gradient Conditioning]
\label{rem:gauge_geom}
Mean centering $\Pi_{\hat{p}}\phi := \phi - \E_{\hat{p}(\cdot, t)}[\phi]$ defines the $L^2(\hat{p})$ orthogonal projection onto the zero-mean tangent space of normalized densities, eliminating unobservable normalization offsets and rank-one gauge drift from parameter gradients (Architecture~A evaluates $\partial_t \ell_Q = \partial_t \tilde{s} - \partial_t \log Z_Q$ directly from Eq.~\eqref{eq:exact_z}; see Appendix~\ref{sec:S3_1}).
\end{remark}

Architecture~B satisfies $\log Z(t) \equiv 0$ by construction. We evaluate the remaining Laplacian $\Delta_x \ell$ in Eq.~\eqref{eq:log_pide_res} via exact Hessian diagonals for $d \le 3$ and Hutchinson's unbiased Rademacher trace estimator~\cite{avron2011randomized,grathwohl2019ffjord} ($R = 2$ sign vectors $v_k \in \{-1, +1\}^d$) for $d \ge 4$, keeping automatic-differentiation passes $\mathcal{O}(1)$ in dimension $d$.

\subsection{Singularity Treatment and Variance-Controlled Sampling}
\label{subsec:mis}

We split small jumps into an effective diffusivity, estimate large jumps by two-channel MIS, and bound tail relative variance.

\subsubsection{Small-Jump Effective Diffusivity}

Splitting jumps at a cutoff $\varepsilon \in (0, 1]$ absorbs tiny symmetric steps $\|y\|_2 \le \varepsilon$ into an effective diffusivity $D_{\mathrm{eff}} = D + \sigma_\varepsilon^2$~\cite{cohen2007gaussian}; this decomposition removes the origin singularity of Eq.~\eqref{eq:nonlocal_op} and isolates outer jumps $\|y\|_2 > \varepsilon$. By symmetry of $\nu$ on $B_\varepsilon(0)$, odd Taylor moments up to order three vanish and spherical second-moment averaging yields the smooth correction
\begin{equation}
  \sigma_\varepsilon^2 = \lambda\,\frac{2^\alpha\,\Gamma\big((d+\alpha)/2\big)\,\Gamma(1 + \alpha/2)}{d\,\Gamma(d/2)}\,\operatorname{sinc}\big((2 - \alpha)/2\big)\,\varepsilon^{2 - \alpha},
  \label{eq:smooth_deff}
\end{equation}
with normalized $\operatorname{sinc}(u) := \sin(\pi u)/(\pi u)$, which avoids $0/0$ cancellation and recovers $D_{\mathrm{eff}} \to D + 2\lambda$ continuously as $\alpha \to 2^-$. For $p(\cdot, t) \in C_b^4(\R^d)$, integrating the fourth-order Lagrange remainder gives the truncation bias bound
\begin{equation}
  \left|\I_{\nu, \le \varepsilon}[p](x, t) - \frac{1}{2}\sigma_\varepsilon^2\,\Delta_x p(x, t)\right| \le \frac{\lambda\,C_{d,\alpha}\,|\mathbb{S}^{d-1}|}{24\,(4 - \alpha)}\,\|D_x^4 p(\cdot, t)\|_\infty\,\varepsilon^{4 - \alpha}.
  \label{eq:taylor_rem}
\end{equation}
This cutoff balances the $\mathcal{O}(\varepsilon^{4-\alpha})$ Taylor bias against the outer jump rate $\Lambda_\varepsilon = \Theta(\varepsilon^{-\alpha})$ (spherical derivation and numerical convergence appear in Appendices~\ref{sec:S3_2} and~\ref{sec:S5}); finite-activity Kou jumps integrate analytically with $\varepsilon = 0$ and $D_{\mathrm{eff}} = D$.

\subsubsection{Two-Channel Multiple Importance Sampling}

For outer jumps $\|y\|_2 > \varepsilon$, let $\Lambda_\varepsilon = \lambda \int_{\|y\|_2 > \varepsilon} \nu(\dd y)$ be the total rate of jumps larger than $\varepsilon$, and let $\tilde{\nu}_\varepsilon(y) = \lambda\,\nu(y)/\Lambda_\varepsilon$ be the normalized conditional jump density.
Integrating Eq.~\eqref{eq:riesz_const} in spherical coordinates gives the symmetric $\alpha$-stable outer rate and Pareto jump density explicitly as
\[
  \Lambda_\varepsilon = \frac{\lambda\,C_{d,\alpha}\,|\mathbb{S}^{d-1}|}{\alpha}\,\varepsilon^{-\alpha}, \qquad \tilde{\nu}_\varepsilon(y) = \frac{\alpha\,\varepsilon^\alpha}{|\mathbb{S}^{d-1}|}\,\|y\|_2^{-(d+\alpha)}\,\mathbf{1}_{\{\|y\|_2 > \varepsilon\}}.
\]
As $\alpha \to 2^-$, the Riesz prefactor $C_{d,\alpha} \to 0$ drives $\Lambda_\varepsilon \to 0$ smoothly alongside Eq.~\eqref{eq:smooth_deff}, recovering pure Brownian diffusion continuously.
Changing variables from the jump step $y$ to the pre-jump origin state $z = x - y$ writes the relative outer jump term in Eq.~\eqref{eq:log_pide_res} in adjoint transition form $\I_{\nu, >\varepsilon}[\hat{p}](x, t) / \hat{p}(x, t) = -\Lambda_\varepsilon + G_\varepsilon(x, t)$.
Here the incoming transition integral is
\[
  G_\varepsilon(x, t) = \Lambda_\varepsilon \int_{\|x - z\|_2 > \varepsilon} \frac{\hat{p}(z, t)}{\hat{p}(x, t)}\,\tilde{\nu}_\varepsilon(x - z)\,\dd z.
\]
This pre-jump form holds uniformly for symmetric $\alpha$-stable jumps (where $\tilde{\nu}_\varepsilon(x - z) = \tilde{\nu}_\varepsilon(z - x)$) and asymmetric Kou jumps ($\varepsilon = 0$ and $\Lambda_0 = \lambda$).

Estimating $G_\varepsilon(x, t)$ directly from jump offsets $y_j \sim \tilde{\nu}_\varepsilon$ fails in the far field because the evaluation point $x$ separates spatially from the core regions that dominate incoming probability flux. As $x$ moves into the tail, conventional jump sampling rarely hits the high-density core; infrequent samples with large density ratios $\hat{p}(z)/\hat{p}(x)$ then skew the estimate and inflate Monte Carlo variance. A suitable sampling strategy must therefore account for both the local jump distribution and the global allocation of probability mass.

To ensure that every tail query probes the high-probability core at each iteration, we sample pre-jump states $z$ from the two-channel balance-heuristic defensive MIS mixture~\cite{owen2000safe}
\begin{equation}
  q_{x,t}(z) = (1 - \omega)\,\tilde{\nu}_\varepsilon(x - z) + \omega\,\hat{p}_{\mathrm{prop}}(z, t), \qquad \omega \in (0, 1).
  \label{eq:mis_proposal}
\end{equation}
\begin{enumerate}
  \item[(i)] Channel~1 draws $N_1$ local jump offsets around $x$ using uniform directions on $\mathbb{S}^{d-1}$ and Pareto radii $\rho = \varepsilon U^{-1/\alpha}$ (with $U \sim \mathrm{Unif}(0, 1)$ stratified across the $N_1/2$ radial quantiles), paired symmetrically as $x \mp y_j$ under symmetric $\alpha$-stable kernels. Under the asymmetric Kou kernel in Eq.~\eqref{eq:kou_measure}, Channel~1 instead draws $N_1$ quantile-stratified exponential jumps $y_j \sim \tilde{\nu}_{\mathrm{Kou}}$ directly by inverse transform without sign negation ($z_j = x - y_j$).
  \item[(ii)] Channel~2 draws $N_2$ shared pre-jump points $Z_b^{(m)} \sim \hat{p}_{\mathrm{prop}}(\cdot, t)$ directly from the modal core once per time slice via $\mathcal{O}(1)$ flow sampling in Architecture~B or exact piecewise quadrature-cell pushforward sampling in Architecture~A. Specifically, Architecture~A partitions $B_1(0)$ into contiguous cells $\mathcal{C}_q$ around the Gauss--Legendre nodes with widths matching the quadrature weights $w_q$, selects $q \sim \mathrm{Multinomial}(P_q)$ using normalized cell probabilities $P_q$, and draws $u \sim \mathrm{Unif}(\mathcal{C}_q)$ mapped via $z = x(u)$. It then evaluates the exact piecewise pushforward proposal density $\hat{p}_{\mathrm{prop}}(z, t) = P_{q(u(z))}\,\mathrm{Vol}_u(\mathcal{C}_{q(u(z))})^{-1}|\det(\partial u / \partial x)(z)|$ (with cell volume $\mathrm{Vol}_u$) inside Eq.~\eqref{eq:mis_weight}.
\end{enumerate}

During backpropagation, proposal samples $Z_b^{(m)}$, proposal values $\hat{p}_{\mathrm{prop}}(z, t)$, and query coordinates $(x, t)$ remain fixed with respect to $\vartheta$, while gradients flow through $\hat{p}(z, t)$ and $\hat{p}(x, t)$ in Eq.~\eqref{eq:mis_weight} to keep both the residual and its gradient unbiased.
Sharing the $N_2$ core samples from Eq.~\eqref{eq:mis_proposal} across all $M$ query locations reduces the number of neural density evaluations from $\mathcal{O}(M(N_1 + N_2))$ to $\mathcal{O}(M N_1 + N_2)$, while retaining the pairwise kernel and importance-weight evaluations required by Eq.~\eqref{eq:mis_weight}.
The resulting MIS estimator is
\begin{equation}
  \widehat{G}_\varepsilon^{\mathrm{MIS}}(x, t) = \frac{1 - \omega}{N_1}\sum_{j=1}^{N_1} W(x - y_j \mid x, t) + \frac{\omega}{N_2}\sum_{m=1}^{N_2} W(Z_b^{(m)} \mid x, t),
  \label{eq:mis_est}
\end{equation}
where the defensive mixture importance weight is
\begin{equation}
  W(z \mid x, t) := \mathbf{1}_{\{\|x - z\|_2 > \varepsilon\}}\,\frac{\Lambda_\varepsilon\,\hat{p}(z, t)\,\tilde{\nu}_\varepsilon(x - z)}{\hat{p}(x, t)\,\big[(1 - \omega)\,\tilde{\nu}_\varepsilon(x - z) + \omega\,\hat{p}_{\mathrm{prop}}(z, t)\big]}.
  \label{eq:mis_weight}
\end{equation}
Because $\omega \in (0, 1)$ guarantees $q_{x,t}(z) \ge (1 - \omega)\tilde{\nu}_\varepsilon(x - z) > 0$ across the outer jump support $\|x - z\|_2 > \varepsilon$, neither local jumps nor core draws can trigger division by zero.
Taking expectations over marginal Channel~1 draws $y_j \sim \tilde{\nu}_\varepsilon$ (with $z = x - y_j$) and independent Channel~2 draws $Z_b^{(m)} \sim \hat{p}_{\mathrm{prop}}(\cdot, t)$ cancels $q_{x,t}(z)$ identically to confirm unbiasedness $\E[\widehat{G}_\varepsilon^{\mathrm{MIS}}(x, t)] = \int_{\R^d} q_{x,t}(z)\,W(z \mid x, t)\,\dd z = G_\varepsilon(x, t)$.

\begin{lemma}[Unbiased Differentiation of the Frozen-Proposal MIS Estimator]
\label{lem:mis_grad}
Fix a query pair $(x, t)$, a mixture weight $\omega \in (0, 1)$, and a parameter snapshot $\vartheta_0$ specifying the frozen proposal $q_{x,t}^{(0)}(z) = (1 - \omega)\tilde{\nu}_\varepsilon(x - z) + \omega\,\hat{p}_{\mathrm{prop}}(z, t; \vartheta_0)$ alongside draws $(y_j, Z_b^{(m)})$ independent of $\vartheta$. If $\vartheta \mapsto \hat{p}(z, t; \vartheta)/\hat{p}(x, t; \vartheta)$ is continuously differentiable on an open neighborhood $\mathcal{U}$ of $\vartheta_0$ and satisfies the uniform integrable dominating bound
\[
  \sup_{\vartheta \in \mathcal{U}}\left\|\nabla_\vartheta\!\left[\frac{\hat{p}(z, t; \vartheta)}{\hat{p}(x, t; \vartheta)}\right]\right\|_2 \tilde{\nu}_\varepsilon(x - z) \le h_{x,t}(z) \quad (\|x - z\|_2 > \varepsilon),
  \qquad
  \int_{\|x-z\|_2 > \varepsilon} h_{x,t}(z)\,\dd z < \infty,
\]
then differentiating Eq.~\eqref{eq:mis_est} yields
\begin{equation}
  \E_{q_{x,t}^{(0)}}\!\left[\nabla_\vartheta \widehat{G}_\varepsilon^{\mathrm{MIS}}(x, t; \vartheta)\right]
  = \nabla_\vartheta G_\varepsilon(x, t; \vartheta)
  \qquad \forall\,\vartheta \in \mathcal{U}.
  \label{eq:mis_grad_unbiased}
\end{equation}
\end{lemma}
Freezing the snapshot proposal and sample locations avoids differentiating through the sampler while preserving unbiased gradients of the nonlocal jump estimator under the stated dominating conditions (proof in Appendix~\ref{sec:S3_3}).

\subsubsection{Spatially Uniform Relative-Variance Analysis}

Theorem~\ref{thm:mis} formalizes why single-channel jump sampling deteriorates as $\|x\|_2^{d+\alpha}$ in the far field and establishes how defensive proposal domination bounds relative variance uniformly across $\R^d$.

\begin{theorem}[Tail Variance Explosion and Uniform $\mathcal{O}(N_{\min}^{-1})$ MIS Convergence]
\label{thm:mis}
Consider an outer symmetric $\alpha$-stable jump density $\tilde{\nu}_\varepsilon(y) = c_\nu \|y\|_2^{-(d+\alpha)}$ for $\|y\|_2 > \varepsilon$ (with $c_\nu = \alpha\varepsilon^\alpha / |\mathbb{S}^{d-1}| > 0$) and a continuous normalized positive density $\hat{p}(z, t)$ ($\int_{\R^d}\hat{p}(z, t)\,\dd z = 1$) obeying global tail bounds $c_p(1 + \|z\|_2)^{-\beta} \le \hat{p}(z, t) \le C_p(1 + \|z\|_2)^{-\beta}$ on $\R^d$ with $\beta \ge d + \alpha$ and constants $0 < c_p \le C_p < \infty$ (covering CKM profiles $\beta = d + \alpha + \gamma - 1$ for every $\gamma \ge 1$). Assume the proposal obeys the one-sided lower bound $\hat{p}_{\mathrm{prop}}(z, t) \ge c_{\mathrm{prop}}^{-1}\,\hat{p}(z, t)$ across $\R^d$ with a finite constant $c_{\mathrm{prop}} \ge 1$. Then two regimes arise.
\begin{enumerate}
  \item[(i)] For any fixed sample budget $N \ge 1$ (even $N \ge 2$ under antithetic pairing) as $\|x\|_2 \to \infty$, the single-channel estimator $G_\varepsilon^{\mathrm{naive}}(x, t) = (\Lambda_\varepsilon / N)\sum_{j=1}^N \hat{p}(x - y_j, t) / \hat{p}(x, t)$ with draws $y_j \sim \tilde{\nu}_\varepsilon$ (as well as its antithetic symmetrization) suffers a squared coefficient of variation ($\mathrm{CV}^2$) growing as $\Omega(\|x\|_2^{d+\alpha})$,
  \begin{equation}
    \mathrm{CV}^2\big[G_\varepsilon^{\mathrm{naive}}(x, t)\big] := \frac{\mathrm{Var}\big[G_\varepsilon^{\mathrm{naive}}(x, t)\big]}{\big(G_\varepsilon(x, t)\big)^2} = \Omega\big(\|x\|_2^{d+\alpha}\big) \xrightarrow{\|x\|_2 \to \infty} \infty.
    \label{eq:cv2_naive}
  \end{equation}
  \item[(ii)] For any mixture weight $\omega \in (0, 1)$, Eq.~\eqref{eq:mis_weight} satisfies the pointwise upper bounds
  \begin{equation}
    0 \le W(z \mid x, t) \le \frac{c_{\mathrm{prop}}\,\Lambda_\varepsilon}{\omega}\,\frac{\tilde{\nu}_\varepsilon(x - z)}{\hat{p}(x, t)} \qquad \text{and} \qquad 0 \le W(z \mid x, t) \le \frac{\Lambda_\varepsilon}{1 - \omega}\,\frac{\hat{p}(z, t)}{\hat{p}(x, t)}.
    \label{eq:mis_bounds}
  \end{equation}
  Consequently, for an even Channel~1 budget $N_1 \ge 2$ and $N_{\min} = \min(N_1, N_2)$, there exists a finite problem constant $C_{\mathrm{MIS}} > 0$ independent of $x$ such that
  \begin{equation}
    \sup_{x \in \R^d} \mathrm{CV}^2\big[\widehat{G}_\varepsilon^{\mathrm{MIS}}(x, t)\big] \le C_{\mathrm{MIS}}\left(\frac{c_{\mathrm{prop}}}{\omega N_{\min}} + \frac{1}{(1 - \omega)N_{\min}}\right) = \mathcal{O}(N_{\min}^{-1})
    \label{eq:cv2_mis_rate}
  \end{equation}
  holds for fixed structural parameters and $\omega \in (0, 1)$, which establishes spatial uniformity across $\R^d$ along with $\mathcal{O}(N_{\min}^{-1/2})$ relative standard-error decay and sample-budget scalability for every $\gamma \ge 1$.
\end{enumerate}
\end{theorem}

\begin{proof}
A single-channel sampler centered far out at $x$ rarely lands inside $B_1(0)$, yet such hits produce large density-ratio spikes $\hat{p}(z)/\hat{p}(x)$; MIS suppresses these spikes because Channel~2 samples the core directly on every step.
\begin{enumerate}
  \item[(a)] To establish the asymptotic size of $G_\varepsilon(x, t)$, set $R_0 = \max(2, 2\varepsilon)$. For $\|x\|_2 > R_0$, every core point $z \in B_1(0)$ satisfies $(1/2)\|x\|_2 \le \|x - z\|_2 \le (3/2)\|x\|_2$ (exceeding $\varepsilon$) and $\tilde{\nu}_\varepsilon(x - z) = \Theta(\|x\|_2^{-(d+\alpha)})$, so $B_1(0)$ contributes $\Omega(\|x\|_2^{\beta - d - \alpha})$ to $G_\varepsilon(x, t)$. Partitioning $\R^d$ at $\|z\|_2 \le \|x\|_2/2$ and $\|z\|_2 > \|x\|_2/2$ yields (1)~$\mathcal{O}(\|x\|_2^{\beta - d - \alpha})$ on the inner ball (since $\int \hat{p}\,\dd z = 1$ and $\hat{p}(x, t) = \Omega(\|x\|_2^{-\beta})$) and (2)~$\Lambda_\varepsilon 2^\beta C_p / c_p = \mathcal{O}(1)$ on the outer region (since $\hat{p}(z, t)/\hat{p}(x, t) \le 2^\beta C_p/c_p$). Because $\beta \ge d + \alpha$ makes $\|x\|_2^{\beta - d - \alpha} \ge 1$, both regions satisfy $G_\varepsilon(x, t) = \Theta(\|x\|_2^{\beta - d - \alpha}) \ge c_G > 0$ for $\|x\|_2 > R_0$, while integrating over $\varepsilon < \|x - z\|_2 \le 2\varepsilon$ on $\|x\|_2 \le R_0$ ensures $\inf_{\|x\|_2 \le R_0} G_\varepsilon(x, t) > 0$.
  \item[(b)] For claim~(i) with $\|x\|_2 > R_0$, restricting the second moment of $G_\varepsilon^{\mathrm{naive}}$ to $z = x - y \in B_1(0)$ (where $\hat{p}(z, t) \ge c_p 2^{-\beta}$) gives
  \[
    \int_{B_1(0)} \Lambda_\varepsilon^2\,\frac{\hat{p}(z, t)^2}{\hat{p}(x, t)^2}\,\tilde{\nu}_\varepsilon(x - z)\,\dd z
    = \Omega\big(\|x\|_2^{2\beta - d - \alpha}\big).
  \] Antithetic pairing $x \mp y_j$ obeys the same lower bound via $(1/2)[\hat{p}(x - y) + \hat{p}(x + y)] \ge (1/2)\hat{p}(x - y)$ when $x - y \in B_1(0)$. Subtracting $G_\varepsilon(x, t)^2 = \Theta(\|x\|_2^{2\beta - 2d - 2\alpha})$ and dividing by $N\,G_\varepsilon(x, t)^2$ yields Eq.~\eqref{eq:cv2_naive}. When $\beta > d + \alpha$, local jumps keep $G_\varepsilon(x, t) = \Theta(\Lambda_\varepsilon)$ across intermediate radii $1 \ll \|x\|_2 \ll c_\nu^{-1/(\beta - d - \alpha)}$, so $\mathrm{CV}^2$ surges like $\|x\|_2^{2\beta - d - \alpha}$ before settling to $\Theta(\|x\|_2^{d+\alpha})$ at infinity.
  \item[(c)] For claim~(ii), dropping either nonnegative term in the denominator of Eq.~\eqref{eq:mis_weight} and inserting $\hat{p}_{\mathrm{prop}} \ge c_{\mathrm{prop}}^{-1}\hat{p}$ establishes Eq.~\eqref{eq:mis_bounds}. In Eq.~\eqref{eq:mis_est}, Channel~1 obeys $(1 - \omega)^2 \le 1 - \omega$ with variance at most twice the independent rate (by radial quantile stratification and $(a + b)^2 \le 2(a^2 + b^2)$), while independent Channel~2 obeys $\omega^2 \le \omega$, which establishes the Owen--Zhou variance bound~\cite{owen2000safe}
  \[
    \mathrm{Var}\big[\widehat{G}_\varepsilon^{\mathrm{MIS}}(x, t)\big]
    \le \frac{2}{N_{\min}}\int_{\R^d} W(z \mid x, t)^2\,q_{x,t}(z)\,\dd z
    = \frac{2}{N_{\min}}\int_{\|x - z\|_2 > \varepsilon} W(z \mid x, t)\,\Lambda_\varepsilon\,\frac{\hat{p}(z,t)\,\tilde{\nu}_\varepsilon(x - z)}{\hat{p}(x,t)}\,\dd z.
  \]
  When $\|x\|_2 > R_0$, the triangle inequality on $\|z\|_2 \le \|x\|_2/2$ together with the first bound in Eq.~\eqref{eq:mis_bounds} gives $W(z \mid x, t) \le (C_1 c_{\mathrm{prop}}/\omega)\,G_\varepsilon(x, t)$, whereas on $\|z\|_2 > \|x\|_2/2$ (and likewise on $\|x\|_2 \le R_0$) the second bound in Eq.~\eqref{eq:mis_bounds} yields $W(z \mid x, t) \le \big(C_2/(1 - \omega)\big)\,G_\varepsilon(x, t)$. Pulling this uniform bound outside $\int_{\|x - z\|_2 > \varepsilon} \Lambda_\varepsilon\,\big(\hat{p}(z,t)/\hat{p}(x,t)\big)\,\tilde{\nu}_\varepsilon(x - z)\,\dd z = G_\varepsilon(x, t)$ and dividing by $G_\varepsilon(x, t)^2$ completes the proof. \qedhere
\end{enumerate}
\end{proof}

Theorem~\ref{thm:mis} establishes spatially uniform relative-variance control for the outer-jump estimator under symmetric stable forcing, density decay $\beta \ge d + \alpha$, and one-sided proposal domination ($\hat{p}_{\mathrm{prop}} = \hat{p}$ gives $c_{\mathrm{prop}} = 1$ in Architecture~B, while Architecture~A satisfies $c_{\mathrm{prop}} < \infty$ whenever $\kappa \ge 1$). The result concerns nonlocal estimation and does not guarantee optimization convergence; heavy-tailed linear initial profiles ($\beta_0 < \alpha$ in Remark~\ref{rem:ic_tail}) and finite-activity Kou jumps are evaluated empirically outside these symmetric assumptions.

Training minimizes a radially weighted Huber loss on Eq.~\eqref{eq:log_pide_res} without positivity, mass, or boundary penalty terms (adding $t = 0$ consistency loss only in Architecture~A). Paired independent residual replicates remove conditional Monte Carlo and Rademacher variance bias via the cross-product objective $(1/2)\tilde{r}_1\tilde{r}_2$ (bias decomposition, twin-MIS details, and hyperparameters appear in Appendices~\ref{app:circulant_twin} and~\ref{app:repro}). Algorithm~\ref{alg:training} summarizes the dual-regime training procedure.

\begin{algorithm}[!htbp]
\caption{Dual-regime physics-informed operator training procedure.}
\label{alg:training}
\small
\begin{list}{}{\setlength{\leftmargin}{4.4em}\setlength{\labelwidth}{4.0em}\setlength{\labelsep}{0.4em}\setlength{\itemsep}{3pt}\setlength{\topsep}{3pt}\renewcommand{\makelabel}[1]{#1\hfill}}
  \item[Input:] Admissible parameter distribution over $\Phi = (p_0, \theta, \alpha, \lambda)$, time horizon $T$, regime selector ($d \le 3$ vs.\ $d \ge 4$), small-jump cutoff $\varepsilon$, MIS weight $\omega \in (0, 1)$, and draw budgets $(N_1, N_2)$.
  \item[Step~1:] Parametric encoding. Evaluate the branch representation $\mathbf{b}(\Phi)$ from $p_0$ (sensors plus $\beta_0$ per Remark~\ref{rem:ic_tail} for Architecture~A, or Gaussian parameters $(m_0, s_0)$ for Architecture~B) and physical parameters, together with time slice $t \in (0, T]$.
  \item[Step~2:] Regime-specific density evaluation. If $d \le 3$ (Architecture~A), map $\R^d \to B_1(0)$ via Eq.~\eqref{eq:stereo_map}, evaluate the analytical CKM or Kou envelope $\psi_{\mathrm{env}}$, integrate Eq.~\eqref{eq:exact_z} over $B_1(0)$ to obtain $\log Z_Q(t; \Phi)$, and draw stratified core and tail collocation points $x$. If $d \ge 4$ (Architecture~B), warp the index-matched mixture in Eq.~\eqref{eq:mixture_base} through Eq.~\eqref{eq:coupling_block} (with Fourier scaling when $\gamma = 1$) to evaluate exact $\ell(x, t) = \log \hat{p}(x, t)$ via Eq.~\eqref{eq:flow_log_prob} on $\mathcal{O}(1)$ flow draws $x \sim \hat{p}(\cdot, t)$.
  \item[Step~3:] Relative log-PIDE residual. Absorb tiny jumps $\|y\|_2 \le \varepsilon$ into $D_{\mathrm{eff}} = D + \sigma_\varepsilon^2$. Compute expectation-centered $\partial_t \ell = \partial_t \tilde{s} - \E_{\hat{p}_Q}[\partial_t \tilde{s}]$ and exact Hessian diagonal $\Delta_x \ell$ for Architecture~A, or direct normalized $\partial_t \ell$ and $R = 2$ (or paired $R = 1 + 1$) Rademacher trace $\Delta_x \ell$ for Architecture~B.
  \item[Step~4:] Variance-controlled nonlocal integration. Draw $N_1$ local outer jumps and $N_2$ shared core-density samples $Z_b^{(m)} \sim \hat{p}_{\mathrm{prop}}(\cdot, t)$ (frozen relative to $\vartheta$ per slice), then form the Dual-Defensive MIS estimator in Eq.~\eqref{eq:mis_est} for symmetric $\alpha$-stable jumps, or its asymmetric exponential counterpart with twin-replicate debiasing for Kou jumps.
  \item[Step~5:] Optimization update. Minimize the weighted Huber objective on Eq.~\eqref{eq:log_pide_res} (or the debiased twin cross-product $(1/2)\tilde{r}_1\tilde{r}_2$), adding the $t = 0$ consistency loss when $d \le 3$, to update weights $\vartheta$.
  \item[Output:] Trained tail-matched structure-preserving operator $\hat{p}(\cdot, t; \Phi)$.
\end{list}
\end{algorithm}

\section{Numerical Validation}
\label{sec:experiments}

The numerical experiments examine how structural guarantees and nonlocal estimation stability translate into predictive fidelity across linear, nonlinear, asymmetric, and coupled stochastic systems, separating asymptotic compatibility from finite-radius accuracy and observable reliability.

\subsection{Experimental Setup, Baselines, and Evaluation Metrics}
\label{subsec:setup_exp}

All models follow fixed-seed training protocols verified against independently refined Fourier integrals, Crank--Nicolson finite-difference solvers, and Monte Carlo (MC) references (configurations, baseline settings, quadrature audits, and reference refinement appear in Appendices~\ref{sec:S4}--\ref{sec:S5}).
Whole-space mass violation $\max_t |\int_{\R^d}\hat{p}\,\dd x - 1|$ is audited on fine out-of-sample quadratures or mixture projections, whereas exact-volume normalizing flows report double-precision round-trip error $\max\|T(T^{-1}(x)) - x\|_\infty$ ($^\dagger$ in tables) corroborated by independent importance-sampling (IS) integrals in Appendix~\ref{sec:S5}.

To evaluate accuracy without masking boundary normalization errors, write $\hat{p}_+ = \max(\hat{p}, 10^{-30})$ for the reference density $p_{\mathrm{ref}}$, the finite 1D evaluation interval $\Omega_{\mathrm{eval}} = [x_{\min}, x_{\max}]$, and the unrescaled nonnegative cumulative profile $F_+(\hat{p})(x) = \int_{x_{\min}}^x \max(\hat{p}(z), 0)\,\dd z$. We measure core and wing fidelity using total variation (TV), Bregman Kullback--Leibler (KL) divergence, finite-window cumulative distribution function discrepancy $W_1 \equiv D_{\mathrm{CDF},\Omega}$, and tail relative $L^2$ error over low-density nodes $\Omega_{\mathrm{tail}}$,
\begin{align*}
  \mathrm{TV}(\hat{p}, p_{\mathrm{ref}}) &= \frac{1}{2}\int_{\Omega_{\mathrm{eval}}}|\hat{p} - p_{\mathrm{ref}}|\,\dd x, &
  \mathrm{KL}(p_{\mathrm{ref}}\,\|\,\hat{p}) &= \int_{\Omega_{\mathrm{eval}}}\big[p_{\mathrm{ref}}\log(p_{\mathrm{ref}}/\hat{p}_+) + \hat{p}_+ - p_{\mathrm{ref}}\big]\,\dd x, \\
  D_{\mathrm{CDF},\Omega}(\hat{p}, p_{\mathrm{ref}}) &= \int_{\Omega_{\mathrm{eval}}}|F_+(\hat{p})(x) - F_{\mathrm{ref}}(x)|\,\dd x, &
  \mathrm{Tail\text{-}Rel\text{-}}L^2 &= \left(\frac{1}{|\Omega_{\mathrm{tail}}|}\sum_{x \in \Omega_{\mathrm{tail}}}\left(\frac{|\hat{p}(x) - p_{\mathrm{ref}}(x)|}{p_{\mathrm{ref}}(x)}\right)^2\right)^{1/2},
\end{align*}
which remain finite on unnormalized outputs while reducing to standard TV and Wasserstein-1 metrics on normalized densities. These metrics are paired with log--log exponent error $|\hat{\kappa} - \kappa_{\mathrm{true}}|$ (evaluated for $\alpha < 2$ under $\alpha$-stable jumps and $\lambda > 0$ under Kou jumps; radial $|\hat{\beta}_{\mathrm{rad}} - (d+\kappa)|$ in $d \ge 2$), multidimensional sliced Wasserstein-1 ($\mathrm{SW}_1$), and non-separable characteristic-function error ($\mathrm{CF\text{-}RMSE}$).

We compare four baseline families under matched network capacities and a shared relative log-PIDE objective (details in Appendix~\ref{sec:S4}): (i)~Soft-Penalty-DeepONet and Box-Truncated-Log; (ii)~sub-Gaussian PAPS-GMD~\cite{chen2018efficient,xu2020solving} and Transition-CNF~\cite{papamakarios2021normalizing,liu2022neural}; (iii)~fixed-index Fractional-KRnet~\cite{zeng2023frackrnet} ($\nu_{\mathrm{df}} = 1$); and (iv)~Adaptive-t-Flow, Student-$t$ mixture operators (SMM-Operator), Levy-Score-Operator~\cite{huang2026levyscore}, Score-PINN-Operator, and per-query retrained Single-Instance-PINN*~\cite{hu2024scorefpinn}.

\subsection{Nonlocal Variance and Operator Generalization}
\label{subsec:bench0}

\begin{figure}[pos=!htbp]
  \centering
  \includegraphics[width=\linewidth]{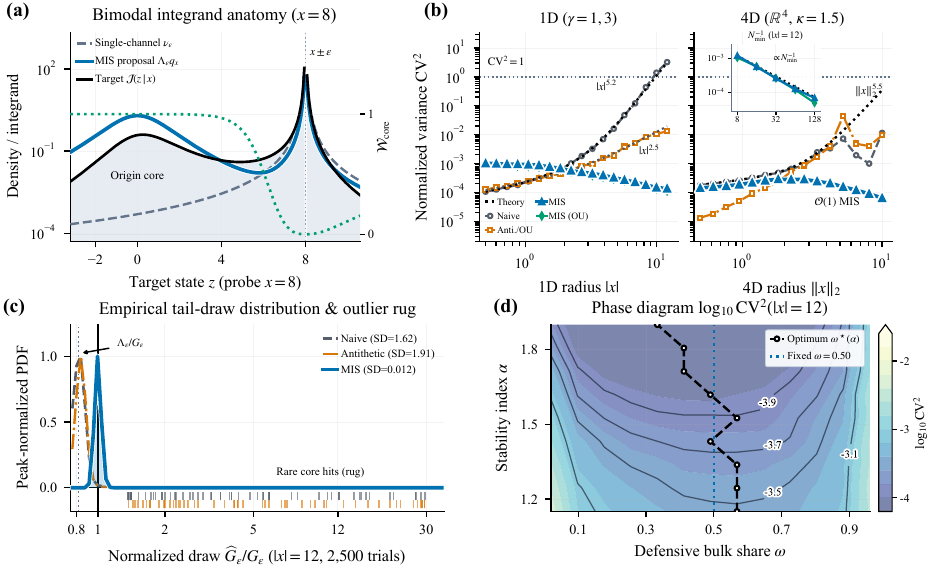}
  \caption{Theorem~\ref{thm:mis} verification: (a)~integrand anatomy, (b)~1D/4D $\mathrm{CV}^2$ scaling with $N_{\min}^{-1}$ inset, (c)~tail-draw distribution, and (d)~$(\omega, \alpha)$ phase diagram.}
  \label{fig:theorem1}
\end{figure}

Linear Ornstein--Uhlenbeck dynamics allow nonlocal estimator variance to be evaluated independently of full operator learning against exact Fourier solutions. Figure~\ref{fig:theorem1} confirms both predictions of Theorem~\ref{thm:mis}: missing the modal core causes single-channel $\mathrm{CV}^2$ to grow as $|x|^{1+\alpha}$ on 1D OU, more steeply on Duffing, and as $\|x\|_2^{5.5}$ in 4D. By contrast, Dual-Defensive MIS preserves bounded $\mathcal{O}(1)$ relative variance across the $(\omega, \alpha)$ phase diagram and attains empirical budget slopes $-1.102$ (OU) and $-1.032$ (Duffing) at $x = 12$, matching $\mathcal{O}(N_{\min}^{-1})$ (additional radii and $R^2$ fits appear in Appendix~\ref{sec:S5}).

\begin{figure}[pos=!htbp]
  \centering
  \includegraphics[width=\linewidth]{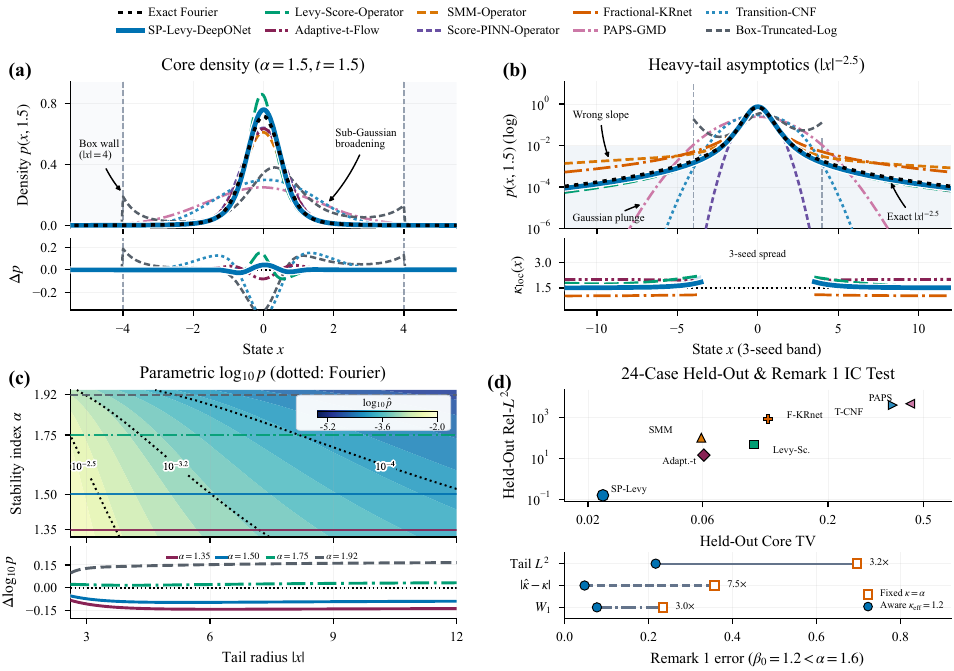}
  \caption{1D $\alpha$-stable OU diagnostics: (a)~core density, (b)~tails and three-seed exponent, (c)~parametric continuum error, and (d)~held-out generalization and Remark~\ref{rem:ic_tail} checks.}
  \label{fig:bench0}
\end{figure}

Across varying drift stiffness, diffusivity, stability index, and jump intensity on the 1D $\alpha$-stable OU family (Table~\ref{tab:benchmark0_ou} and Figure~\ref{fig:bench0}), SP-Levy-DeepONet preserves strict positivity and near-machine whole-space mass conservation while attaining the lowest core and tail errors. Competing baselines exhibit the structural failure modes illustrated in Figure~\ref{fig:bench0}: adaptive and score operators drift in the outer wings without CKM anchoring, sub-Gaussian surrogates decay exponentially, box truncation piles omitted probability at the boundary, and soft penalties leak mass while producing negative densities.

\begin{table}[width=\linewidth,pos=!htbp]
\centering
\caption{Benchmark~0 accuracy and conservation metrics on the parametric 1D $\alpha$-stable Ornstein--Uhlenbeck PIDE across six test regimes.}
\label{tab:benchmark0_ou}
\small
\setlength{\tabcolsep}{4.5pt}
\begin{adjustbox}{max width=\linewidth}
\begin{tabular}{lccccccc}
\toprule
\relax Method & Mass Viol.\ $\downarrow$ & Neg.\ (\%) $\downarrow$ & TV $\downarrow$ & KL $\downarrow$ & $W_1$ $\downarrow$ & Tail Rel-$L^2$ $\downarrow$ & $|\hat{\kappa}-\kappa|$ $\downarrow$ \\
\midrule
\relax SP-Levy-DeepONet & 1.58e-11 & 0.00 & 0.0193 & 0.0023 & 0.0226 & 0.1604 & 0.064 \\
\relax Levy-Score-Operator & 1.78e-10 & 0.00 & 0.0876 & 0.0259 & 0.0783 & 56.4861 & 0.406 \\
\relax Adaptive-t-Flow & 3.45e-16$^\dagger$ & 0.00 & 0.0540 & 0.0131 & 0.0746 & 17.6628 & 0.664 \\
\relax SMM-Operator & 1.66e-10 & 0.00 & 0.0649 & 0.0241 & 0.4477 & 97.5424 & 1.537 \\
\relax Score-PINN-Operator & 2.10e-16 & 0.00 & 0.1634 & 0.2849 & 0.2469 & 251.8431 & 29.364 \\
\relax Fractional-KRnet & 4.44e-16$^\dagger$ & 0.00 & 0.0966 & 0.0672 & 0.3949 & 965.1584 & 0.485 \\
\relax PAPS-GMD & 2.16e-16 & 0.00 & 0.4176 & 0.5054 & 0.6924 & 5322.6180 & 19.761 \\
\relax Transition-CNF & 1.36e-16$^\dagger$ & 0.00 & 0.3488 & 0.4080 & 0.4902 & 3867.3621 & 27.421 \\
\relax Box-Truncated-Log & 8.70e-08 & 0.00 & 0.2169 & 0.4739 & 0.4683 & 941.1424 & -- \\
\relax Soft-Penalty-DeepONet & 8.01e+01 & 5.58 & 0.6100 & 1.0754 & 3.3325 & 3954.6153 & 3.060 \\
\bottomrule
\end{tabular}
\end{adjustbox}
\par\vspace{2pt}{\footnotesize $^\dagger$Double-precision flow bijection round-trip error $\max\|T(T^{-1}(x)) - x\|_\infty$ (exact analytical unit mass).}
\end{table}

\subsubsection{Generalization and Initial-Condition Identifiability}

Across unseen parameter tuples and initial profiles inside the training range, SP-Levy-DeepONet maintains comparable tail accuracy despite modest global error increases and outperforms the adaptive heavy-tailed baseline. Independent training seeds yield reproducible density predictions with greater variability in the fitted decay exponent (Figure~\ref{fig:bench0}(d) and Appendix~\ref{sec:S6_1}).
The matched-sensor test further shows that initial profiles with nearly indistinguishable $64$-sensor interior values can differ in far-field decay; explicit initial-tail conditioning via Remark~\ref{rem:ic_tail} reduces both tail error and exponent discrepancy. Architecture~A maintains low optimization-enforced initial error $E_{\mathrm{IC}}$ across seen and bimodal profiles, whereas Architecture~B matches Gaussian initial conditions to machine roundoff. Single-parameter extrapolation strictly outside the training domain likewise preserves unit mass, positivity, and low tail error (Appendix~\ref{sec:S6_1}).

\subsection{Bistability and Nonlinear Confinement}
\label{subsec:bench1}

\begin{figure}[pos=!htbp]
  \centering
  \includegraphics[width=\linewidth]{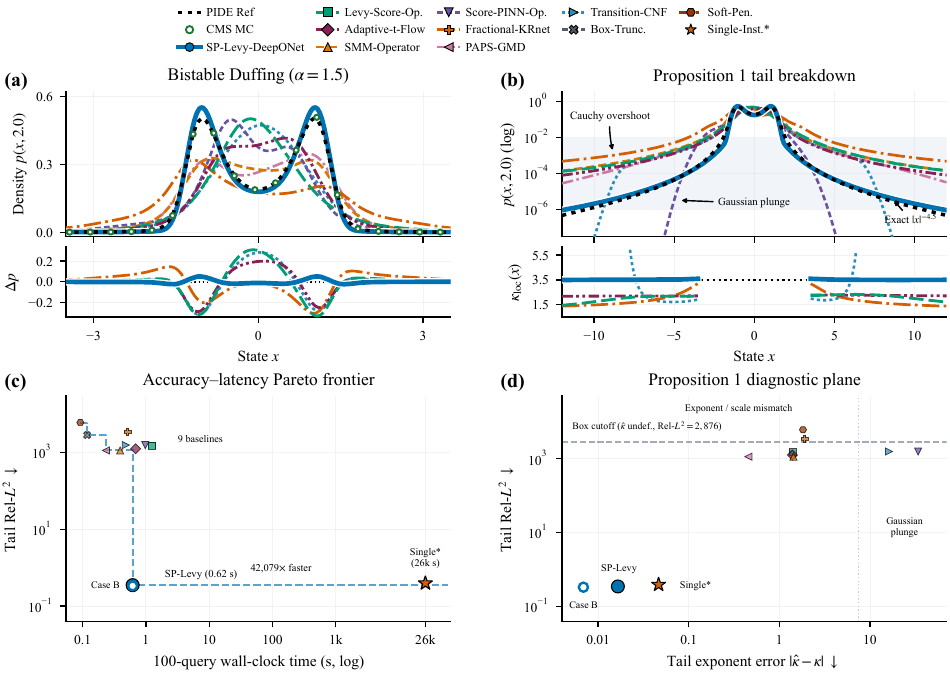}
  \caption{Bistable Duffing comparison on Case~B ($\alpha = 1.5$, $t = 2.0$): (a)~core density, (b)~tail breakdown and exponent, (c)~Pareto frontier, and (d)~Proposition~\ref{prop:impossibility} diagnostic plane.}
  \label{fig:bench1_6m}
\end{figure}

Bistable Duffing dynamics test competing probability wells and tail decay under quartic confinement ($\gamma = 3$, drift $f(x) = ax - bx^3$) against Crank--Nicolson and Chambers--Mallows--Stuck MC references~\cite{chambers1976simulating}. Comparing eleven methods in Table~\ref{tab:duffing_6methods} and Figure~\ref{fig:bench1_6m} isolates the structural limitations proved in Proposition~\ref{prop:impossibility} (extended soft-penalty and box-truncation diagnostics appear in Appendix~\ref{sec:S6_2}). Sub-Gaussian and unanchored operators capture high-probability modes at unit mass yet fail in the outer tails, whereas Cauchy-base flows overshoot the $|x|^{-(3+\alpha)}$ wing. Combining whole-space normalization with the analytical tail envelope, SP-Levy-DeepONet achieves the lowest core and tail errors without per-query retraining. It breaks even against Single-Instance-PINN* at $N_q^* = 5$ queries and occupies the sub-second Pareto corner of Figure~\ref{fig:bench1_6m}(c) (amortized runtime breakdown in Appendix~\ref{sec:S6_2}).

\begin{table}[width=\linewidth,pos=!htbp]
\centering
\caption{Benchmark~1 comparison across eleven methods on the 1D nonlinear Duffing PIDE ($^\ddagger$Case~B zero-retraining inference; $^*$Case~B per-query retraining).}
\label{tab:duffing_6methods}
\footnotesize
\setlength{\tabcolsep}{4.0pt}
\begin{adjustbox}{max width=\linewidth}
\begin{tabular}{lcccccccc}
\toprule
\relax Method & Mass Viol.\ $\downarrow$ & Neg.\ (\%) $\downarrow$ & TV $\downarrow$ & KL $\downarrow$ & $W_1$ $\downarrow$ & Tail Rel-$L^2$ $\downarrow$ & $|\hat{\kappa}-\kappa|$ $\downarrow$ & 100-Query (s) $\downarrow$ \\
\midrule
\relax SP-Levy-DeepONet & 4.06e-14 & 0.00 & 0.0869 & 0.0335 & 0.0879 & 0.352 & 0.017 & 0.618 \\
\relax Levy-Score-Operator & 8.15e-14 & 0.00 & 0.2395 & 0.2007 & 0.2895 & 1519.826 & 1.411 & 1.251 \\
\relax Adaptive-t-Flow & 8.14e-17$^\dagger$ & 0.00 & 0.2063 & 0.1478 & 0.2490 & 1260.142 & 1.393 & 0.689 \\
\relax SMM-Operator & 6.23e-13 & 0.00 & 0.1437 & 0.0856 & 0.2143 & 1144.687 & 1.431 & 0.392 \\
\relax Score-PINN-Operator & 1.11e-16 & 0.00 & 0.2390 & 0.1944 & 0.2865 & 1572.249 & 33.967 & 0.981 \\
\relax Fractional-KRnet & 1.04e-16$^\dagger$ & 0.00 & 0.2824 & 0.2998 & 0.6501 & 3497.561 & 1.900 & 0.515 \\
\relax PAPS-GMD & 8.14e-17 & 0.00 & 0.1274 & 0.0728 & 0.1697 & 1142.533 & 0.455 & 0.234 \\
\relax Transition-CNF & 4.23e-15$^\dagger$ & 0.00 & 0.2165 & 0.1686 & 0.2483 & 1578.263 & 16.250 & 0.483 \\
\relax Box-Truncated-Log & 8.10e-08 & 0.00 & 0.2578 & 0.2473 & 0.3317 & 2876.045 & -- & 0.118 \\
\relax Soft-Penalty-DeepONet & 1.23e+02 & 0.09 & 0.4823 & 0.6905 & 1.6678 & 6107.425 & 1.822 & 0.092 \\
\midrule
\relax SP-Levy-DeepONet (Case B)$^\ddagger$ & 5.94e-14 & 0.00 & 0.0792 & 0.0342 & 0.0627 & 0.306 & 0.016 & 0.618 \\
\relax Single-Instance-PINN* & 4.04e-09 & 0.00 & 0.2069 & 0.1451 & 0.2058 & 0.394 & 0.046 & 26004.8 \\
\bottomrule
\end{tabular}
\end{adjustbox}
\par\vspace{2pt}{\footnotesize $^\dagger$Double-precision flow bijection round-trip error $\max\|T(T^{-1}(x)) - x\|_\infty$ (exact analytical unit mass).}
\end{table}

\subsection{Asymmetric Jump Dynamics and Exponential Tails}
\label{subsec:bench2}

\begin{figure}[pos=!htbp]
  \centering
  \includegraphics[width=\linewidth]{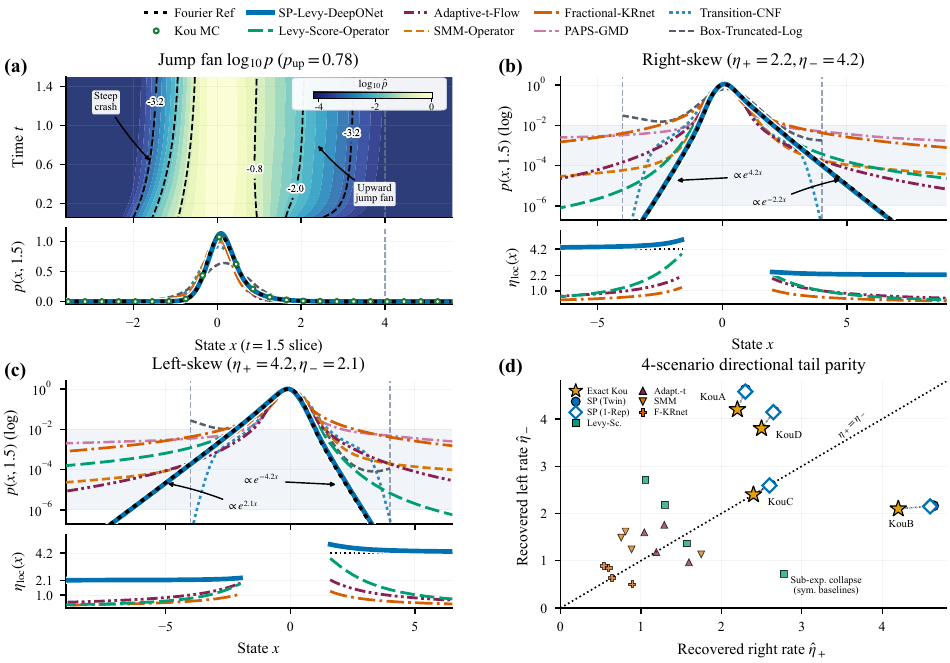}
  \caption{1D asymmetric Kou diagnostics: (a)~spatiotemporal jump fan and modal slice, (b)~right-skewed tails, (c)~left-skewed crash tails, and (d)~four-scenario directional rate parity.}
  \label{fig:bench2_kou}
\end{figure}

Asymmetric 1D Kou jump-diffusions~\cite{kou2002jump} test directional exponential decay where Score-fPINN~\cite{hu2024scorefpinn} does not apply because Eq.~\eqref{eq:kou_measure} breaks kernel symmetry. Across skewed, symmetric, and no-jump limits against exact Fourier and MC references (Table~\ref{tab:benchmark2_kou} and Figure~\ref{fig:bench2_kou}), the two-sided envelope in Eq.~\eqref{eq:kou_env_full} enables SP-Levy-DeepONet to track left- and right-skewed wings simultaneously at machine-level unit mass. Comparing single-replicate training with twin-replicate debiasing reveals a metric-dependent trade-off: independent replicates improve core TV and KL accuracy, whereas the single-replicate schedule retains slightly lower tail and slope errors (Appendices~\ref{app:circulant_twin} and~\ref{sec:S6_3}).

\begin{table}[width=\linewidth,pos=!htbp]
\centering
\caption{Benchmark~2 accuracy and conservation metrics on the parametric 1D asymmetric Kou jump-diffusion PIDE across five test scenarios.}
\label{tab:benchmark2_kou}
\footnotesize
\setlength{\tabcolsep}{4.5pt}
\begin{adjustbox}{max width=\linewidth}
\begin{tabular}{lccccccc}
\toprule
\relax Method & Mass Viol.\ $\downarrow$ & Neg.\ (\%) $\downarrow$ & TV $\downarrow$ & KL $\downarrow$ & $W_1$ $\downarrow$ & Tail Rel-$L^2$ $\downarrow$ & Asym.\ Slope Err.\ $\downarrow$ \\
\midrule
\relax SP-Levy-DeepONet & 2.74e-16 & 0.00 & 0.0259 & 0.0024 & 0.0204 & 0.109 & 0.267 \\
\relax SP-Levy-DeepONet (Single-Rep.) & 2.52e-16 & 0.00 & 0.0342 & 0.0041 & 0.0228 & 0.100 & 0.235 \\
\relax Levy-Score-Operator & 1.80e-09 & 0.00 & 0.0482 & 0.0133 & 0.0493 & 92.975 & 1.412 \\
\relax Adaptive-t-Flow & 1.18e-16$^\dagger$ & 0.00 & 0.0408 & 0.0217 & 0.0643 & 145.617 & 1.779 \\
\relax SMM-Operator & 4.00e-16 & 0.00 & 0.0601 & 0.0211 & 0.0680 & 44.571 & 1.733 \\
\relax Fractional-KRnet & 8.88e-17$^\dagger$ & 0.00 & 0.1297 & 0.1069 & 0.4334 & 1774.273 & 2.285 \\
\relax PAPS-GMD & 2.52e-16 & 0.00 & 0.0948 & 0.0710 & 0.4416 & 1062.843 & 2.550 \\
\relax Transition-CNF & 1.33e-16$^\dagger$ & 0.00 & 0.1551 & 0.0916 & 0.1473 & 417.311 & 2.681 \\
\relax Box-Truncated-Log & 7.03e-08 & 0.00 & 0.1182 & 0.0674 & 0.1384 & 612.462 & 2.306 \\
\relax Soft-Penalty-DeepONet & 2.48e+01 & 1.61 & 0.7582 & 1.8637 & 3.8018 & 12113.670 & 2.670 \\
\midrule
\relax Score-fPINN & \multicolumn{7}{c}{Not applicable (symmetric fractional Laplacian only)} \\
\bottomrule
\end{tabular}
\end{adjustbox}
\par\vspace{2pt}{\footnotesize $^\dagger$Double-precision flow bijection round-trip error $\max\|T(T^{-1}(x)) - x\|_\infty$ (exact analytical unit mass).}
\end{table}

\subsection{Multidimensional Dependence and Parameter Recovery}
\label{subsec:bench3}

\begin{figure}[pos=!htbp]
  \centering
  \includegraphics[width=\linewidth]{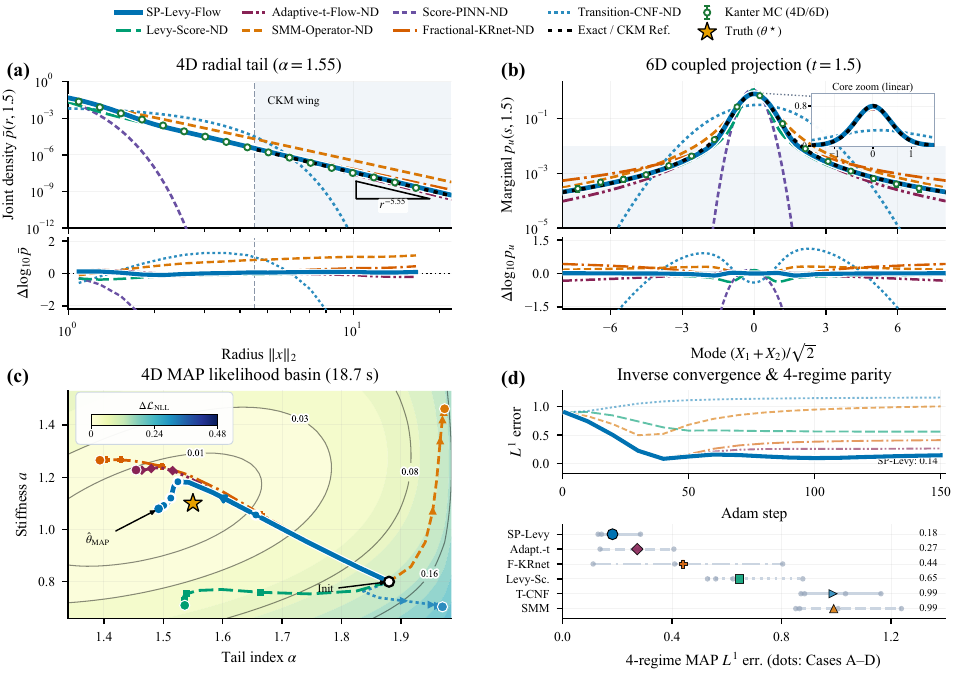}
  \caption{High-dimensional coupled OU evaluation: (a)~4D radial tail, (b)~6D marginal with linear zoom, (c)~4D likelihood basin, and (d)~three-parameter convergence and four-regime parity.}
  \label{fig:bench3_highdim}
\end{figure}

Coupled 4D and 6D $\alpha$-stable ring oscillators ($f_i(x) = -a x_i + c((x_{i-1}+x_{i+1})/2 - x_i)$, with $a > 0$ and $c \ge 0$) test high-dimensional dependence against Kanter MC~\cite{kanter1975stable} and the exact non-separable characteristic function $\phi_{\mathrm{iso}}$ in Eq.~\eqref{eq:exact_iso_cf}. Architecture~B (SP-Levy-Flow) enforces strict positivity, double-precision invertibility, and accurate nine-decade radial slopes; it outperforms the adaptive heavy-tailed flow in projected tail accuracy and reduces joint $\mathrm{CF\text{-}RMSE}$ below the separable-modal reference discrepancy (Table~\ref{tab:multidim_merged} and Figure~\ref{fig:bench3_highdim}(a)--(b)). Adaptive-t-Flow-ND retains slight advantages in selected 6D $\mathrm{SW}_1$ and radial first-moment metrics. This contrast shows why joint and marginal diagnostics complement each other.

\begin{table}[width=\linewidth,pos=!htbp]
\centering
\caption{High-dimensional conservation, projected accuracy, radial tail error, joint characteristic-function error, and sliced transport on 4D and 6D coupled OU oscillators.}
\label{tab:multidim_merged}
\footnotesize
\setlength{\tabcolsep}{4.0pt}
\begin{adjustbox}{max width=\linewidth}
\begin{tabular}{clccccccc}
\toprule
\multicolumn{9}{l}{Panel A: Whole-space conservation, projected distributional accuracy, radial tail error, and training time} \\
\midrule
\relax Dim.\ & Method & Mass Viol.\ $\downarrow$ & Neg.\ (\%) $\downarrow$ & Proj.\ TV $\downarrow$ & Proj.\ $W_1$ $\downarrow$ & Tail Rel-$L^2$ $\downarrow$ & $|\hat{\beta}_{\mathrm{rad}} - (d+\alpha)|$ $\downarrow$ & Train (s) \\
\midrule
\relax $d=4$ & SP-Levy-Flow & 2.84e-14$^\dagger$ & 0.00 & 0.0138 & 0.0439 & 0.091 & 0.002 & 112.1 \\
\relax  & Levy-Score-ND & 6.68e-03 & 0.00 & 0.1275 & 0.1717 & 0.261 & 0.459 & 432.6 \\
\relax  & Adaptive-t-Flow-ND & 7.11e-15$^\dagger$ & 0.00 & 0.0216 & 0.0493 & 0.229 & 0.443 & 109.7 \\
\relax  & SMM-Operator-ND & 1.42e-08 & 0.00 & 0.2318 & 0.7144 & 48.126 & 0.514 & 72.1 \\
\relax  & Score-PINN-ND & 8.05e-03 & 0.00 & 0.1451 & 0.1914 & 0.996 & 5.667 & 363.2 \\
\relax  & Fractional-KRnet-ND & 5.68e-14$^\dagger$ & 0.00 & 0.0290 & 0.0527 & 3.217 & 0.666 & 104.8 \\
\relax  & PAPS-GMD-ND & 1.53e-08 & 0.00 & 0.3802 & 0.5481 & 18.680 & 5410.719 & 72.5 \\
\relax  & Transition-CNF-ND & 1.78e-15$^\dagger$ & 0.00 & 0.3966 & 0.6765 & 19.723 & 802.998 & 103.8 \\
\relax  & Soft-Penalty-DeepONet-ND & 1.39e+01 & 43.10 & 2.0007 & 14.0756 & 2778.545 & -- & 5.5 \\
\midrule
\relax $d=6$ & SP-Levy-Flow & 7.11e-14$^\dagger$ & 0.00 & 0.0263 & 0.0674 & 0.074 & 0.002 & 121.4 \\
\relax  & Levy-Score-ND & 3.28e-03 & 0.00 & 0.1235 & 0.1557 & 0.277 & 0.552 & 461.4 \\
\relax  & Adaptive-t-Flow-ND & 5.33e-15$^\dagger$ & 0.00 & 0.0338 & 0.0731 & 0.325 & 0.651 & 129.8 \\
\relax  & SMM-Operator-ND & 1.81e-08 & 0.00 & 0.1509 & 0.3354 & 21.175 & 0.244 & 78.9 \\
\relax  & Score-PINN-ND & 9.91e-03 & 0.00 & 0.1512 & 0.2806 & 0.997 & 7.668 & 369.5 \\
\relax  & Fractional-KRnet-ND & 4.55e-13$^\dagger$ & 0.00 & 0.0548 & 0.0944 & 9.986 & 0.678 & 118.9 \\
\relax  & PAPS-GMD-ND & 1.55e-08 & 0.00 & 0.3696 & 0.5215 & 16.743 & 5408.687 & 83.2 \\
\relax  & Transition-CNF-ND & 1.78e-15$^\dagger$ & 0.00 & 0.4171 & 0.6286 & 24.614 & 694.404 & 123.3 \\
\relax  & Soft-Penalty-DeepONet-ND & 1.28e+03 & 20.56 & 246.3975 & 3546.6786 & 428322.738 & -- & 5.4 \\
\bottomrule
\end{tabular}
\end{adjustbox}
\par\vspace{5pt}
\begin{adjustbox}{max width=\linewidth}
\begin{tabular}{clccc}
\toprule
\multicolumn{5}{l}{Panel B: Joint characteristic-function error, sliced Wasserstein distance, and radial first-moment error ($t = 1.5$)} \\
\midrule
\relax Dim.\ & Method & $\mathrm{CF\text{-}RMSE} \downarrow$ & $\mathrm{SW}_1 \downarrow$ & $\mathbb{E}[\|X\|_2]$ Rel.\ Err.\ $\downarrow$ \\
\midrule
\relax $d=4$ & SP-Levy-Flow & 0.0153 & 0.0440 & 0.0103 \\
\relax  & Adaptive-t-Flow-ND & 0.0359 & 0.0591 & 0.0511 \\
\relax  & Fractional-KRnet-ND & 0.0397 & 0.2964 & 0.6319 \\
\relax  & SMM-Operator-ND & 0.2561 & 2.6510 & 6.3218 \\
\relax  & PAPS-GMD-ND & 0.5373 & 0.6681 & 1.4798 \\
\relax  & Transition-CNF-ND & 0.4688 & 0.6337 & 1.4231 \\
\relax  & Levy-Score-ND & 0.1099 & 0.1288 & 0.1509 \\
\midrule
\relax $d=6$ & SP-Levy-Flow & 0.0163 & 0.0670 & 0.0750 \\
\relax  & Adaptive-t-Flow-ND & 0.0426 & 0.0651 & 0.0545 \\
\relax  & Fractional-KRnet-ND & 0.0636 & 0.5524 & 1.3569 \\
\relax  & SMM-Operator-ND & 0.1048 & 0.1786 & 0.3712 \\
\relax  & PAPS-GMD-ND & 0.4915 & 0.6776 & 1.3469 \\
\relax  & Transition-CNF-ND & 0.4934 & 0.7746 & 1.6750 \\
\relax  & Levy-Score-ND & 0.1112 & 0.1121 & 0.2143 \\
\bottomrule
\end{tabular}
\end{adjustbox}
\par\vspace{2pt}{\footnotesize $^\dagger$Double-precision flow bijection round-trip error $\max\|T(T^{-1}(x)) - x\|_\infty$ (exact analytical unit mass).}
\end{table}

Beyond forward prediction, the frozen flow supports maximum a posteriori parameter identification via differentiable snapshot likelihood optimization without retraining (Figure~\ref{fig:bench3_highdim}(c)--(d)). Across the four test regimes, SP-Levy-Flow attains the lowest aggregate calibration error; individual parameter estimates remain configuration-sensitive, however, and curvature-based Hessian standard errors neglect surrogate approximation error (detailed table and Fisher-matrix diagnostics in Appendix~\ref{sec:S6_4}).

\subsection{Directional Tail Structure under Nonlinear Coupling}
\label{subsec:bench4}

\begin{figure}[pos=!htbp]
  \centering
  \includegraphics[width=\linewidth]{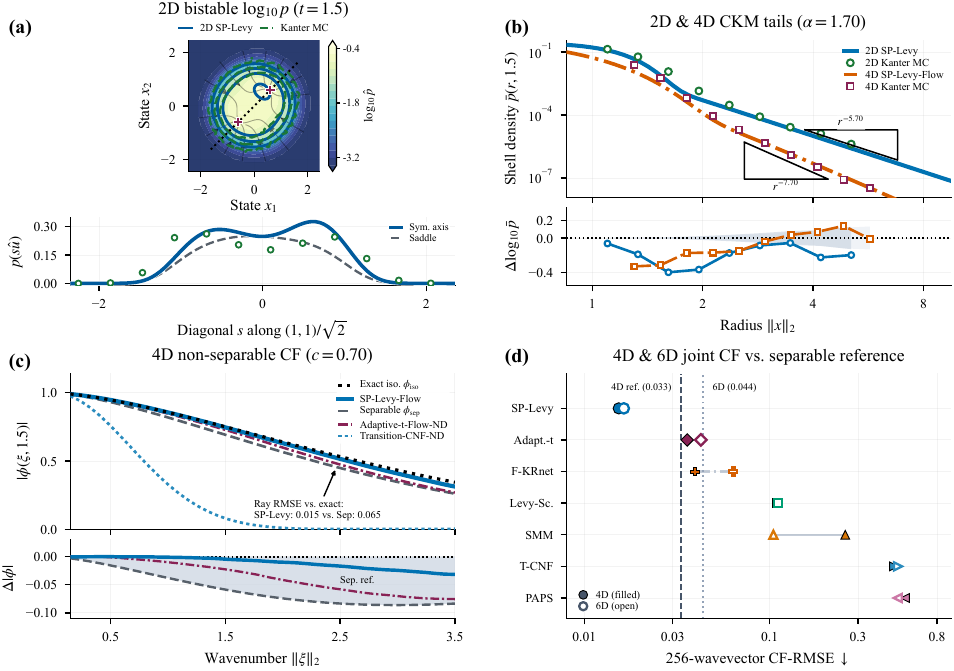}
  \caption{Multidimensional diagnostics at $t = 1.5$: (a)~2D Duffing contours and slice, (b)~2D and 4D tails, (c)~4D characteristic-function ray, and (d)~4D/6D joint coupling parity.}
  \label{fig:bench4_nonlinear}
\end{figure}

Coupled radial-quartic Duffing oscillators ($f_i(x) = a x_i + c((x_{i-1}+x_{i+1})/2 - x_i) - b \|x\|_2^2 x_i$ with $\gamma = 3$) in 2D (Architecture~A) and 4D (Architecture~B) test nonlinear double-well geometry alongside quartic radial decay $\|x\|_2^{-(d+\alpha+2)}$ against tamed-Euler Kanter MC (Table~\ref{tab:rev_nonlinear_nd} and Figure~\ref{fig:bench4_nonlinear}). Both architectures recover bimodal core contours, avoid soft-penalty negativity, and lower sliced transport and radial tail errors relative to adaptive flow baselines, while 2D discrete mass errors vanish under polar quadrature refinement (Appendix~\ref{sec:S5}).

\begin{table}[width=\linewidth,pos=!htbp]
\centering
\caption{Benchmark~4 conservation, transport, and radial tail metrics on 2D and 4D nonlinear coupled Duffing oscillators.}
\label{tab:rev_nonlinear_nd}
\footnotesize
\setlength{\tabcolsep}{4.0pt}
\begin{adjustbox}{max width=\linewidth}
\begin{tabular}{clcccccc}
\toprule
\relax Dim.\ & Method & Mass Viol.\ $\downarrow$ & Neg.\ (\%) $\downarrow$ & $\mathrm{SW}_1 \downarrow$ & Shell Tail Rel-$L^2$ $\downarrow$ & $|\hat{\beta}_{\mathrm{rad}} - (d+\alpha+2)|$ $\downarrow$ & Train (s) \\
\midrule
\relax $d=2$ & 2D SP-Levy-DeepONet & 1.79e-04 & 0.00 & 0.0820 & 0.401 & 0.000 & 485.3 \\
\relax  & 2D Adaptive-t-Flow-ND & 3.55e-15$^\dagger$ & 0.00 & 0.1980 & 17.239 & 1.549 & 169.5 \\
\relax  & 2D Fractional-KRnet-ND & 2.27e-13$^\dagger$ & 0.00 & 1.5732 & 43.929 & 2.221 & 150.5 \\
\relax  & 2D Transition-CNF-ND & 5.33e-15$^\dagger$ & 0.00 & 1.9464 & 230.839 & 12.781 & 145.6 \\
\relax  & 2D Soft-Penalty-DeepONet & 1.04e+00 & 13.88 & -- & 866.095 & -- & 28.5 \\
\midrule
\relax $d=4$ & SP-Levy-Flow & 1.33e-15$^\dagger$ & 0.00 & 0.0720 & 0.285 & 0.027 & 238.0 \\
\relax  & Adaptive-t-Flow-ND & 7.11e-15$^\dagger$ & 0.00 & 0.1722 & 17.105 & 1.368 & 129.5 \\
\relax  & Fractional-KRnet-ND & 5.68e-14$^\dagger$ & 0.00 & 2.1993 & 27.239 & 2.002 & 117.1 \\
\relax  & Transition-CNF-ND & 5.33e-15$^\dagger$ & 0.00 & 2.1017 & 195.633 & 10.012 & 98.6 \\
\relax  & Soft-Penalty-DeepONet-ND & 2.79e+01 & 13.55 & -- & 10380.573 & -- & 16.1 \\
\bottomrule
\end{tabular}
\end{adjustbox}
\par\vspace{2pt}{\footnotesize $^\dagger$Double-precision flow bijection round-trip error $\max\|T(T^{-1}(x)) - x\|_\infty$ (exact analytical unit mass).}
\end{table}

Consistent with Proposition~\ref{prop:arch_invariants}, separating the base index, outer affine and Fourier scaling, and localized coupling yields radial exponents matching $d + \kappa$ across twelve coupled OU rays and sixteen coupled Duffing rays, alongside close tracking of $C_{\mathrm{true}}(\omega_k, t)$ in Eq.~\eqref{eq:true_dir_prefactor} without directional fitting (Table~\ref{tab:directional_tails}). On nonlinear Duffing, accurate decay exponents nevertheless coexist with finite-radius shell-density discrepancies (Tables~\ref{tab:rev_nonlinear_nd}--\ref{tab:directional_tails}; held-out PIDE residual audits in Appendix~\ref{sec:S5}). This gap between asymptotic slope accuracy and finite-threshold density fidelity motivates the extreme-event analysis in Section~\ref{subsec:rare_events}.

\begin{table}[width=\linewidth,pos=!htbp]
\centering
\caption{Ray-wise tail exponents and finite-radius directional prefactor estimates compared with analytical L\'evy-pushforward coefficients.}
\label{tab:directional_tails}
\footnotesize
\setlength{\tabcolsep}{3.6pt}
\begin{adjustbox}{max width=\linewidth}
\begin{tabular}{lccccccccc}
\toprule
\relax Benchmark & Dim. & True $d{+}\kappa$ & Min $\hat{\beta}_k$ & Mean $\hat{\beta}_k$ & Max $\hat{\beta}_k$ & $\max_k |\hat{\beta}_k - (d{+}\kappa)|$ & $\mathrm{SD}_k(\log\hat{C}_k)$ & $E_C \downarrow$ & $\mathrm{Corr}(\log C) \uparrow$ \\
\midrule
\relax Coupled OU & 4D & 5.55 & 5.543 & 5.548 & 5.555 & 0.007 & 0.387 & 0.087 & 0.989 \\
\relax Coupled OU & 6D & 7.55 & 7.541 & 7.548 & 7.557 & 0.009 & 0.551 & 0.119 & 0.991 \\
\relax Coupled Duffing & 2D & 5.50 & 5.498 & 5.499 & 5.500 & 0.002 & 0.002 & -- & -- \\
\relax Coupled Duffing & 4D & 7.50 & 7.403 & 7.485 & 7.736 & 0.236 & 0.236 & -- & -- \\
\bottomrule
\end{tabular}
\end{adjustbox}
\end{table}

\FloatBarrier
\subsection{Rare-Event Inference and Directional Reliability}
\label{subsec:rare_events}

Beyond grid evaluation, SP-Levy-Flow provides a zero-retraining generative sampler when exceedance probabilities fall below $10^{-4}$ and trajectory MC suffers hit sparsity. Conditioning radially on $\|z\|_2 \ge r_0$ inside the diffeomorphism $X = T_{\psi(\Phi, t)}(Z)$ directs samples into the extreme shell.

\subsubsection{Asymptotic Excursion Laws and Defensive Sampling}

Directional regular variation connects the preserved asymptotic tail law to extreme-event probabilities, limiting excursion directions, higher-order severity moments, and general homogeneous limit-state failures (complete proofs appear in Appendices~\ref{sec:S7_1}--\ref{sec:S7_3}).

\begin{corollary}[Asymptotic Radial Mean-Excess Law]
\label{cor:mean_excess}
Let $\hat{p}(\cdot, t; \Phi)$ satisfy Proposition~\ref{prop:arch_invariants}(ii) with $\kappa > 1$ (or pointwise directional regular variation $r^{d+\kappa} p(r\omega, t) \to C_t(\omega)$ bounded uniformly away from $0$ and $\infty$ on $\mathbb{S}^{d-1}$ for large $r$). With $C_R := \int_{\mathbb{S}^{d-1}} C_t(\omega; \Phi)\,\dd \sigma(\omega) \in (0, \infty)$, the radial density $f_R(r)$, survival probability $P(R \ge r)$, and conditional mean excess satisfy
\begin{equation}
  f_R(r) \sim C_R\,r^{-(\kappa + 1)}, \qquad
  P(R \ge r) \sim \frac{C_R}{\kappa}\,r^{-\kappa}, \qquad
  \E[R - r \mid R \ge r] \sim \frac{r}{\kappa - 1} \qquad (r \to \infty).
  \label{eq:mean_excess_law}
\end{equation}
\end{corollary}

\begin{corollary}[Asymptotic Angular Distribution and Higher-Order Excess Moments]
\label{cor:angular_moments}
Under Proposition~\ref{prop:arch_invariants}(ii), write $(R, \Omega_X) := (\|X_t\|_2, X_t / \|X_t\|_2)$ for $X_t \sim \hat{p}(\cdot, t; \Phi)$.
\begin{enumerate}
  \item[(i)] For any Borel angular sector $B \subseteq \mathbb{S}^{d-1}$ with $\sigma(B) > 0$,
  \begin{equation}
    \begin{aligned}
      P(R \ge r,\, \Omega_X \in B) &\sim \frac{r^{-\kappa}}{\kappa}\int_B C_t(\omega; \Phi)\,\dd\sigma(\omega), \\
      \lim_{r \to \infty} P(\Omega_X \in B \mid R \ge r) &= \frac{\int_B C_t(\omega; \Phi)\,\dd\sigma(\omega)}{\int_{\mathbb{S}^{d-1}} C_t(\omega; \Phi)\,\dd\sigma(\omega)}.
    \end{aligned}
    \label{eq:angular_excursion_law}
  \end{equation}
  \item[(ii)] For every moment order $q \in (0, \kappa)$,
  \begin{equation}
    \E\big[(R - r)^q \mid R \ge r\big] \sim r^q\,\frac{\Gamma(q + 1)\,\Gamma(\kappa - q)}{\Gamma(\kappa)} \qquad (r \to \infty),
    \label{eq:higher_excess_moments}
  \end{equation}
  reducing to Corollary~\ref{cor:mean_excess} at $q = 1$ ($\kappa > 1$) and giving conditional excess variance $\kappa\,r^2 / ((\kappa - 1)^2(\kappa - 2))$ when $\kappa > 2$.
\end{enumerate}
\end{corollary}

\begin{corollary}[Asymptotic Reliability Law for Star-Shaped and Quadratic Failure Regions]
\label{cor:star_shaped_reliability}
Under Proposition~\ref{prop:arch_invariants}(ii), let $h : \mathbb{S}^{d-1} \to [h_{\min}, h_{\max}]$ ($0 < h_{\min} \le h_{\max} < \infty$) define the homogeneous limit state $g(r\omega) := r / h(\omega)$ and failure domain $\mathcal{A}_u := \{x \in \R^d : g(x) \ge u\}$.
\begin{enumerate}
  \item[(i)] As $u \to \infty$, for any Borel angular set $B \subseteq \mathbb{S}^{d-1}$,
  \begin{equation}
    \begin{aligned}
      P(\mathcal{A}_u) &\sim \frac{u^{-\kappa}}{\kappa}\int_{\mathbb{S}^{d-1}} C_t(\omega; \Phi)\,h(\omega)^{-\kappa}\,\dd\sigma(\omega), \\
      \lim_{u \to \infty} P(\Omega_X \in B \mid X_t \in \mathcal{A}_u) &= \frac{\int_B C_t(\omega; \Phi)\,h(\omega)^{-\kappa}\,\dd\sigma(\omega)}{\int_{\mathbb{S}^{d-1}} C_t(\xi; \Phi)\,h(\xi)^{-\kappa}\,\dd\sigma(\xi)},
    \end{aligned}
    \label{eq:star_shaped_reliability}
  \end{equation}
  while $\E[g(X_t) - u \mid g(X_t) \ge u] \sim u / (\kappa - 1)$ for $\kappa > 1$.
  \item[(ii)] For any symmetric positive-definite matrix $Q \succ 0$ and quadratic limit state $g_Q(x) = \sqrt{x^\top Q x}$ ($h(\omega) = (\omega^\top Q \omega)^{-1/2}$),
  \begin{equation}
    P(X_t^\top Q X_t \ge u^2) \sim \frac{u^{-\kappa}}{\kappa}\int_{\mathbb{S}^{d-1}} C_t(\omega; \Phi)\,(\omega^\top Q \omega)^{\kappa/2}\,\dd\sigma(\omega) \qquad (u \to \infty).
    \label{eq:quadratic_reliability}
  \end{equation}
\end{enumerate}
\end{corollary}

Corollaries~\ref{cor:mean_excess}--\ref{cor:star_shaped_reliability} separate the role of the decay exponent in excursion severity from that of directional prefactors $C_t(\omega; \Phi)$ in allocating probability across anisotropic failure regions. Blending the inverted incomplete Beta radial quantile on $\|z\|_2 \ge r_0$ with a defensive base share $\eta_{\mathrm{def}} = 0.05$ defines the normalized proposal $q_{\mathrm{tail}}(z)$, whose pushforward cancels all flow Jacobians identically,
\begin{equation}
  p_X(x) = p_Z(z)\,\big|\det \nabla_x T_{\psi(\Phi,t)}^{-1}(x)\big|, \quad
  q_X(x) = q_{\mathrm{tail}}(z)\,\big|\det \nabla_x T_{\psi(\Phi,t)}^{-1}(x)\big|
  \;\Longrightarrow\; \frac{p_X(x)}{q_X(x)} = \frac{p_Z(z)}{q_{\mathrm{tail}}(z)}.
  \label{eq:jacobian_cancel}
\end{equation}

\begin{proposition}[Bounded Likelihood Ratios and Bernstein Concentration under Defensive Conditioning]
\label{prop:bounded_is}
Let $q_{\mathrm{tail}}(z) = (1 - \eta_{\mathrm{def}})q_{\mathrm{shell}}(z) + \eta_{\mathrm{def}} p_Z(z)$ with $\eta_{\mathrm{def}} \in (0, 1)$ and weights $w(Z) = p_Z(Z) / q_{\mathrm{tail}}(Z)$ for $Z \sim q_{\mathrm{tail}}$. For any measurable excursion event $\mathcal{A} \subset \R^d$ with $P(\mathcal{A}) = \int_{\mathcal{A}} \hat{p}(x, t; \Phi)\,\dd x$:
\begin{enumerate}
  \item[(i)] $0 < w(z) \le \eta_{\mathrm{def}}^{-1}$ everywhere on $\R^d$ ($w(z) \le 20$ at $\eta_{\mathrm{def}} = 0.05$), and $\E_{q_{\mathrm{tail}}}[w(Z)^2] \le \eta_{\mathrm{def}}^{-1}$;
  \item[(ii)] for independent draws $Z_1, \dots, Z_{N_{\mathrm{gen}}} \sim q_{\mathrm{tail}}$, the estimator $\hat{P}(\mathcal{A}) = N_{\mathrm{gen}}^{-1}\sum_{i=1}^{N_{\mathrm{gen}}} w_i \mathbf{1}_{\mathcal{A}}(X_i)$ satisfies $\mathrm{Var}[\hat{P}(\mathcal{A})] \le P(\mathcal{A}) / (\eta_{\mathrm{def}} N_{\mathrm{gen}})$ and Bernstein concentration
  \begin{equation}
    P\Big(\big|\hat{P}(\mathcal{A}) - P(\mathcal{A})\big| \ge u\Big)
    \le 2\exp\left(-\frac{N_{\mathrm{gen}}\,u^2}{2\big(P(\mathcal{A})/\eta_{\mathrm{def}} + u/(3\eta_{\mathrm{def}})\big)}\right) \qquad (u > 0),
    \label{eq:bernstein_is}
  \end{equation}
  so a sufficient independent draw budget for $P(|\hat{P}(\mathcal{A}) - P(\mathcal{A})| \ge \delta P(\mathcal{A})) \le \epsilon$ ($\delta, \epsilon \in (0, 1)$) is
  \begin{equation}
    N_{\mathrm{gen}} \ge \frac{2\big(1 + \delta/3\big)}{\eta_{\mathrm{def}}\,\delta^2\,P(\mathcal{A})}\log\left(\frac{2}{\epsilon}\right)
    \label{eq:sample_complexity_is}
  \end{equation}
  (radial quantile stratification inside Algorithm~\ref{alg:inference_rare} preserves or lowers variance).
\end{enumerate}
\end{proposition}

Defensive conditioning bounds likelihood weights and exceedance-probability sampling uncertainty under the frozen learned model (proof and Algorithm~\ref{alg:inference_rare} in Appendices~\ref{sec:S7_4}--\ref{sec:S7_5}); it does not control operator approximation bias or establish concentration for unbounded severity ratios.

\subsubsection{Sampling Precision and Predictive Accuracy}

Across 4D coupled Duffing and 6D coupled OU at $t = 1$, defensive conditioning yields sub-second exceedance estimates with high tail effective sample size ($\mathrm{ESS}_{\mathrm{tail}}$) and narrow replication confidence intervals where fixed-budget MC starves (Table~\ref{tab:rare_events} and Figure~\ref{fig:rare_events}). On nonlinear 4D Duffing, extending training collocation into the outer domain shifts extreme exceedance toward the MC interval more effectively than deepening the flow from four to six coupling layers. Far-field predictive accuracy is therefore limited primarily by outer-domain PIDE enforcement, and accurate asymptotic decay alone does not ensure finite-threshold precision.

\subsubsection{Excursion Severity and Reference Discretization}

\begin{figure}[pos=!htbp]
  \centering
  \includegraphics[width=\linewidth]{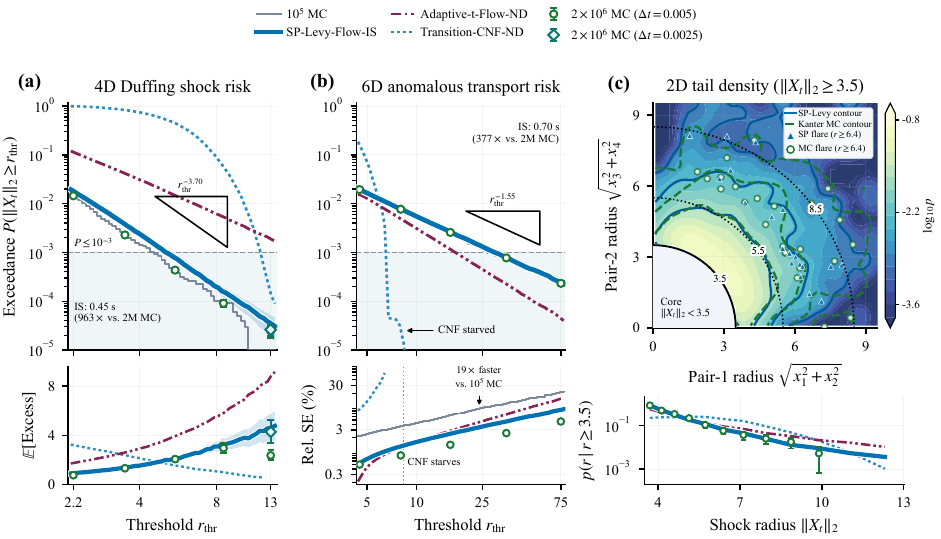}
  \caption{Zero-retraining generative rare-event estimation: (a)~4D Duffing exceedance and conditional mean excess, (b)~6D transport exceedance and relative error, and (c)~2D shock-shell contours and radial density.}
  \label{fig:rare_events}
\end{figure}

Because the 6D OU tail ($\kappa = 1.55 \in (1, 2)$) has finite mean yet infinite radial variance, we audit conditional severity using empirical quantiles, rescaled $m$-out-of-$n$ bootstrap intervals, and dimensionless ratios $\chi(r) := \big((\kappa - 1)/r\big)\,\widehat{\mathrm{Excess}}(r)$ and $\chi_q(r) := r^{-1}[\Gamma(\kappa)\widehat{\E}[(R - r)^q \mid R \ge r] / (\Gamma(q+1)\Gamma(\kappa-q))]^{1/q}$ (Appendix~\ref{sec:S8}). On 4D Duffing, Strang timestep refinement raises the discrete ceiling $R_{\max} = (b\Delta t)^{-1/2}$ without shifting exceedance probabilities and pushes MC mean excess toward continuous IS predictions ($\chi(r)$ and $\chi_2(r)$ near unity). Across baselines, sub-index $q = 1.25$ exhibits stronger finite-threshold sensitivity than $q = 1$ on 6D OU, Gaussian Transition-CNF-ND starves in the far tail, and Adaptive-t-Flow-ND overpredicts 4D exceedance (Figure~\ref{fig:rare_events}).

\subsubsection{Directional and Anisotropic Reliability}

We evaluate $45^\circ$ double cones ($B_{\mathrm{sync}}$ vs.\ $B_{\mathrm{alt}}$) and anisotropic quadratic limit states ($Q_{\mathrm{sync}}$ vs.\ $Q_{\mathrm{alt}}$) on 4D coupled OU (Table~\ref{tab:reliability_merged}) to test how finite-threshold reliability depends on failure-domain geometry. SP-Levy-Flow-IS reproduces preferential concentration toward synchronized eigenmodes across both thresholds; it overestimates sector contrast on double cones while matching MC and Corollary~\ref{cor:star_shaped_reliability} probabilities closely on quadratic surfaces.

\subsubsection{Differentiable Risk Sensitivities}

For fixed limit state $Q$, threshold $u$, and domain $\mathcal{A}$, differentiating the frozen-proposal log-likelihood ratio isolates distributional risk sensitivities via $\partial_{\theta_j}\log P_\theta(\mathcal{A}) = \E_{\hat{p}_\theta}[\partial_{\theta_j}\log \hat{p}(X_t, t; \Phi_\theta) \mid X_t \in \mathcal{A}]$. Automatic differentiation agrees with common-random-number finite differences and recovers the stronger coupling sensitivity of the anti-phase quadratic limit state predicted by Corollary~\ref{cor:star_shaped_reliability} (numerical sensitivity comparisons and uncertainty-quantification tables appear in Appendix~\ref{sec:S8}).

\begin{table}[width=\linewidth,pos=!htbp]
\centering
\caption{Representative single-run rare-event statistics matching Figure~\ref{fig:rare_events} ($N_{\mathrm{gen}} = 16{,}384$; replication intervals in Table~\ref{tab:rare_event_uq}; unrounded speedups; $^\ddagger$ refined $\Delta t = 0.0025$).}
\label{tab:rare_events}
\footnotesize
\setlength{\tabcolsep}{3.6pt}
\begin{adjustbox}{max width=\linewidth}
\begin{tabular}{llcccccc}
\toprule
\relax Application & Method & \multicolumn{2}{c}{Moderate Shock ($10^{-3}$)} & \multicolumn{2}{c}{Extreme Shock ($\sim 10^{-5}$--$10^{-4}$)} & \multicolumn{1}{c}{Time (s)} & Speedup \\
\cmidrule(lr){3-4} \cmidrule(lr){5-6}
\relax  &  & $\hat{P}(\|X_t\|_2 \ge r_{\mathrm{thr}})$ & $\E[\mathrm{Excess}]$ & $\hat{P}(\|X_t\|_2 \ge r_{\mathrm{thr}})$ & $\E[\mathrm{Excess}]$ & (16k / SDE) & (vs.\ $2\times 10^6$) \\
\midrule
\relax 4D Duffing & $2\times 10^6$ Kanter MC Ref. ($\Delta t = 0.005$) & 2.28e-03 & 1.314 & 2.45e-05 & 2.356 & 436.6 & 1$\times$ \\
\relax ($r=3.50, 13.00$) & $2\times 10^6$ Kanter MC Ref. ($\Delta t = 0.0025$) & 2.26e-03 & 1.353 & 2.60e-05 & 4.275 & 204.7$^\ddagger$ & -- \\
\relax  & $10^5$ Path MC & 2.43e-03 & 1.326 & 3.00e-05 & 3.175 & 21.8 & 20.0$\times$ \\
\relax  & SP-Levy-Flow-IS & 3.79e-03 & 1.360 & 3.46e-05 & 4.666 & 0.453 & 963$\times$ \\
\relax  & SP-Levy-Flow-IS (outer-ext.) & 2.88e-03 & 1.383 & 2.79e-05 & 4.609 & 0.096 & 4,542$\times$ ($2{,}132\times^\ddagger$) \\
\relax  & Adaptive-t-Flow-ND & 4.18e-02 & 2.588 & 1.88e-03 & 8.827 & 0.382 & 1,144$\times$ \\
\relax  & Transition-CNF-ND & 8.33e-01 & 2.373 & 1.78e-04 & 0.435 & 0.330 & 1,325$\times$ \\
\midrule
\relax 6D Transport & $2\times 10^6$ Kanter MC Ref. & 7.69e-03 & 13.380 & 2.33e-04 & 105.929 & 263.1 & 1$\times$ \\
\relax ($r=8.00, 75.00$) & $10^5$ Path MC & 7.85e-03 & 10.873 & 2.30e-04 & 64.256 & 13.2 & 20.0$\times$ \\
\relax  & SP-Levy-Flow-IS & 7.77e-03 & 13.916 & 2.40e-04 & 119.434 & 0.698 & 377$\times$ \\
\relax  & Adaptive-t-Flow-ND & 4.87e-03 & 7.297 & 4.50e-05 & 60.323 & 0.503 & 524$\times$ \\
\relax  & Transition-CNF-ND & 2.75e-05 & 0.410 & 0 (starved) & -- & 0.538 & 489$\times$ \\
\bottomrule
\end{tabular}
\end{adjustbox}
\end{table}
\begin{table}[width=\linewidth,pos=!htbp]
\centering
\caption{Zero-retraining 4D coupled OU directional cone and anisotropic quadratic limit-state reliability ($t = 1.0$) against Kanter MC and Corollaries~\ref{cor:angular_moments}--\ref{cor:star_shaped_reliability}.}
\label{tab:reliability_merged}
\footnotesize
\setlength{\tabcolsep}{3.6pt}
\begin{adjustbox}{max width=\linewidth}
\begin{tabular}{llccccccc}
\toprule
\multicolumn{9}{l}{Panel A: Angular-sector failure probabilities across $45^\circ$ double cones $B_{\mathrm{sync}}$ and $B_{\mathrm{alt}}$} \\
\midrule
\relax Threshold & Sector & OU Ref. (Cor.~2) & $\hat{P}_{\mathrm{IS}}$ & $\hat{P}_{\mathrm{MC}}$ & Share (IS / MC) & $\widehat{\mathrm{Ex}}_{\mathrm{IS}}$ & $\widehat{\mathrm{Ex}}_{\mathrm{MC}}$ & CKM $r/(\kappa{-}1)$ \\
\midrule
\relax $r \ge 10.0$ & All ($\mathbb{S}^3$) & 1.000 & 3.98e-03 & 3.87e-03 & 1.000 / 1.000 & 17.74 & 15.17 & 18.18 \\
\relax  & $B_{\mathrm{sync}}$ (low-$\mu_0$) & 0.302 & 1.28e-03 & 1.16e-03 & 0.320 / 0.299 & 17.87 & 15.75 & 18.18 \\
\relax  & $B_{\mathrm{alt}}$ (high-$\mu_2$) & 0.106 & 3.69e-04 & 4.16e-04 & 0.093 / 0.107 & 17.11 & 14.68 & 18.18 \\
\midrule
\relax $r \ge 25.0$ & All ($\mathbb{S}^3$) & 1.000 & 9.50e-04 & 9.57e-04 & 1.000 / 1.000 & 44.41 & 31.85 & 45.45 \\
\relax  & $B_{\mathrm{sync}}$ (low-$\mu_0$) & 0.302 & 3.02e-04 & 2.97e-04 & 0.318 / 0.310 & 45.40 & 32.76 & 45.45 \\
\relax  & $B_{\mathrm{alt}}$ (high-$\mu_2$) & 0.106 & 8.95e-05 & 1.09e-04 & 0.094 / 0.113 & 40.81 & 27.62 & 45.45 \\
\bottomrule
\end{tabular}
\end{adjustbox}
\par\vspace{5pt}
\begin{adjustbox}{max width=\linewidth}
\begin{tabular}{llccccccc}
\toprule
\multicolumn{9}{l}{Panel B: Anisotropic quadratic limit-state failure probabilities $g_Q(x) = \sqrt{x^\top Q x} \ge u$} \\
\midrule
\relax Threshold & Limit-State & $P_{\mathrm{OU}}$ (Cor.~3) & $\hat{P}_{\mathrm{IS}}$ & $\hat{P}_{\mathrm{MC}}$ & Sync/Alt Ratio ($\mathrm{IS}/\mathrm{MC}/\mathrm{OU}$) & $\widehat{\mathrm{Ex}}_{\mathrm{IS}}$ & $\widehat{\mathrm{Ex}}_{\mathrm{MC}}$ & CKM $u/(\kappa{-}1)$ \\
\midrule
\relax $u \ge 10.0$ & $g_{Q_{\mathrm{sync}}}(x)$ & 4.42e-03 & 4.76e-03 & 4.58e-03 & \multirow{2}{*}{1.21 / 1.19 / 1.18} & 17.78 & 15.21 & 18.18 \\
\relax  & $g_{Q_{\mathrm{alt}}}(x)$ & 3.75e-03 & 3.95e-03 & 3.84e-03 &  & 17.72 & 15.24 & 18.18 \\
\midrule
\relax $u \ge 25.0$ & $g_{Q_{\mathrm{sync}}}(x)$ & 1.07e-03 & 1.13e-03 & 1.07e-03 & \multirow{2}{*}{1.20 / 1.19 / 1.18} & 44.97 & 34.75 & 45.45 \\
\relax  & $g_{Q_{\mathrm{alt}}}(x)$ & 9.06e-04 & 9.42e-04 & 9.00e-04 &  & 44.43 & 34.60 & 45.45 \\
\bottomrule
\end{tabular}
\end{adjustbox}
\par\vspace{2pt}{\footnotesize Panel~A tests antipodally symmetric double cones $B_j = \{\omega \in \mathbb{S}^3 : |\langle \omega, v_j \rangle| \ge 1/\sqrt{2}\}$ of normalized uniform measure $1/2 - 1/\pi$.}
\end{table}

\FloatBarrier
\section{Component Analysis and Scientific Discussion}
\label{sec:ablations}

\subsection{Controlled Ablation Studies}
\label{subsec:ablations_results}

\begin{figure}[pos=!htbp]
  \centering
  \includegraphics[width=\linewidth]{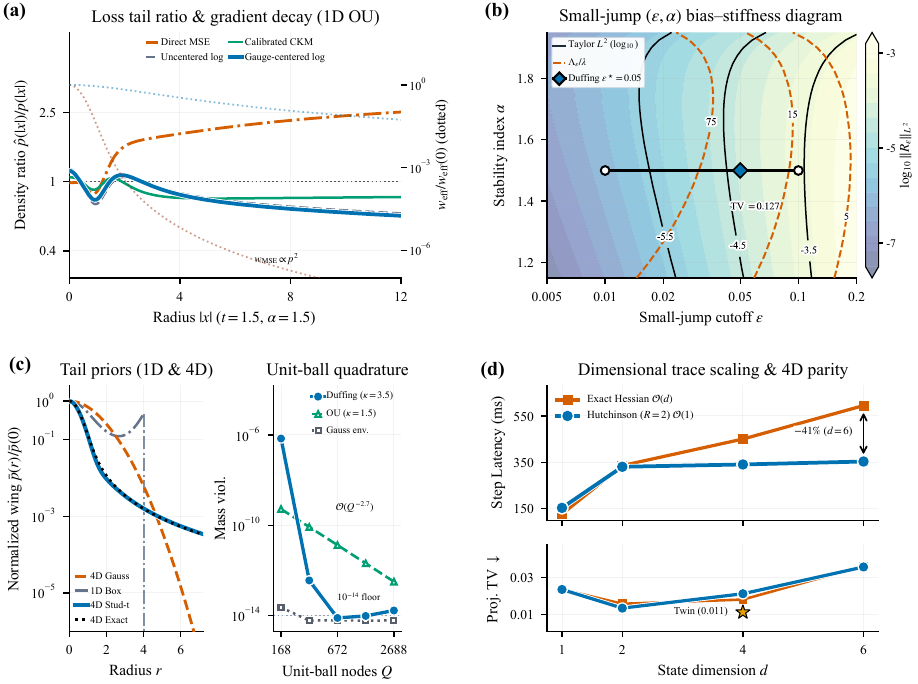}
  \caption{Component ablations: (a)~loss tail ratio and gradient decay, (b)~$(\varepsilon,\alpha)$ small-jump bias--stiffness diagram, (c)~tail-prior wings and unit-ball convergence, and (d)~trace scaling and 4D parity.}
  \label{fig:ablations}
\end{figure}

Controlled comparisons in Table~\ref{tab:ablations} and Figure~\ref{fig:ablations} show that low global distributional error can coexist with large finite-radius tail errors. Direct density mean squared error yields competitive TV and fitted exponent accuracy, yet its $\mathcal{O}(\hat{p}^2)$ gradients vanish in the far wings. Switching to gauge-centered logarithmic residuals substantially reduces relative tail error, and mean centering further tightens far-field accuracy over the uncentered formulation.

The sampling and tail-prior studies isolate complementary mechanisms behind these gains. Dual-Defensive MIS suppresses nonlocal jump-estimation variance compared with single-channel and antithetic sampling (with $\varepsilon = 0.05$ balancing Taylor bias and outer stiffness). Removing the analytical tail envelope destabilizes low-dimensional training, whereas replacing the Gaussian base with an index-matched Student-$t$ mixture within the same 4D reversible flow restores tail fidelity while preserving unit mass.

Derivative-estimation comparisons ($d \le 6$) show that $R = 2$ Rademacher trace estimation maintains flat computational latency compared with exact Hessians. Splitting derivatives across independent MIS and Rademacher draws ($R = 1 + 1$) eliminates conditional variance bias at matched budgets with modest shifts in joint metrics (quadrature convergence, Taylor verification, and residual audits appear in Appendix~\ref{sec:S5}).

\begin{table}[width=\linewidth,pos=!htbp]
\centering
\caption{Controlled ablation results across loss formulation, nonlocal jump sampling, small-jump cutoff $\varepsilon$, and tail priors.}
\label{tab:ablations}
\footnotesize
\setlength{\tabcolsep}{4.2pt}
\begin{adjustbox}{max width=\linewidth}
\begin{tabular}{llccccc}
\toprule
\relax Study & Variant & Mass / Inv.\ Err.\ $\downarrow$ & TV $\downarrow$ & KL $\downarrow$ & Tail Rel-$L^2$ $\downarrow$ & Tail Exp.\ Err.\ $\downarrow$ \\
\midrule
\relax 1. Loss & Gauge-Centered Log-PIDE & 7.12e-13 & 0.0337 & 0.0043 & 0.187 & 0.271 \\
\relax  & Uncentered Log-PIDE & 7.21e-13 & 0.0401 & 0.0058 & 0.211 & 0.269 \\
\relax  & Direct Density PIDE MSE & 5.24e-10 & 0.0256 & 0.0067 & 1.136 & 0.232 \\
\midrule
\relax 2. Nonlocal (Duffing) & Dual-Def. MIS ($\omega=0.5, \varepsilon=0.05$) & 1.07e-14 & 0.1266 & 0.0703 & 0.473 & 0.004 \\
\relax  & Antithetic-Only ($\omega=0.0$) & 2.01e-14 & 0.1976 & 0.1561 & 1.367 & 0.026 \\
\relax  & Naive 1-Channel ($\omega=0.0$) & 9.11e-14 & 0.1873 & 0.1383 & 2.475 & 0.042 \\
\relax  & MIS Cutoff $\varepsilon=0.01$ & 7.69e-15 & 0.1471 & 0.0958 & 0.452 & 0.005 \\
\relax  & MIS Cutoff $\varepsilon=0.10$ & 1.03e-14 & 0.1230 & 0.0662 & 0.477 & 0.004 \\
\midrule
\relax 3. Tail Bias & 1D Compactified CKM & 2.25e-11 & 0.0235 & 0.0028 & 0.189 & 0.034 \\
\relax  & 1D Pure Gaussian Envelope ($\pi_{\mathrm{tail}}=0$) & 2.89e-01 & 3.6758$^\ddagger$ & 9.5537 & 263.141 & 49.987 \\
\relax  & 1D Box-Truncated $[-4, 4]$ & 1.04e-07 & 0.3789 & 0.7365 & 4263.981 & -- \\
\relax  & 4D Student-$t$ Mixture Flow (Proj.) & 2.84e-14$^\dagger$ & 0.0138 & 0.0010 & 0.091 & 0.002 \\
\relax  & 4D Gaussian-Base Flow (Proj.) & 1.78e-15$^\dagger$ & 0.3966 & 0.4332 & 19.723 & 802.998 \\
\midrule
\relax 4. 4D Trace (Proj.) & Single-Rep.\ Huber ($R=2$) & 1.42e-14$^\dagger$ & 0.0138 & 0.0010 & 0.091 & 0.002 \\
\relax  & Single-Rep.\ Exact Hessian & 1.42e-14$^\dagger$ & 0.0163 & 0.0012 & 0.086 & 0.002 \\
\relax  & Debiased Twin ($R=1+1$) & 2.13e-14$^\dagger$ & 0.0113 & 0.0010 & 0.083 & 0.002 \\
\bottomrule
\end{tabular}
\end{adjustbox}
\par\vspace{2pt}{\footnotesize $^\dagger$Double-precision flow bijection round-trip error $\max\|T(T^{-1}(x)) - x\|_\infty$ (exact analytical unit mass). $^\ddagger$Unstable Gaussian-envelope row with inter-node oscillations; reported TV is an unnormalized discrete $L^1/2$ grid discrepancy included solely as an instability diagnostic.}
\end{table}

\subsection{Scientific Discussion}
\label{subsec:discussion}

The theoretical and empirical findings establish three hierarchical requirements for tail-sensitive operator learning (Table~\ref{tab:three_layer_guarantees}). Positivity and whole-space normalization enforce probabilistic admissibility, while asymptotic decay constrains behavior in sparsely sampled far-field regions (Propositions~\ref{prop:impossibility}--\ref{prop:arch_invariants}). Within an admissible class, recovering finite-radius modal structure and directional amplitudes remains a distinct learning problem. Consequently, low global density error and exact decay exponents can coexist with appreciable discrepancies in finite-threshold observables.

Incorporating analytical asymptotics into the approximation space reduces reliance on unconstrained extrapolation, yet predictive quality still depends on operator conditioning and residual coverage. The sensor-aliasing and outer-collocation studies confirm that unresolved initial-tail information and narrow outer-domain enforcement limit accuracy even within the exact asymptotic class.

Nonlocal L\'evy interactions introduce a parallel statistical barrier because distant core states destabilize conventional jump estimators in low-probability wings. Defensive sampling controls relative variance uniformly under the explicit conditions of Theorem~\ref{thm:mis} and bounds likelihood ratios during rare-event deployment (Proposition~\ref{prop:bounded_is}), yet high sampling precision under a frozen flow remains separate from physical model accuracy and reference discretization effects.

Computationally, separating offline nonlocal training from single-pass inference allows one learned operator to support forward prediction, parameter identification, and reliability analysis across varying physical regimes. Reliable deployment therefore requires validating directly on the target observable while respecting the scope of each analytical guarantee.

\begin{table}[width=\linewidth,pos=!htbp]
\centering
\caption{Summary of analytical guarantees across probability representation, nonlocal estimation, and rare-event inference.}
\label{tab:three_layer_guarantees}
\footnotesize
\setlength{\tabcolsep}{5.0pt}
\begin{adjustbox}{max width=\linewidth}
\begin{tabular}{@{}llll@{}}
\toprule
\relax Component & Analytical Result & Scope & Reference \\
\midrule
\relax Representation barriers & Exclusion of truncated, sub-Gaussian, and fixed-index flows & Heavy-tailed and Kou laws & Prop.~\ref{prop:impossibility} \\
\relax Probability representation & Positivity, unit mass, CKM regular variation, Kou slopes & Architecture-specific conditions & Prop.~\ref{prop:arch_invariants}, Cor.~\ref{cor:mean_excess}--\ref{cor:star_shaped_reliability} \\
\relax Gauge \& gradient stability & Mean-centered log-PIDE; unbiased jump gradient & Dominated residual derivatives & Prop.~\ref{prop:gauge}, Lem.~\ref{lem:mis_grad} \\
\relax Nonlocal estimation & Spatially uniform $\mathcal{O}(N_{\min}^{-1})$ relative-variance bound & Symmetric stable jumps ($c_{\mathrm{prop}}, \beta \ge d+\alpha$) & Thm.~\ref{thm:mis} \\
\relax Rare-event inference & Bounded weights ($w \le \eta_{\mathrm{def}}^{-1}$) and Bernstein bounds & Independent draws under frozen flow & Prop.~\ref{prop:bounded_is} \\
\bottomrule
\end{tabular}
\end{adjustbox}
\end{table}

\FloatBarrier
\section{Conclusion}
\label{sec:conclusions}

Embedding analytical tail structure into whole-space normalized neural operators resolves probability evolution across widely separated scales under L\'evy-driven dynamics. Together, probability conservation, asymptotic compatibility, and statistically stable nonlocal estimation enable reliable learning from modal cores to extreme tails.

A central finding is that recovering asymptotic decay alone offers limited assurance of finite-threshold reliability. Directional probability structure, transition regions, and excursion severity still depend on how governing equations are represented and enforced across space, so predictive trustworthiness must be assessed on the target observable.

Structure-preserving neural operators form a reusable computational foundation uniting forward prediction, inverse identification, and reliability analysis without per-query retraining. Extending these principles to state-dependent jumps, bounded domains, and singular tail regimes should further clarify how analytical structure improves data efficiency in nonlocal stochastic dynamics.

\section*{Funding}
Guang Lin acknowledges the support of the DARPA MATHBAC program under grant number HR0011-26-3-E152; the National Science Foundation (DMS-2533878, DMS-2053746, DMS-2134209, ECCS-2328241, CBET-2347401, and OAC-2311848); the U.S. Department of Energy (DOE) Office of Science Advanced Scientific Computing Research program (DE-SC0023161) and Fusion Energy Sciences program (DE-SC0024583); and the SciDAC LEADS Institute.

\section*{Data and Code Availability}
All source code, configuration files, unit tests, and benchmark reproduction scripts supporting the findings of this study are openly available at \url{https://github.com/HuyHoangLe0201/SP-Levy-DeepONet}. All numerical benchmark data are generated synthetically by the reference solvers and scripts provided in the repository.

\FloatBarrier
\clearpage
\appendix
\renewcommand{\thesection}{S\arabic{section}}
\renewcommand{\thetable}{S\arabic{table}}
\renewcommand{\thefigure}{S\arabic{figure}}
\renewcommand{\thealgorithm}{S\arabic{algorithm}}
\renewcommand{\theequation}{S\arabic{equation}}
\setcounter{section}{0}
\setcounter{table}{0}
\setcounter{figure}{0}
\setcounter{algorithm}{0}
\setcounter{equation}{0}

\section{Mathematical Foundations}
\label{sec:S1}

This section provides the complete proof of the asymptotic representation barrier (Proposition~\ref{prop:impossibility}) supporting Section~\ref{sec:setup} of the main text.

\subsection{Complete Proof of Proposition~\ref{prop:impossibility}}
\label{sec:S1_1}

Domain truncation forces omitted exterior probability mass inward, whereas bi-Lipschitz transport preserves the decay class of its base distribution.
\begin{enumerate}
  \item[(i)] Combining $\int_{[-L,L]^d}\hat{p}_{\mathrm{box}}\,\dd x = 1$ with $\int_{[-L,L]^d} p\,\dd x = 1 - p_{\mathrm{ext}}(t)$ gives the interior excess $\int_{[-L,L]^d}(\hat{p}_{\mathrm{box}} - p)\,\dd x = p_{\mathrm{ext}}(t) > 0$ for every fixed $L > 0$, where Eq.~\eqref{eq:ckm_law} implies $p_{\mathrm{ext}}(t) = \Theta(L^{-\kappa})$ as $L \to \infty$. Setting $\hat{p}_{\mathrm{box}} = 0$ outside $[-L, L]^d$ leaves unit exterior relative error, while proportionality $\hat{p}_{\mathrm{box}} = c\,\mathbf{1}_{[-L,L]^d} p$ forces $c = (1 - p_{\mathrm{ext}}(t))^{-1} > 1$.
  \item[(ii)] Let $\sigma_{\max}^2 = \max_m \lambda_{\max}(\Sigma_m)$ be the largest covariance eigenvalue across components. Applying $\|x - \mu_m\|_2^2 \ge (1/2)\|x\|_2^2 - \|\mu_m\|_2^2$ componentwise yields the global decay $\hat{p}_{\mathrm{GMD}}(x, t) \le C_{\mathrm{G}}\exp(-\|x\|_2^2 / (4\sigma_{\max}^2))$ on $\R^d$. For any $C^1$ flow whose map $T$ and inverse $T^{-1}$ share global Lipschitz constant $L_T < \infty$, inverse coordinates and Jacobians obey the uniform bi-Lipschitz bounds cited in Proposition~\ref{prop:impossibility},
  \[
    L_T^{-1}\|x - T(0)\|_2 \le \|T^{-1}(x)\|_2 \le L_T\|x - T(0)\|_2, \qquad
    L_T^{-d} \le \big|\det\nabla_x T^{-1}(x)\big| \le L_T^d.
  \]
  Inserting the exponent $c = (4 L_T^2)^{-1} > 0$ from $\|T^{-1}(x)\|_2^2 \ge (2 L_T^2)^{-1}\|x\|_2^2 - L_T^{-2}\|T(0)\|_2^2$ into the change-of-variables density establishes $\hat{p}_{\mathrm{CNF}}(x, t) = \mathcal{O}(e^{-c\|x\|_2^2})$. Under the Kou jump law in Eq.~\eqref{eq:kou_measure}, single-jump Poisson arrivals from the core deposit exponential lower wings $p(x, t) \ge c_1 e^{-c_2 |x|}$ ($c_1, c_2 > 0$), while faster-than-$\exp(-\max(\eta_+, \eta_-)|x|)$ initial decay, confining linear drift, and Gaussian-core convolution maintain upper decay $p(x, t) = \mathcal{O}(e^{-\tilde{\eta}|x|})$ for every $0 < \tilde{\eta} < \min(\eta_+, \eta_-)$ (proved in Section~\ref{app:envelopes}). Comparing quadratic-exponential decay against both the $\alpha$-stable wings in Eq.~\eqref{eq:ckm_law} and the Kou lower wings drives $\hat{p}/p \to 0$ and $|\hat{p} - p|/p \to 1$.
  \item[(iii)] Applying the same radial and determinant bounds to $t_{\nu_{\mathrm{df}}}(z) \asymp \|z\|_2^{-(d+\nu_{\mathrm{df}})}$ locks $\hat{p}_{\mathrm{FKR}}(x, t) = \Theta(\|x\|_2^{-(d+\nu_{\mathrm{df}})})$. Comparing this power law against the exponential upper bound $p(x, t) = \mathcal{O}(e^{-\tilde{\eta}|x|})$ yields $\hat{p}_{\mathrm{FKR}}/p \to \infty$ for every $\nu_{\mathrm{df}} > 0$ under the Kou law in Eq.~\eqref{eq:kou_measure}, whereas under Eq.~\eqref{eq:ckm_law} the ratio $\hat{p}_{\mathrm{FKR}}/p = \Theta(\|x\|_2^{\kappa - \nu_{\mathrm{df}}})$ diverges when $\nu_{\mathrm{df}} < \kappa$ and vanishes when $\nu_{\mathrm{df}} > \kappa$.
\end{enumerate}

\section{Probability Representations}
\label{sec:S2}

\subsection{Stereographic Jacobian and Nonsingular Integral Reduction}
\label{app:stereo_jac}

Compressing infinite space $\R^d$ onto the unit ball $B_1(0)$ stretches outer volume near $\|u\|_2 = 1$, creating an apparent $(1 - \|u\|_2^2)^{-(d+1)}$ Jacobian singularity that the CKM tail cancels smoothly.
From Eq.~\eqref{eq:stereo_map}, setting $x(u) = \mu + \ell_s u (1 - s)^{-1}$ with $s = \|u\|_2^2 < 1$ yields
\[
  \frac{\partial x}{\partial u} = \frac{\ell_s}{1 - s}\left(I_d + \frac{2\,u u^\top}{1 - s}\right).
\]
Applying the matrix determinant identity $\det(I_d + a b^\top) = 1 + a^\top b$ gives $\det(I_d + 2 u u^\top / (1 - s)) = (1 + s)/(1 - s)$, so $|\det(\partial x / \partial u)| = \ell_s^d (1 + s) / (1 - s)^{d+1}$.
Since $r^2 = s / (1 - s)^2$, we substitute $1 + r_{\mathrm{tail}}^{m_{\mathrm{tr}}} = ((1 - s)^{m_{\mathrm{tr}}} + (\ell_s/\ell_{\mathrm{tail}})^{m_{\mathrm{tr}}} s^{m_{\mathrm{tr}}/2}) / (1 - s)^{m_{\mathrm{tr}}}$ ($m_{\mathrm{tr}} \in \{2, 4\}$). Inserting this identity into Eq.~\eqref{eq:exact_z} yields
\[
  (1 + r_{\mathrm{tail}}^{m_{\mathrm{tr}}})^{-(d+\kappa)/m_{\mathrm{tr}}}\left|\det\frac{\partial x}{\partial u}\right| = \ell_s^d (1 + s)(1 - s)^{\kappa - 1}\big((1 - s)^{m_{\mathrm{tr}}} + (\ell_s/\ell_{\mathrm{tail}})^{m_{\mathrm{tr}}} s^{m_{\mathrm{tr}}/2}\big)^{-(d+\kappa)/m_{\mathrm{tr}}}.
\]
The singular factor $(1 - s)^{-(d+1)}$ cancels identically and leaves $(1 - \|u\|_2^2)^{\kappa - 1}$ times a strictly positive smooth multiplier on $\overline{B_1(0)}$. This product is integrable for all $\kappa > 0$ and continuous up to the boundary whenever $\kappa \ge 1$ ($\alpha \ge 1$ in OU, and all $\alpha > 0$ in Duffing).

\subsection{Envelope Stabilization, Parity Splitting, and Kou Tail Bounds}
\label{app:envelopes}

This subsection documents the symmetric $\alpha$-stable branch-head tail formulas in Architecture~A, proves the OU Kou exponential tail bounds cited in Proposition~\ref{prop:impossibility}, and specifies parity gating alongside the asymmetric Kou envelope.
In Architecture~A, let $\Pi_{[a, b]}(z) := \min(\max(z, a), b)$ denote interval clamping. Branch preprocessing extracts the bounded empirical sensor mean $\hat{m}_0 \in [-3.5, 3.5]$ and variance $\hat{s}_0^2 \in [0.04, 9.0]$ from the $64$ sensor values of $p_0$.
For 1D linear OU confinement ($\gamma = 1$), define the clamped stiffness $a_{\mathrm{c}} = \Pi_{[0.25, 2.5]}(-a)$, smooth cutoff $g_\alpha = \tanh^6((2 - \alpha)_+/0.01)$, and jump gate $g_\lambda = g_\alpha \lambda_+/(0.05 + \lambda_+)$ with $\lambda_+ = \max(\lambda, 0)$. Using these terms, the branch tail head $\boldsymbol{\xi}(\Phi, t)$ sets
\begin{align*}
  \mu(\Phi, t) &= e^{-a_{\mathrm{c}}t}\hat{m}_0 + 0.12\,(1 - e^{-2a_{\mathrm{c}}t})g_\lambda\tanh\xi_4, &
  v_{\mathrm{diff}} &= e^{-2a_{\mathrm{c}}t}\hat{s}_0^2 + \frac{D + 2(1 - g_\alpha)\lambda_+}{2a_{\mathrm{c}}}\big(1 - e^{-2a_{\mathrm{c}}t}\big), \\
  \beta_{\mathrm{conf}} &= \Pi_{[0.10, 25.0]}\!\left(\frac{\ell_s^2}{2v_{\mathrm{diff}}}\exp(0.35 g_\lambda \tanh\xi_2)\right), &
  \ell_{\mathrm{tail}} &= \Pi_{[0.35, 2.50]}\!\Big(\big(2v_{\mathrm{diff}} + c_{\mathrm{levy}}^{2/\alpha}\big)^{1/2}\Big),
\end{align*}
with $c_{\mathrm{levy}} = \lambda_+(1 - e^{-\alpha a_{\mathrm{c}} t})/(\alpha a_{\mathrm{c}})$ and tail amplitude $\pi_{\mathrm{tail}} = Z_{\mathrm{core}}\,\ell_{\mathrm{tail}}^{-(1+\kappa)} c_{\mathrm{levy}} C_{1,\alpha} g_\alpha \exp(1.2\tanh\xi_3)$ using the 1D Riesz constant $C_{1,\alpha} = \Gamma(1+\alpha)\sin(\pi\alpha/2)/\pi$ from Eq.~\eqref{eq:riesz_const}.

For 1D cubic Duffing ($\gamma = 3$), define the clamped cubic stiffness $b_{\mathrm{c}} = \max(b, 0.25)$, effective core diffusivity $D_{\mathrm{core}} = \max(D + 0.65\lambda_+, 0.08)$, and positive linear part $a_+ = \max(a, 0)$. We also define transient gates $w_2(t) = 1 - e^{-(1.85D_{\mathrm{core}}+0.85b_{\mathrm{c}}+0.85a_+)t}$ and $w_4(t) = 1 - e^{-(1.35D_{\mathrm{core}}+0.60b_{\mathrm{c}}+0.60a_+)t}$, along with the Kramers rate $r_{\mathrm{Kr}} = (1.2D_{\mathrm{core}}+0.6(-a)_+)\exp(-a_+^2/\max(2b_{\mathrm{c}}D_{\mathrm{core}}, 0.1))$. The branch initial-condition and core heads then assign
\begin{align*}
  \mu_{\mathrm{ic}} &= \Pi_{[-2.5, 2.5]}\!\big(0.85\hat{m}_0 + 0.50\tanh\xi_{\mathrm{ic},2}\big), &
  \beta_{\mathrm{ic}} &= \Pi_{[0.25, 25.0]}\!\left(\frac{\ell_s^2}{2\hat{s}_0^2}\exp(0.35\tanh\xi_{\mathrm{ic},1})\right), \\
  c_1 &= \frac{2g_{\mathrm{asym}}\beta_{\mathrm{ic}}\mu_{\mathrm{ic}}}{\ell_s}e^{-r_{\mathrm{Kr}}t} + 4.5\big(1 - e^{-2t}\big)g_{\mathrm{asym}}\tanh\xi_4, \\
  c_2 &= (1 - w_2)(-\beta_{\mathrm{ic}}) + w_2\!\left[\Pi_{[-25, 25]}\!\left(\frac{a\ell_s^2}{D_{\mathrm{core}}}\right) + 8\tanh\xi_5\right],
\end{align*}
and confinement coefficient $\beta_{\mathrm{conf}} = \max(0.05, (2w_4 b_{\mathrm{c}}\ell_s^4/D_{\mathrm{core}})\exp(0.35\tanh\xi_2))$.
The physical knee scale is set to $\ell_{\mathrm{tail}}(\Phi, t) = \Pi_{[0.45, 1.15]}\!\big(((D_{\mathrm{core}} + a_+/2)/(d\,b_{\mathrm{c}}))^{1/4}\big)$ ($[0.40, 1.15]$ in 2D) before bounded modulation. For wing normalization $(1 - q_{\mathrm{tail}})^{-1}$, we set $q_{\mathrm{tail}} = \Pi_{[0, 0.65]}((Z_{\mathrm{env},0} - Z_{\mathrm{core}})/Z_{\mathrm{core}})$ in 1D Duffing and $q_{\mathrm{tail}} = 0$ in 1D OU and 2D Duffing; the jump gate enforces $\pi_{\mathrm{tail}} \equiv 0$ identically when $\alpha = 2$ or $\lambda = 0$.
To avoid arithmetic overflow when differentiating large exponents to second order above $88.7$ log-units, the logarithmic sum-of-exponentials transitions are shifted by the fixed local maximum $m = \max(a, b)$ with sub-dominant log-differences bounded below at $-80$.

Having specified the symmetric $\alpha$-stable branch envelopes, we record the self-contained OU Kou exponential tail proof cited in Proposition~\ref{prop:impossibility}.
Writing the exact Duhamel variation-of-constants solution for $a < 0$,
\[
  X_t = e^{at}X_0 + W_t^{\mathrm{OU}} + \sum_{k=1}^{N_t} e^{a(t - \tau_k)} Y_k,
\]
let $W_t^{\mathrm{OU}} \sim \mathcal{N}(0, v)$ have variance $v = D(1 - e^{2at})/(2|a|) > 0$, count $N_t \sim \mathrm{Pois}(\lambda t)$, uniform arrivals $\tau_k \in [0, t]$, and independent Kou jumps $Y_k$.
\begin{enumerate}
  \item[(i)] For the upper bound, fix any $0 < \tilde{\eta} < \min(\eta_+, \eta_-)$. Because $0 < e^{a(t - \tau_k)} \le 1$, each damped jump satisfies the moment-generating bound
  \[
    \E\big[e^{\pm\tilde{\eta} e^{a(t-\tau_k)} Y_k}\big] \le \max\!\left(\frac{\eta_+}{\eta_+ - \tilde{\eta}},\, \frac{\eta_-}{\eta_- - \tilde{\eta}}\right) < \infty,
  \]
  while $X_0$ decays faster than $\exp(-\max(\eta_+, \eta_-)|x|)$ and $W_t^{\mathrm{OU}}$ is Gaussian, giving finite moment-generating functions $\E[e^{\pm\tilde{\eta} X_t}] < \infty$. Denote $J := e^{at}X_0 + \sum_{k=1}^{N_t} e^{a(t-\tau_k)} Y_k$ and its law by $\mu_{\mathrm{J}}$, so $\E[e^{\pm\tilde{\eta} J}] < \infty$. Completing the square in the Gaussian kernel $g_v(x - y) = (2\pi v)^{-1/2} e^{-(x - y)^2/(2v)}$ ($v > 0$) gives $g_v(x - y) \le (2\pi v)^{-1/2} e^{\frac{1}{2}v\tilde{\eta}^2} e^{\mp\tilde{\eta}(x - y)}$, and integrating against $\dd\mu_{\mathrm{J}}(y)$ yields $p(x, t) = \int_{\R} g_v(x - y)\,\dd\mu_{\mathrm{J}}(y) \le (2\pi v)^{-1/2} e^{\frac{1}{2}v\tilde{\eta}^2}\E[e^{\pm\tilde{\eta} J}]\,e^{\mp\tilde{\eta} x} = \mathcal{O}(e^{-\tilde{\eta}|x|})$ as $|x| \to \infty$.
  \item[(ii)] For the lower bound, conditioning on the positive-probability single-jump event $\{N_t = 1,\, \tau_1 \in [t/2, t]\}$ forces $e^{a(t - \tau_1)} \in [e^{at/2}, 1]$, so the single-jump density decays no faster than $e^{-\max(\eta_+, \eta_-)e^{|a|t/2}|y|}$ on both wings. Restricting its convolution with the strictly positive damped-core density $g_v * p_{0,t}$ (where $p_{0,t}$ is the law of $e^{at}X_0$) to a compact central interval $[-R, R]$ yields $p(x, t) \ge c_1 e^{-c_2 |x|}$ across all $x \in \R$.
\end{enumerate}

Turning from asymptotic envelope bounds to the neural residual gate in Eq.~\eqref{eq:sno_gate}, we scale the branch--trunk inner product by a learnable gain $\alpha_{\mathrm{out}}/\sqrt{r}$ over latent rank $r$, initialized at $0.65$ for 1D $\alpha$-stable, $1.0$ for 1D Kou, and $0.55$ in 2D. Its saturation cap sets $s_{\mathrm{bound}} = 15$ for 1D OU and Kou, $11$ for 1D Duffing, and $10$ for 2D Duffing.
Since $1 - \|u\|_2^2 = \Theta(\|x\|_2^{-1})$ as $\|x\|_2 \to \infty$ by Eq.~\eqref{eq:stereo_map}, choosing boundary exponent $q = 4$ and quartic core damping $(1 + 0.04\,\mathbf{1}_{\{\gamma \ge 3\}}\|\tilde{r}\|_2^4)^{-1}$ suppresses neural terms as $\mathcal{O}(\|x\|_2^{-4})$ (and $\mathcal{O}(\|x\|_2^{-8})$ for $\gamma \ge 3$) near infinity.
Under symmetric 1D $\alpha$-stable noise, splitting trunk channels into even and odd modes preserves reflection parity and anchors $s_{\mathrm{NO}}(0, t) = 0$ via
\[
  \tau_{\mathrm{even}}(u, t) = 2.5\left(\frac{\tau(u, t) + \tau(-u, t)}{2} - \tau(0, t)\right), \qquad \tau_{\mathrm{odd}}(u, t) = \frac{g_{\mathrm{asym}}}{2}\,\big(\tau(u, t) - \tau(-u, t)\big).
\]
Here $g_{\mathrm{asym}} \in [0, 1)$ is the odd-reflection sensor asymmetry gate, which vanishes identically whenever $p_0(-x) = p_0(x)$.
By contrast, 1D Kou and 2D Duffing use the origin-centered trunk basis $2(\boldsymbol{\tau}(u, t) - \boldsymbol{\tau}(0, t))$.
Finally, for asymmetric Kou noise, we set the shifted coordinate $\tilde{x} = x - \mu$, directional distances $d_\pm = (1/2)\big(\sqrt{\delta_{\mathrm{dir}}^2 + \tilde{x}^2} \pm \tilde{x} - \delta_{\mathrm{dir}}\big)$ with $\delta_{\mathrm{dir}} = 0.25$, and radial scale $r_{\mathrm{pow}} = ((\delta_{\mathrm{pow}}^2 + \tilde{x}^2)/\ell_s^2)^{1/2}$ with $\delta_{\mathrm{pow}} = 0.65$.
Combining the analytical quadratic core $-\beta_{\mathrm{conf}} \tilde{x}^2 / \ell_s^2$ with two damped wings gives
\begin{align}
  \exp\big(\psi_{\mathrm{Kou}}(x, t)\big) &= \exp\big(-\beta_{\mathrm{conf}} \tilde{x}^2 / \ell_s^2\big) + \pi_+ \, r_{\mathrm{pow}}^{\beta_+ - 1} \exp\big(-\eta_+ d_+ - (\eta_- + 2) d_-\big) \nonumber\\
  &\qquad + \pi_- \, r_{\mathrm{pow}}^{\beta_- - 1} \exp\big(-\eta_- d_- - (\eta_+ + 2) d_+\big).
  \label{eq:kou_env_full}
\end{align}
Here the exponents $\beta_+ = \min(3, \lambda p_{\mathrm{up}}/|a|)$ and $\beta_- = \min(3, \lambda(1 - p_{\mathrm{up}})/|a|)$ follow Laplace-transform asymptotics, the $+2$ damping suppresses opposite-side wings, and branch-head outputs $\xi_\pm(\Phi, t)$ set the wing weights via
\begin{align*}
  \pi_\pm &= \frac{\pi_{0,\pm}}{1 - q_{\mathrm{Kou}}}\exp(0.75\tanh \xi_\pm), &
  \pi_{0,\pm} &= 0.45\,Z_{\mathrm{core}}\,\frac{\lambda\,p_\pm}{|a|}\big(1 - e^{-|a|t}\big)\,\exp\!\left(\min\left(\frac{1}{2}\eta_\pm^2 v_{\mathrm{diff}},\, 8\right)\right),
\end{align*}
with upward share $p_+ = p_{\mathrm{up}}$, downward share $p_- = 1 - p_{\mathrm{up}}$, and sensor variance $\hat{s}_0^2 \in [0.04, 9.0]$. We write $v_{\mathrm{diff}} = e^{-2|a|t}\hat{s}_0^2 + D(1 - e^{-2|a|t})/(2|a|)$ for the transient Gaussian OU variance, $Z_{\mathrm{core}}$ for the quadratic-core integral, and $q_{\mathrm{Kou}} = \Pi_{[0, 0.75]}((Z_{\mathrm{env},0} - Z_{\mathrm{core}})/Z_{\mathrm{core}})$ for the wing fraction, where $Z_{\mathrm{env},0}$ integrates Eq.~\eqref{eq:kou_env_full} at $\xi_\pm = 0$ and $q_{\mathrm{Kou}} = 0$.
In double-precision numerical integration below $e^{-450} \approx 10^{-195}$, any core energy $z = E_{\mathrm{core}}$ exceeding $450$ is smoothly bounded as $\phi_{\mathrm{cap}}(z) = 450 + 42\log(1 + (z - 450)/42)$ solely to prevent arithmetic underflow while preserving unit-ball integrability.

\section{Physics-Informed Learning and Nonlocal Estimation}
\label{sec:S3}

\subsection{Gauge Centering and Tangent-Space Projection}
\label{sec:S3_1}

As summarized in Remark~\ref{rem:gauge_geom}, expectation centering $\Pi_{\hat{p}}\phi := \phi - \langle \phi, \mathbf{1}\rangle_{L^2(\hat{p})}\mathbf{1} = \phi - \E_{\hat{p}(\cdot, t)}[\phi]$ defines the $L^2(\hat{p})$ orthogonal projection onto the zero-mean tangent space of normalized densities (infinitesimal log-density updates keeping total mass fixed at one). In Architecture~A, differentiating the fixed-grid log-partition $\log Z_Q(t; \Phi)$ directly yields the exact discrete rate $\partial_t \ell_Q = \partial_t \tilde{s} - \partial_t \log Z_Q$ without sampling noise; $\partial_t \log Z_Q$ equals $\E_{\hat{p}_Q}[\partial_t \tilde{s}]$ identically when $\partial_t \mu = 0$ and matches up to quadrature error via $\int_{\R^d}\nabla_x \hat{p}\,\dd x = 0$ when $\mu$ or scale $\ell_s$ varies. Removing this rank-one constant mode cancels normalization drift from parameter gradients across mini-batch time slices.

\subsection{Small-Jump Expansion Details}
\label{sec:S3_2}

For completeness alongside Eqs.~\eqref{eq:smooth_deff}--\eqref{eq:taylor_rem}, expressing spherical coordinates $y = \rho\zeta$ ($\zeta \in \mathbb{S}^{d-1}$) inside $B_\varepsilon(0)$ combines the isotropic second-moment tensor integral $\int_{\mathbb{S}^{d-1}}\zeta_i\zeta_j\,\dd S(\zeta) = (|\mathbb{S}^{d-1}|/d)\,\delta_{ij}$ with radial integrals $\int_0^\varepsilon \rho^{1-\alpha}\,\dd\rho = \varepsilon^{2-\alpha}/(2 - \alpha)$ and $\int_0^\varepsilon \rho^{3-\alpha}\,\dd\rho = \varepsilon^{4-\alpha}/(4 - \alpha)$ and sphere surface area $|\mathbb{S}^{d-1}| = 2\pi^{d/2}/\Gamma(d/2)$. Applying $\sin(\pi\alpha/2) = \sin(\pi(2 - \alpha)/2)$ eliminates $0/0$ numerical cancellation as $\alpha \to 2^-$ in Eq.~\eqref{eq:smooth_deff}, while odd-order Taylor terms through order three vanish by symmetry and produce the fourth-derivative Lagrange remainder bound in Eq.~\eqref{eq:taylor_rem}. Numerical convergence along $\varepsilon$ is verified directly in Section~\ref{sec:S5}.

\subsection{Complete Proof of Lemma~\ref{lem:mis_grad}}
\label{sec:S3_3}

Because $q_{x,t}^{(0)}(z)$ and the sample locations $z_j = x - y_j$ and $Z_b^{(m)}$ are held fixed from the snapshot $\vartheta_0$ and remain independent of $\vartheta$, the gradient $\nabla_\vartheta$ in Eq.~\eqref{eq:mis_weight} acts strictly on the ratio $\hat{p}(z, t; \vartheta)/\hat{p}(x, t; \vartheta)$ at every $\vartheta \in \mathcal{U}$ while the denominator stays at $q_{x,t}^{(0)}(z)$.
Taking expectations over Channel~1 ($y_j \sim \tilde{\nu}_\varepsilon$) and Channel~2 ($Z_b^{(m)} \sim \hat{p}_{\mathrm{prop}}(\cdot, t; \vartheta_0)$) cancels $q_{x,t}^{(0)}(z)$ identically and gives $\int_{\|x-z\|_2>\varepsilon} \Lambda_\varepsilon\,\nabla_\vartheta\big[\hat{p}(z, t; \vartheta)/\hat{p}(x, t; \vartheta)\big]\,\tilde{\nu}_\varepsilon(x - z)\,\dd z$.
By the uniform integrable dominating bound $h_{x,t}(z)$ over $\mathcal{U}$ and the dominated convergence theorem, $\nabla_\vartheta$ interchanges with spatial integration to recover $\nabla_\vartheta G_\varepsilon(x, t; \vartheta)$ for every $\vartheta \in \mathcal{U}$.

\subsection{Exact Characteristic Function, Pre-Conditioning, and Twin-MIS Loss}
\label{app:circulant_twin}

In the coupled OU evaluation (Section~\ref{subsec:bench3}), the circulant matrix $A \in \R^{d \times d}$ (diagonal $-a-c$, periodic couplings $c/2$) diagonalizes under the unitary discrete Fourier transform ($\hat{\xi} = U^*\xi$) with eigenvalues $-\mu_m = -(a + c(1 - \cos(2\pi m / d))) < 0$ for indices $m \in \{0, \dots, d-1\}$.
Define $\phi_{\mathrm{iso}}(\xi, t) = \E[e^{i\langle \xi, X_t \rangle}]$. The mild OU representation reads
\[
  X_t = e^{tA} X_0 + \sqrt{D}\int_0^t e^{(t-u)A}\,\dd W_u + \int_0^t e^{(t-u)A}\,\dd L_u^{(\alpha, \lambda)}.
\]
Integrating under independent increments ($s = t - u$) and isotropic noise $\Psi(\xi) = \lambda \|\xi\|_2^\alpha$ yields
\begin{equation}
  \phi_{\mathrm{iso}}(\xi, t) = \exp\left(i\langle e^{tA^\top}\xi, m_0\rangle - \frac{1}{2}\langle \xi, \Sigma_t \xi\rangle - \Psi_t(\xi)\right), \qquad \Psi_t(\xi) = \lambda \int_0^t \big\|e^{sA^\top}\xi\big\|_2^\alpha\,\dd s.
  \label{eq:exact_iso_cf}
\end{equation}
An isotropic initial covariance $s_0^2 I_d$ gives $\Sigma_t$ the exact modal variance $v_{\mathrm{gauss},m}(t) = e^{-2\mu_m t}s_0^2 + D(1 - e^{-2\mu_m t})/(2\mu_m)$ (replacing $s_0^2$ by the averaged initial variance $\bar{s}_0^2 = d^{-1}\sum_{i=1}^d s_{0,i}^2$ during anisotropic pre-conditioning).
Whenever dimension $d \ge 2$, index $\alpha \in (0, 2)$, and coupling $c > 0$, Parseval's theorem gives $\|e^{sA^\top}\xi\|_2^\alpha = (\sum_{m=0}^{d-1} e^{-2\mu_m s}|\hat{\xi}_m|^2)^{\alpha/2}$, which is non-separable because $\alpha/2 \neq 1$ prevents additive mode splitting.
Inside Architecture~B under linear drift ($\gamma = 1$), setting the mean modal variance $\bar{v}(t) = d^{-1}\sum_{m=0}^{d-1}v_m(t)$ gives the inverse log-determinant $-\sum_{m=0}^{d-1}\log s_m$ (matching Proposition~\ref{prop:arch_invariants}) via
\begin{align*}
  c_{\mathrm{levy},m}(t) &= \frac{\lambda\big(1 - e^{-\alpha \mu_m t}\big)}{\alpha \mu_m}, &
  s_m &= \Pi_{[\sqrt{0.1}, \sqrt{10}]}\!\left(\sqrt{\frac{v_m(t)}{\bar{v}(t)}}\right), \\
  v_m(t) &= v_{\mathrm{gauss},m}(t) + \big(2 - 0.65(2-\alpha)_+\big)c_{\mathrm{levy},m}(t)^{2/\alpha}.
\end{align*}
For the nonlinear coupled Duffing flow ($\gamma = 3$), Fourier mode scaling is disabled. Setting the clamped stiffness $b_{\mathrm{c}} = \max(b, 0.25)$, effective diffusivity $D_{\mathrm{c}} = \max(D + 0.5\lambda, 0.05)$, and shifted linear rate $a_{\mathrm{eff}} = a - 0.5c$ yields the radial pre-conditioning scale
\begin{align*}
  v_{\mathrm{eq}} &= \max\!\left(0.02,\, \frac{\sqrt{a_{\mathrm{eff}}^2 + 2d b_{\mathrm{c}} D_{\mathrm{c}}} + a_{\mathrm{eff}}}{2d b_{\mathrm{c}}}\right), &
  r_{\mathrm{nl}} &= \max\!\big(0.25,\, 2d b_{\mathrm{c}} v_{\mathrm{eq}} - a_{\mathrm{eff}}\big), \\
  \mu_{\mathrm{phys}} &= e^{-r_{\mathrm{nl}} t} m_0, &
  \sigma_{\mathrm{phys}} &= \Big(e^{-2r_{\mathrm{nl}} t}s_0^2 + \big(1 - e^{-2r_{\mathrm{nl}} t}\big)v_{\mathrm{eq}}\Big)^{1/2},
\end{align*}
with $\bar{c}_{\mathrm{levy}}(t) = \lambda(1 - e^{-(2.5b_{\mathrm{c}}+1.2)t})/(\alpha b_{\mathrm{c}})$.
Across both linear ($\gamma = 1$) and nonlinear ($\gamma = 3$) Architecture~B flows, the time gate $w_t = 1 - e^{-2.5t}$ modulates the outer affine parameters and tail mixture weight via
\begin{align*}
  \mu_t &= \mu_{\mathrm{phys}} + 0.25\,w_t\tanh\eta_\mu, &
  \sigma_t &= \sigma_{\mathrm{phys}}\exp(0.35\,w_t\tanh\eta_\sigma), \\
  \pi_{\mathrm{raw}} &= \pi_{\mathrm{phys}}\exp(w_t \eta_{\pi,\mathrm{sc}}\tanh\xi_\pi), &
  \pi_{\mathrm{mix}} &= \pi_{\mathrm{raw}}\Big(1 + (\pi_{\mathrm{raw}}/0.95)^4\Big)^{-1/4}.
\end{align*}
Here $\pi_{\mathrm{phys}}$ divides $C_{d,\alpha}\bar{c}_{\mathrm{levy}}(t)$ by $[\Gamma((d+\nu_{\mathrm{df}})/2)\nu_{\mathrm{df}}^{\nu_{\mathrm{df}}/2} / (\Gamma(\nu_{\mathrm{df}}/2)\pi^{d/2})]\,\bar{\sigma}_t^{\nu_{\mathrm{df}}}$ using the geometric spread $\bar{\sigma}_t = (\prod_{i=1}^d \sigma_{t,i})^{1/d}$, with $\eta_{\pi,\mathrm{sc}} = 0.06$ for $\gamma = 1$ versus $0.65$ for $\gamma = 3$.
Every infinitesimal increment $e^{s A}\,\dd L_{t-s}^{(\alpha, \lambda)}$ maps the isotropic L\'evy density $\lambda C_{d,\alpha}\|y\|_2^{-(d+\alpha)}\,\dd y$ linearly via $y = e^{-s A} z$ with $|\det e^{-s A}| = e^{-s\,\mathrm{tr}(A)}$, while Gaussian and initial terms decay lighter than any power law. Therefore, linear OU solutions satisfy directional regular variation with exact asymptotic coefficient
\begin{equation}
  C_{\mathrm{true}}(\omega, t) = \lambda\,C_{d,\alpha}\int_0^t e^{-s\,\mathrm{tr}(A)}\,\big\|e^{-s A}\omega\big\|_2^{-(d+\alpha)}\,\dd s \qquad (\omega \in \mathbb{S}^{d-1}),
  \label{eq:true_dir_prefactor}
\end{equation}
which we evaluate to double precision via $64$-node Gauss--Legendre quadrature for Tables~\ref{tab:directional_tails} and~\ref{tab:reliability_merged}.

Finally, within the quadratic Huber regime $|w(x)\widehat{\mathcal{R}}_{\log}| \le \delta$, minimizing single-replicate squared noise adds conditional variance from MIS and finite-$R$ Rademacher trace estimation,
\[
  \E\big[\widehat{\mathcal{R}}_{\log}^2 \mid x, t\big]
  = \mathcal{R}_{\log}^2 + \mathrm{Var}\big(\widehat{G}_\varepsilon^{\mathrm{MIS}} \mid x, t\big) + \frac{D_{\mathrm{eff}}^2}{2R}\sum_{i \neq j}\big(\partial_{x_i x_j}^2 \ell\big)^2.
\]
Specifically, we pair two conditionally independent replicates: either two single-vector ($R = 1 + 1$) Rademacher and MIS draws for $\alpha$-stable flows, or twin MIS draws for Kou jumps with clipped $\tilde{r}_k = \delta\tanh(w(x)\mathcal{R}_{\log}^{(k)}/\delta)$ (weight $w(x) = (1 + 0.08 x^2)^{-1}$, threshold $\delta = 6.0$). The cross-product eliminates both variance biases via
\[
  \E\big[\tilde{r}_1^2 \mid x, t\big] = \E\big[\tilde{r}_1 \mid x, t\big]^2 + \mathrm{Var}(\tilde{r}_1 \mid x, t), \qquad
  \E\!\left[\frac{1}{2}\tilde{r}_1\tilde{r}_2 \,\middle|\, x, t\right] = \frac{1}{2}\E\big[\tilde{r}_1 \mid x, t\big]^2 \ge 0.
\]
Nonlinear $\tanh$ clipping retains a small $\mathcal{O}(\delta^{-2})$ skewness bias when Monte Carlo noise reaches $\delta$, which becomes negligible in the near-quadratic Huber regime $|w(x)\mathcal{R}_{\log}^{(k)}| \ll \delta$.

\section{Reproducibility and Experimental Configuration}
\label{sec:S4}
\label{app:repro}

This section documents the experimental mapping, network architectures, baselines, parameter domains, and runtime accounting.

\subsection{Experimental Mapping, Networks, and Hyperparameters}
\label{sec:S4_1}

Table~\ref{tab:exp_map} documents the internal identifier mapping (Benchmarks~0--4 and Experiments~1--6) used across hyperparameter tables and archived scripts alongside the problem-named subsections in Section~\ref{sec:experiments}. All models share matched random-seed and initialization protocols with widths $[80, 80]$ in 1D and $[64, 64]$ in higher dimensions (latent rank $r = 48$). Table~\ref{tab:hyperparams} lists the training schedules ($K$ time slices and $M$ collocation points per slice, with exponential moving average decay $0.985$ over the final two-thirds of PIDE epochs), and Table~\ref{tab:bench_specs} specifies the parameter domain bounds.
Parameter counts are $59{,}409$--$59{,}603$ for 1D SP-Levy-DeepONet (vs.\ $57{,}038$--$60{,}764$ for normalized baselines), $46{,}338$ for 2D SP-Levy-DeepONet, and $69{,}531$/$71{,}609$ for 4D/6D SP-Levy-Flow (matching Transition-CNF-ND and Fractional-KRnet-ND, compared with $72{,}268$/$74{,}346$ for Adaptive-t-Flow-ND).
One-dimensional normalized models enforce $t=0$ via density-weighted log-residual squared error, KL, and tail-band terms over $96$ Gauss--Legendre nodes on $[-6, 6]$ ($[-3.8, 3.8]$ when box-truncated; $\lambda_{\mathrm{IC}} = 20$, and $\lambda_{\mathrm{IC}} = 25$ for Kou SP-Levy-DeepONet), whereas 2D SP-Levy-DeepONet uses $48$-draw Gaussian-weighted log-residual squared error.
In 1D PIDE training, residual weights $w(x)$ apply $(1 + 0.05x^2)^{-1}$ (or $1$ with $\lambda > 0$) for OU and $(1 + 0.15x^2)^{-1}$ (or quartic in Gaussian rows) for Duffing, while coupled OU trains unweighted at $\delta = 5.0$.

\subsection{Baselines, Evaluation Ranges, and Runtime Accounting}
For baselines and ablations, Box-Truncated-Log normalizes on $128$ nodes on $[-4, 4]$, Soft-Penalty-DeepONet sets $\lambda_{\mathrm{pos}} = \lambda_{\mathrm{mass}} = 15$, and PAPS-GMD and SMM-Operator use $12$ components in 1D ($16$ in higher dimensions).
One-dimensional flows stack $8$ monotone hyperbolic-tangent blocks inverted via Newton--bisection plus $3$ Newton steps, versus $4$ masked affine blocks in $d \ge 2$.
Learned Student-$t$ degrees of freedom span $(1.08, 26.08)$ in 1D and Adaptive-t-Flow-ND versus $(1.15, 25.15)$ in SMM-Operator-ND.
Score baselines use $6$-node radial quadrature ($192$- and $256$-draw importance normalization for Score-PINN-ND and Levy-Score-ND), while Single-Instance-PINN* trains an $[80, 80, 80]$ trunk ($128$ nodes) for $250$ warmup and $360$ PIDE epochs.
In Table~\ref{tab:ablations}, Study~1 perturbs 1D OU biases under $(N_1, N_2) = (32, 48)$, while Study~2 trains 1D Duffing for $200$ warmup and $200$ PIDE epochs comparing $(8, 16)$ MIS against $16$ single-channel draws. Study~4 (Figure~\ref{fig:ablations}(d)) times epochs $16$--$90$ of a $3$-layer $[48, 48]$ flow at batch size $8$ and $(K, M) = (4, 24)$.
Tail relative $L^2$ evaluates $p_{\mathrm{ref}} \in [10^{-6}, 10^{-2}]$ in 1D ($[10^{-5}, 10^{-2}]$ for heavy initial data), $[10^{-5}, 2 \times 10^{-2}]$ in 4D/6D projections, and $\ge 30$-count MC shells in coupled Duffing.

Table~\ref{tab:multidim_merged} wall-clock timings use matched fixed-hardware schedules ($260$ flow epochs, batch size $10$; $200$ soft-penalty epochs, batch size $8$).
In Table~\ref{tab:ablations}, Study~4 compares 4D SP-Levy-Flow under single-replicate Huber ($R = 2$), single-replicate exact Hessian, and debiased twin ($R = 1 + 1$ at clip $\delta = 5.0$ over $260$ epochs with batch size $8$, slices $K = 3$, and points $M = 32$).
Score operators use $8{,}192$-draw Gaussian--Cauchy importance integration, while Soft-Penalty-DeepONet-ND uses $8{,}000$ box draws ($[-5, 5]^d$ in coupled OU and $[-4.5, 4.5]^d$ in coupled Duffing).
Across $100$ queries, branch evaluation and $\log Z_Q$ take $0.076$\,s ($0.76$\,ms/query), the $601$-node grid takes $0.163$\,s ($1.63$\,ms/grid; $0.239$\,s total), and joint evaluation takes $0.235$\,s ($2.35$\,ms/query vs.\ $0.618$\,s sequential). Total bistable Duffing runtime is $1{,}283.8$\,s sequential ($T_{\mathrm{train}} = 1{,}283.1$\,s; $1{,}283.3$\,s batched) vs.\ $26{,}004.8$\,s ($T_{\mathrm{retrain}} = 260.05$\,s) for Single-Instance-PINN*. Reported speedup factors use unrounded wall-clock measurements.

\begin{table}[width=\linewidth,pos=!htbp]
\centering
\caption{Roadmap linking the six experimental suites (Experiments~1--6) to the five underlying benchmark families (Benchmarks~0--4).}
\label{tab:exp_map}
\footnotesize
\setlength{\tabcolsep}{5.5pt}
\begin{adjustbox}{max width=\linewidth}
\begin{tabular}{llll}
\toprule
\relax Experiment & Benchmark & System & Primary Verification Role \\
\midrule
\relax Exp.~1 & Benchmark~0 & 1D $\alpha$-stable OU & Theorem~\ref{thm:mis} variance, held-out/OOD, sensor aliasing \\
\relax Exp.~2 & Benchmark~1 & 1D bistable Duffing & Proposition~\ref{prop:impossibility} failure modes, quartic CKM wings \\
\relax Exp.~3 & Benchmark~2 & 1D asymmetric Kou & Directional exponential wings, twin-MIS debiasing \\
\relax Exp.~4 & Benchmark~3 & 4D/6D coupled OU & Non-separable joint $\phi_{\mathrm{iso}}$, frozen-operator MAP \\
\relax Exp.~5 & Benchmark~4 & 2D/4D coupled Duffing & Multi-dimensional nonlinear double-well dynamics \\
\relax Exp.~6 & Benchmarks~3--4 & 4D shocks \& 6D transport & Tail-conditioned IS rare-event risk estimation \\
\bottomrule
\end{tabular}
\end{adjustbox}
\end{table}
\begin{table}[width=\linewidth,pos=!htbp]
  \centering
  \caption{Training hyperparameters and discretization settings across Benchmarks~0--3 (Benchmark~4 settings appear in the text).}
  \label{tab:hyperparams}
  \small
  \setlength{\tabcolsep}{5.0pt}
  \begin{adjustbox}{max width=\linewidth}
  \begin{tabular}{lcccc}
    \toprule
    \relax Setting & Benchmark 0 (1D OU) & Benchmark 1 (Duffing) & Benchmark 2 (Kou) & Benchmark 3 (4D/6D Flow) \\
    \midrule
    \relax Epochs / IC Warmup & 450 / 350 & 360 / 350 & 400 / 320 & 260 / -- \\
    \relax Batch / Coll. $(K, M)$ & 12 / (5, 32) & 12 / (5, 32) & 12 / (5, 32) & 10 / (4, 32) \\
    \relax MIS Samples $(N_1, N_2, \omega)$ & (12, 24, 0.5) & (12, 24, 0.5) & (24, 48, 0.5) & (12, 24, 0.5) \\
    \relax Width / Latent $r$ & [80, 80] / 48 & [80, 80] / 48 & [80, 80] / 48 & [64, 64] / 48 \\
    \relax Optimizer / Base LR & AdamW / $1.5 \times 10^{-3}$ & AdamW / $1.5 \times 10^{-3}$ & AdamW / $1.5 \times 10^{-3}$ & AdamW / $1.5 \times 10^{-3}$ \\
    \relax Cutoff $\varepsilon$ / Scale $\delta$ & 0.05 / 4.0 & 0.05 / 3.0 & -- / 6.0 & 0.05 / 5.0 \\
    \relax Grad Clip (Struct. / Soft) & 2.0 / 5.0 & 2.0 / 5.0 & 3.0 / 5.0 & 3.0 / 4.0 \\
    \relax Quadrature / EMA Decay & 336 GL / 0.985 & 336 GL / 0.985 & 336 GL / 0.985 & 4-layer Flow / 0.985 \\
    \bottomrule
  \end{tabular}
  \end{adjustbox}
\end{table}
\begin{table}[width=\linewidth,pos=!htbp]
\centering
\caption{Training domain specifications, initial-density parameterizations, and evaluation test regimes across Benchmarks~0--4.}
\label{tab:bench_specs}
\scriptsize
\renewcommand{\arraystretch}{1.0}
\setlength{\tabcolsep}{3.5pt}
\begin{adjustbox}{max width=\linewidth}
\begin{tabular}{ll>{\raggedright\arraybackslash}p{5.5cm}>{\raggedright\arraybackslash}p{7.6cm}}
\toprule
\relax Benchmark & $d / T$ & Training Parameter and Initial Density Ranges & Evaluation Regimes \\
\midrule
\relax 0: 1D Linear OU & $1 / 1.5$ & $a \in [-1.5, -0.5]$, $b = 0$, $D \in [0.10, 0.40]$, $\alpha \in [1.30, 2.00]$, $\lambda \in [0.00, 0.40]$ ($30\%$ limit $\alpha=2,\lambda=0$); $m = 64$ sensors on $[-5, 5]$, 50/50 uni/bimodal GMM ($w_1 \in [0.3, 0.7]$, $\mu_j \in [-0.8, 0.8]$, $\sigma_j \in [0.45, 0.85]$). & Six test tuples at $t \in \{0.5, 1.0, 1.5\}$: Gauss-1 $(-1.0, 0.30, 2.0, 0.0, 0.4, 0.55)$, Gauss-2 $(-0.7, 0.20, 2.0, 0.0, -0.5, 0.70)$, Levy-15A $(-1.0, 0.15, 1.5, 0.30, 0.0, 0.60)$, Levy-15B $(-0.8, 0.25, 1.5, 0.35, 0.6, 0.50)$, Levy-13 $(-1.1, 0.12, 1.35, 0.38, -0.4, 0.65)$, and Levy-18 $(-0.9, 0.35, 1.8, 0.20, 0.2, 0.80)$. \\
\midrule
\relax 1: 1D Bistable Duffing & $1 / 2.0$ & $a \in [-1.0, 1.0]$, $b \in [0.5, 2.0]$, $D \in [0.10, 0.50]$, $\alpha \in [1.30, 2.00]$, $\lambda \in [0.00, 0.50]$ ($30\%$ Gaussian limit); $m = 64$ sensors on $[-5, 5]$, 50/50 uni/bimodal GMM initial profiles. & Five test cases ($a, b, D, \alpha, \lambda, m_0, s_0$) at $t \in \{0.5, 1.0, 2.0\}$: Case~A $(1.0, 1.0, 0.25, 2.0, 0.0, 0.0, 0.60)$, Case~B $(1.0, 1.0, 0.15, 1.5, 0.30, 0.0, 0.60)$, Case~C $(-0.5, 1.5, 0.15, 1.35, 0.40, 0.4, 0.55)$, Case~D $(0.8, 1.2, 0.20, 1.6, 0.25, -0.5, 0.50)$, and Case~E $(0.4, 0.7, 0.18, 1.4, 0.35, 0.2, 0.70)$. \\
\midrule
\relax 2: 1D Asymmetric Kou & $1 / 1.5$ & $a \in [-1.5, -0.6]$, $D \in [0.08, 0.30]$, $\lambda \in [0.0, 1.0]$ ($25\%$ limit $\lambda=0$), $p_{\mathrm{up}} \in [0.20, 0.80]$, $\eta_+, \eta_- \in [2.0, 4.5]$; $m = 64$ sensors on $[-5, 5]$, 50/50 uni/bimodal GMM. & Five scenarios ($a, D, \lambda, p_{\mathrm{up}}, \eta_+, \eta_-, m_0, s_0$) at $t \in \{0.5, 1.0, 1.5\}$: Kou-A $(-1.0, 0.12, 0.85, 0.78, 2.2, 4.2, 0.0, 0.55)$, Kou-B $(-0.9, 0.12, 0.85, 0.22, 4.2, 2.1, 0.0, 0.55)$, Kou-C $(-1.1, 0.15, 0.70, 0.50, 2.4, 2.4, 0.0, 0.60)$, Kou-D $(-0.8, 0.18, 0.65, 0.70, 2.5, 3.8, -0.5, 0.50)$, and Kou-E $(-1.0, 0.22, 0.0, 0.50, 3.0, 3.0, 0.3, 0.60)$. \\
\midrule
\relax 3: Coupled Ring OU & $4, 6 / 1.5$ & $a \in [0.70, 1.50]$, $c \in [0.20, 0.80]$, $b = 0$, $D \in [0.10, 0.30]$, $\alpha \in [1.35, 1.95]$, $\lambda \in [0.10, 0.45]$; Gaussian $p_0 = \mathcal{N}(m_0, \mathrm{diag}(s_0^2))$ with $m_{0,i} \in [-0.5, 0.5]$ and $s_{0,i} \in [0.45, 0.75]$. & Four test cases ($a, c, D, \alpha, \lambda, \text{scale}, s_0$) with $m_0 = \mathrm{scale}\cdot m_{\mathrm{base}}$ ($m_{\mathrm{base}} = [0.25, -0.20, 0.15, -0.10, 0.20, -0.15]$) at $t \in \{0.5, 1.0, 1.5\}$: HD-A $(1.10, 0.55, 0.18, 1.55, 0.30, 1.0, 0.55)$, HD-B $(0.85, 0.70, 0.14, 1.45, 0.38, -1.2, 0.50)$, HD-C $(1.35, 0.25, 0.25, 1.75, 0.22, 1.3, 0.65)$, and HD-D $(1.00, 0.45, 0.20, 1.92, 0.15, 0.0, 0.60)$. Inverse initializations $(a,c,\alpha)$: $(0.80,0.28,1.88)$, $(1.25,0.35,1.80)$, $(0.90,0.60,1.42)$, $(1.30,0.25,1.50)$. \\
\midrule
\relax 4: Coupled Duffing & $2, 4 / 1.5$ & $a \in [-0.40, 0.70]$, $c \in [0.15, 0.65]$, $b \in [0.40, 0.90]$, $D \in [0.10, 0.25]$, $\alpha \in [1.40, 1.92]$, $\lambda \in [0.12, 0.42]$; 2D $16\times 16$ sensors on $[-4, 4]^2$, $m_{0,i} \in [-0.35, 0.35]$, $s_{0,i} \in [0.45, 0.70]$. & Four test cases ($a, c, b, D, \alpha, \lambda, m_{\mathrm{sc}}, s_0$) at $t \in \{0.75, 1.5\}$ with alternation vector $[1, -0.7, \dots]$: NL-1 $(0.45, 0.35, 0.65, 0.16, 1.50, 0.30, 0.25, 0.55)$, NL-2 $(0.55, 0.25, 0.75, 0.18, 1.70, 0.22, -0.20, 0.50)$, NL-3 $(-0.25, 0.45, 0.55, 0.14, 1.45, 0.35, 0.15, 0.60)$, and NL-4 $(0.20, 0.50, 0.80, 0.20, 1.85, 0.18, 0.0, 0.55)$. \\
\bottomrule
\end{tabular}
\end{adjustbox}
\end{table}

\section{Numerical Verification}
\label{sec:S5}

The Theorem~\ref{thm:mis} audit runs $2{,}500$ replicates across $18$ log-spaced radii $|x| \in [0.5, 12]$ for $(\alpha, \lambda, \varepsilon) = (1.5, 0.3, 0.05)$ and $(N_1, N_2, \omega) = (64, 64, 0.5)$ against a $384$-node composite Gauss--Legendre integral on $[-1200, 1200] \setminus [x - \varepsilon, x + \varepsilon]$. Dual-Defensive MIS reduces Duffing ($\kappa = 3.5$) and OU ($\kappa = 1.5$) estimator variance by up to $24{,}089\times$.
Across budgets $N_{\min} = N_1 = N_2 \in \{8, 16, 32, 64, 128\}$ at $x \in \{2, 6, 12\}$, the $2{,}500$-replicate $\mathrm{CV}^2$ drops monotonically from $(8.92, 2.83, 1.06) \times 10^{-3}$ to $(2.90, 1.00, 0.51) \times 10^{-4}$ in OU (log--log slopes $(-1.2338, -1.2093, -1.1018)$ with $R^2 \ge 0.9955$) and from $(8.74, 2.20, 1.20) \times 10^{-3}$ to $(3.07, 1.18, 0.71) \times 10^{-4}$ in Duffing (slopes $(-1.2074, -1.0506, -1.0321)$ with $R^2 \ge 0.9982$). Channel~1 stratification accelerates core convergence, while far-tail probes match the theoretical slope $-1$.
Grid refinement confirms both Fourier OU convergence ($1{,}080$ to $4{,}320$ nodes, $\mathrm{TV}$ shift $6.19 \times 10^{-9}$) and Crank--Nicolson Duffing convergence (expanding $[-20, 20]$ with $N_x = 801$ nodes and $\Delta t = 0.004$ to $[-30, 30]$ with $N_x = 1{,}601$ nodes and $\Delta t = 0.001$; $\mathrm{TV}$ shift $1.59 \times 10^{-3}$).

In $d \ge 2$, reversible flows report double-precision round-trip error $\max\|T(T^{-1}(x)) - x\|_\infty$ over $256$ draws ($^\dagger$ in tables), whereas mixtures integrate closed-form projections over $960$ ($12 \times 80$) pullback nodes ($\ell_s = 3.5$).
Independent $32{,}768$-draw Gaussian--Student-$t$ IS on high-dimensional Case~A confirms that $|\int_{\R^d}\hat{p}\,\dd x - 1|$ agrees with zero within MC SE ($1.62 \times 10^{-2} \pm 3.14 \times 10^{-2}$ in 4D; $1.33 \times 10^{-2} \pm 5.74 \times 10^{-2}$ in 6D).
Tables~\ref{tab:quad_taylor_audit}--\ref{tab:quad_2d} verify Gauss--Legendre mass accuracy, Gaussian recovery, polar quadrature convergence ($1.79 \times 10^{-4}$ maximum discrepancy at $1{,}344$ polar nodes, dropping to $1.95 \times 10^{-7}$ at $3{,}024$ and $8.81 \times 10^{-12}$ at $10{,}752$), and the small-jump scaling slope $2.492$ vs.\ $2.500$ (Eq.~\eqref{eq:taylor_rem}).

The held-out residual audit ($t = 1.0$, Table~\ref{tab:pide_residual_audit}) reports: (i)~$\mathcal{R}_{\log}$, (ii)~$\mathcal{R}_{\mathrm{norm}} = |\mathcal{R}_{\log}|/(10^{-6} + \sum_j |\mathcal{T}_j|)$ over PIDE terms $\mathcal{T}_j$, (iii)~$E_{\mathrm{PIDE},p} = (\int_{\R^d} \hat{p}|\mathcal{R}_{\log}|^2\,\dd x)^{1/2}$, and (iv)~$E_{\mathrm{rel\text{-}PIDE},p} = E_{\mathrm{PIDE},p} / (\int_{\R^d} \hat{p}\,(10^{-6} + \sum_j |\mathcal{T}_j|)^2\,\dd x)^{1/2}$. Quadratures use $192$-node Gauss--Legendre rules in 1D and $256$ flow draws in 4D on unseen tuples across 1D OU, 1D Duffing, 1D Kou ($[-30, 30]$ deterministic jump quadrature), and 4D OU (autodiff Laplacians, $(128, 128)$ MIS). System-wide residuals remain low on 1D OU, Kou, and 4D OU, whereas stiff 1D Duffing peaks inside the barrier core and decays in the cubic tail (Table~\ref{tab:pide_residual_audit}).

\begin{table}[width=\linewidth,pos=!htbp]
\centering
\caption{Unit-ball Gauss--Legendre mass convergence across node counts (left) and small-jump Taylor approximation error at $\alpha = 1.5$ (right).}
\label{tab:quad_taylor_audit}
\begin{minipage}[t]{0.48\linewidth}
\centering
\small
\setlength{\tabcolsep}{4.5pt}
\begin{tabular}[t]{rccc}
\toprule
\multicolumn{4}{c}{(a) Quadrature Mass Violation} \\
\cmidrule(lr){1-4}
\relax $Q$ & 1D OU $\downarrow$ & 1D Duffing $\downarrow$ & Gauss.\ Env.\ $\downarrow$ \\
\midrule
\relax 168 & 5.20e-10 & 6.95e-07 & 2.29e-14 \\
\relax 336 & 8.36e-11 & 3.58e-13 & 5.93e-15 \\
\relax 672 & 1.32e-11 & 7.77e-15 & 6.12e-15 \\
\relax 1344 & 2.05e-12 & 9.55e-15 & 5.90e-15 \\
\relax 2688 & 3.15e-13 & 1.67e-14 & 6.09e-15 \\
\bottomrule
\end{tabular}
\end{minipage}\hfill
\begin{minipage}[t]{0.49\linewidth}
\centering
\small
\setlength{\tabcolsep}{4.5pt}
\begin{tabular}[t]{cccc}
\toprule
\multicolumn{4}{c}{(b) Small-Jump Taylor Error ($\alpha = 1.5$)} \\
\cmidrule(lr){1-4}
\relax $\varepsilon$ & Exact $\mathcal{I}_{\nu,\le\varepsilon}[p]$ & Abs.\ Err.\ $\downarrow$ & Rel.\ Err.\ $\downarrow$ \\
\midrule
\relax 0.005 & 7.1872e-03 & 1.37e-08 & 1.91e-06 \\
\relax 0.010 & 1.0164e-02 & 7.75e-08 & 7.62e-06 \\
\relax 0.020 & 1.4375e-02 & 4.38e-07 & 3.05e-05 \\
\relax 0.050 & 2.2732e-02 & 4.32e-06 & 1.90e-04 \\
\relax 0.100 & 3.2166e-02 & 2.43e-05 & 7.55e-04 \\
\relax 0.200 & 4.5590e-02 & 1.34e-04 & 2.94e-03 \\
\bottomrule
\end{tabular}
\end{minipage}
\end{table}
\begin{table}[width=\linewidth,pos=!htbp]
\centering
\caption{2D polar Gauss--Legendre unit-ball mass convergence on Benchmark~4 relative to $Q_{\mathrm{ref}} = 21{,}504$.}
\label{tab:quad_2d}
\footnotesize
\setlength{\tabcolsep}{6.0pt}
\begin{tabular}{cccc}
\toprule
\relax Grid $(N_r \times N_\theta)$ & Total Nodes $Q$ & Max $|Z_{\mathrm{ref}}/Z_Q - 1|$ $\downarrow$ & Mean $|Z_{\mathrm{ref}}/Z_Q - 1|$ $\downarrow$ \\
\midrule
\relax $28 \times 24$ & 672 & 1.86e-03 & 7.45e-04 \\
\relax $42 \times 32$ & 1,344 & 1.79e-04 & 8.24e-05 \\
\relax $63 \times 48$ & 3,024 & 1.95e-07 & 1.11e-07 \\
\relax $84 \times 64$ & 5,376 & 1.71e-09 & 1.03e-09 \\
\relax $112 \times 96$ & 10,752 & 8.81e-12 & 2.48e-12 \\
\bottomrule
\end{tabular}
\end{table}
\begin{table}[width=\linewidth,pos=!htbp]
\centering
\caption{Independent held-out PIDE residual audit (zone residuals alongside system-wide density-weighted $E_{\mathrm{PIDE},p}$ and $E_{\mathrm{rel\text{-}PIDE},p}$) at $t = 1.0$.}
\label{tab:pide_residual_audit}
\footnotesize
\setlength{\tabcolsep}{4.0pt}
\begin{adjustbox}{max width=\linewidth}
\begin{tabular}{llccccccc}
\toprule
\relax System & Zone & Radius Range & $\mathrm{RMSE}(\mathcal{R}_{\log})$ & $Q_{50}(|\mathcal{R}_{\log}|)$ & $Q_{50}(\mathcal{R}_{\mathrm{norm}})$ & $Q_{95}(\mathcal{R}_{\mathrm{norm}})$ & $E_{\mathrm{PIDE},p}$ & $E_{\mathrm{rel\text{-}PIDE},p}$ \\
\midrule
\relax \multirow{3}{*}{1D OU} & Core & $|x| \le 1.5$ & 0.353 & 0.144 & 0.033 & 0.078 & \multirow{3}{*}{0.211} & \multirow{3}{*}{0.049} \\
\relax  & Transition & $1.5 < |x| \le 4.5$ & 0.462 & 0.294 & 0.040 & 0.103 &  &  \\
\relax  & Extreme tail & $4.5 < |x| \le 12.0$ & 0.322 & 0.335 & 0.053 & 0.054 &  &  \\
\midrule
\relax \multirow{3}{*}{1D Duffing} & Core & $|x| \le 1.5$ & 1.816 & 0.649 & 0.241 & 0.610 & \multirow{3}{*}{1.344} & \multirow{3}{*}{0.176} \\
\relax  & Transition & $1.5 < |x| \le 3.5$ & 5.784 & 5.913 & 0.115 & 0.320 &  &  \\
\relax  & Extreme tail & $3.5 < |x| \le 10.0$ & 5.419 & 4.679 & 0.013 & 0.056 &  &  \\
\midrule
\relax \multirow{3}{*}{1D Kou} & Core & $|x| \le 1.5$ & 0.114 & 0.086 & 0.017 & 0.068 & \multirow{3}{*}{0.110} & \multirow{3}{*}{0.031} \\
\relax  & Transition & $1.5 < |x| \le 3.5$ & 0.267 & 0.179 & 0.012 & 0.029 &  &  \\
\relax  & Extreme tail & $3.5 < |x| \le 8.0$ & 1.357 & 1.026 & 0.035 & 0.043 &  &  \\
\midrule
\relax \multirow{3}{*}{4D Coupled OU} & Core & $\|x\|_2 \le 2.5$ & 1.537 & 0.734 & 0.040 & 0.123 & \multirow{3}{*}{0.965} & \multirow{3}{*}{0.050} \\
\relax  & Transition & $2.5 < \|x\|_2 \le 6.0$ & 1.095 & 0.645 & 0.031 & 0.105 &  &  \\
\relax  & Extreme tail & $6.0 < \|x\|_2 \le 14.0$ & 0.919 & 0.253 & 0.014 & 0.094 &  &  \\
\bottomrule
\end{tabular}
\end{adjustbox}
\end{table}

\section{Extended Benchmark Results}
\label{sec:S6}

\subsection{Held-Out Generalization, Sensor Aliasing, and Parameter Extrapolation}
\label{sec:S6_1}

Quantitative results for the three linear OU auxiliary checks appear in Table~\ref{tab:aux_checks}. The heavy-initial test fixes $(\beta_0, \alpha, s_0, a, D, \lambda) = (1.20, 1.60, 0.60, -1.0, 0.20, 0.30)$ across $t \in \{0.5, 1.0, 1.5\}$. Nonlinear least squares on the $64$ sensors in $[-5, 5]$ fits a symmetric three-component Gaussian mixture $p_0^{(1)}$ with weights $(0.325, 0.465, 0.210)$ and spreads $(0.392, 0.970, 3.987)$ (maximum sensor discrepancy $5.40 \times 10^{-3}$, relative $L^2$ error $1.64\%$). Table~\ref{tab:aux_checks} compares unconditioned and Remark~\ref{rem:ic_tail} $\beta_0$-conditioned errors against exact Fourier superpositions.
Initial-condition consistency $E_{\mathrm{IC}} = \max_\Phi \mathrm{TV}(\hat{p}(\cdot, 0; \Phi), p_0)$ on the $601$-node $[-12, 12]$ grid is $0.0136$ (OU), $0.0316$ (Duffing), and $0.0882$ across unseen bimodal/skewed mixtures ($w_1 \in \{0.35, 0.50, 0.68\}$), while Architecture~B $t = 0$ exactness over $2{,}048$ Gaussian draws gives $\max |\log \hat{p}(\cdot, 0) - \log p_0| \le 2.86 \times 10^{-6}$ on 4D OU, 6D OU, and 4D Duffing.

Strictly OOD extrapolation tests the frozen linear OU operator at $(m_0, s_0, D) = (0.0, 0.60, 0.20)$ over $t \in \{0.5, 1.0, 1.5\}$ across three held-out regimes: $\alpha = 1.20$ (with $(a, \lambda) = (-1.0, 0.30)$ and $\mathrm{KL} = 0.0027$), $\lambda = 0.55$ (with $(a, \alpha) = (-1.0, 1.50)$ and $\mathrm{KL} = 0.0093$), and $a = -1.80$ (with $(\alpha, \lambda) = (1.50, 0.30)$ and $\mathrm{KL} = 0.0068$). Across all three regimes, the operator maintains mass violation $\le 4.28 \times 10^{-10}$, zero negativity, $\mathrm{TV} \in [0.0282, 0.0529]$, tail relative $L^2$ error in $[0.1601, 0.2475]$, and exponent error $0.068\text{--}0.114$.

\begin{table}[width=\linewidth,pos=!htbp]
\centering
\caption{Quantitative outcomes of the three Benchmark~0 auxiliary checks on 24 unseen OU test cases, three-seed retraining repeatability, and heavy-tailed initial conditions.}
\label{tab:aux_checks}
\footnotesize
\setlength{\tabcolsep}{3.8pt}
\begin{adjustbox}{max width=\linewidth}
\begin{tabular}{llccccc}
\toprule
\relax Check & Variant / Seed & Mass Viol.\ $\downarrow$ & TV $\downarrow$ & KL $\downarrow$ & Tail Rel-$L^2$ $\downarrow$ & $|\hat{\kappa}-\kappa|$ $\downarrow$ \\
\midrule
\relax Unseen 24-Case OU & SP-Levy-DeepONet & 6.74e-12 & 0.0231 & 0.0044 & 0.1581 & 0.053 \\
\relax (Held-Out) & Adaptive-t-Flow & 1.70e-16$^\dagger$ & 0.0608 & 0.0192 & 14.6257 & 0.684 \\
\relax  & SMM-Operator & 1.67e-10 & 0.0594 & 0.0231 & 103.2589 & 1.798 \\
\relax  & Levy-Score-Operator & 2.31e-10 & 0.0983 & 0.0363 & 48.3141 & 0.481 \\
\relax  & Fractional-KRnet & 2.18e-14$^\dagger$ & 0.1123 & 0.0795 & 1520.0643 & 0.483 \\
\relax  & Transition-CNF & 9.87e-17$^\dagger$ & 0.3720 & 0.4425 & 4003.2479 & 27.503 \\
\midrule
\relax Seed Repeatability & Seeds 42, 142, 242 & 1.56e-11${\pm}$3.49e-13 & 0.0196${\pm}$0.0007 & 0.0026${\pm}$0.0003 & 0.1459${\pm}$0.0129 & 0.098${\pm}$0.029 \\
\midrule
\relax Heavy Initial Data & Initial-Aware ($\min(\beta_0, \alpha)$) & 1.08e-09 & 0.0387 & 0.0063 & 0.2168 & 0.047 \\
\relax ($\beta_0 = 1.20 < \alpha = 1.60$) & Fixed-CKM ($\kappa = \alpha$) & 2.44e-12 & 0.0687 & 0.0399 & 0.6965 & 0.358 \\
\bottomrule
\end{tabular}
\end{adjustbox}
\par\vspace{2pt}{\footnotesize $^\dagger$Double-precision flow bijection round-trip error $\max\|T(T^{-1}(x)) - x\|_\infty$ (exact analytical unit mass).}
\end{table}

\subsection{Extended Bistable Duffing Comparisons and Amortization}
\label{sec:S6_2}

\begin{figure}[pos=!htbp]
  \centering
  \includegraphics[width=\linewidth]{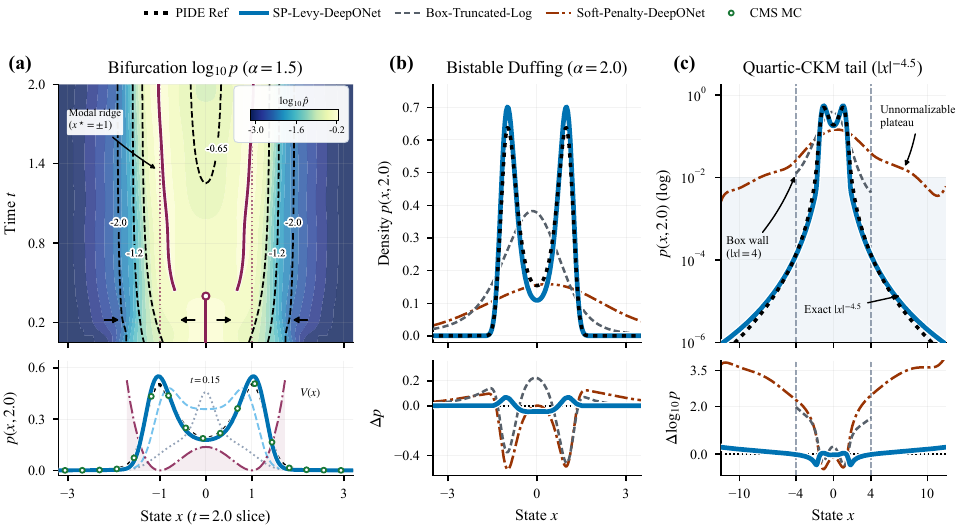}
  \caption{Bistable Duffing comparison: (a)~L\'evy bifurcation contours, modal ridges, and $V(x)$ cross-section, (b)~Gaussian regime ($\alpha = 2.0$), and (c)~quartic-CKM wings.}
  \label{fig:bench1_m1}
\end{figure}

Table~\ref{tab:milestone1_duffing} and Figure~\ref{fig:bench1_m1} isolate the three-way comparison against soft-constrained and box-truncated DeepONet baselines across both Gaussian diffusion ($\alpha = 2.0$) and heavy-tailed L\'evy jumps ($\alpha = 1.5$).
To quantify lifecycle cost across $N_q$ parameter configurations, we separate per-configuration overhead $T_{\mathrm{config}}$ (branch mapping and unit-ball normalization $Z_Q$ in Architecture~A) from grid evaluation $T_{\mathrm{spatial}}(M)$. The total runtimes and break-even query count $N_q^*$ then satisfy
\begin{align}
  T_{\mathrm{SP}}(N_q) &= T_{\mathrm{train}} + N_q\big(T_{\mathrm{config}} + T_{\mathrm{spatial}}(M)\big), &
  T_{\mathrm{single}}(N_q) &= N_q\,T_{\mathrm{retrain}}, \nonumber \\
  N_q^* &= \left\lceil \frac{T_{\mathrm{train}}}{T_{\mathrm{retrain}} - T_{\mathrm{config}} - T_{\mathrm{spatial}}(M)} \right\rceil. &&
  \label{eq:amortized_runtime}
\end{align}
Under the measured bistable Duffing timings (Section~\ref{sec:S4}), Eq.~\eqref{eq:amortized_runtime} gives a break-even threshold of $N_q^* = 5$ configurations against per-instance retraining.

\begin{table}[width=\linewidth,pos=!htbp]
\centering
\caption{Comparison with soft-penalty and box-truncated DeepONet baselines on the parametric 1D nonlinear Duffing PIDE.}
\label{tab:milestone1_duffing}
\small
\setlength{\tabcolsep}{5.0pt}
\begin{adjustbox}{max width=\linewidth}
\begin{tabular}{lccccccc}
\toprule
\relax Method & Mass Viol.\ $\downarrow$ & Neg.\ (\%) $\downarrow$ & TV $\downarrow$ & KL $\downarrow$ & $W_1$ $\downarrow$ & Tail Rel-$L^2$ $\downarrow$ & $|\hat{\kappa}-\kappa|$ $\downarrow$ \\
\midrule
\relax SP-Levy-DeepONet & 4.06e-14 & 0.00 & 0.0869 & 0.0335 & 0.0879 & 0.352 & 0.017 \\
\relax Box-Truncated-Log & 8.10e-08 & 0.00 & 0.2578 & 0.2473 & 0.3317 & 2876.045 & -- \\
\relax Soft-Penalty-DeepONet & 1.23e+02 & 0.09 & 0.4823 & 0.6905 & 1.6678 & 6107.425 & 1.822 \\
\bottomrule
\end{tabular}
\end{adjustbox}
\end{table}

\subsection{Asymmetric Jump Diagnostics}
\label{sec:S6_3}

Single-replicate Kou baselines use $\lambda_{\mathrm{IC}} = 20$ over $350$ epochs ($300$ warmup) with $(12, 24, 0.5)$ MIS draws and $\delta = 4.0$ against $5 \times 10^5$-path MC. Twin-replicate debiased training suppresses residual variance bias in the asymmetric Kou log-PIDE objective (Section~\ref{app:circulant_twin}); it lowers core TV and KL errors while maintaining matched right- and left-skewed exponential tail recovery in Table~\ref{tab:benchmark2_kou}.

\subsection{Inverse Parameter Identification}
\label{sec:S6_4}

Frozen 4D inverse calibration minimizes negative log-likelihood from $2{,}000$ independent state snapshots per slice ($t \in \{0.5, 1.0, 1.5\}$) over $150$ Adam steps (step $0.06$) in $(a, c, \alpha) \in [0.70, 1.50] \times [0.20, 0.80] \times [1.35, 1.98]$ (Case~A truth $(1.10, 0.55, 1.55)$; extending the $\alpha$ search ceiling slightly beyond the $1.95$ training upper bound in Table~\ref{tab:bench_specs}). Full per-method errors appear in Table~\ref{tab:inverse_4d}.
At $\hat{\theta} = (1.0787, 0.6131, 1.4920)$, the double-precision observed Fisher Hessian gives eigenvalues $(8{,}486.9, 2{,}354.1, 1{,}279.3)$ (condition number $6.63$; finite-difference relative error $2.75 \times 10^{-9}$), SEs $(0.0236, 0.0209, 0.0181)$, and inverse correlations $(\rho_{ac}, \rho_{a\alpha}, \rho_{c\alpha}) = (-0.547, 0.299, 0.224)$. Across $N_{\mathrm{snap}} \in \{500, 1{,}000, 2{,}000\}$ per slice, condition numbers equal $(6.72, 6.58, 6.63)$ while SEs shrink from $(0.0478, 0.0419, 0.0374)$ through $(0.0336, 0.0298, 0.0258)$ to $(0.0236, 0.0209, 0.0181)$ with log--log slopes $(-0.508, -0.499, -0.524)$.

\begin{table}[width=\linewidth,pos=!htbp]
\centering
\caption{Frozen-operator 4D maximum a posteriori parameter recovery across four Benchmark~3 test regimes.}
\label{tab:inverse_4d}
\small
\setlength{\tabcolsep}{5.5pt}
\begin{adjustbox}{max width=\linewidth}
\begin{tabular}{lcccccc}
\toprule
\relax Method & $\bar{e}_a \downarrow$ & $\bar{e}_c \downarrow$ & $\bar{e}_\alpha \downarrow$ & Total $L^1 \downarrow$ & Case~A $(\hat{a}, \hat{c}, \hat{\alpha})$ & Time/Case (s) \\
\midrule
\relax SP-Levy-Flow & 0.0600 & 0.0610 & 0.0615 & 0.1826 & (1.079, 0.613, 1.492) & 18.69 \\
\relax Levy-Score-ND & 0.3359 & 0.2702 & 0.0416 & 0.6476 & (0.709, 0.395, 1.536) & 30.86 \\
\relax Adaptive-t-Flow-ND & 0.1645 & 0.0446 & 0.0636 & 0.2727 & (1.228, 0.588, 1.454) & 14.63 \\
\relax SMM-Operator-ND & 0.4025 & 0.2924 & 0.2960 & 0.9909 & (1.462, 0.771, 1.974) & 18.57 \\
\relax Fractional-KRnet-ND & 0.1929 & 0.1373 & 0.1101 & 0.4404 & (1.265, 0.638, 1.393) & 8.42 \\
\relax Transition-CNF-ND & 0.2716 & 0.4263 & 0.2904 & 0.9882 & (0.704, 0.203, 1.970) & 12.98 \\
\bottomrule
\end{tabular}
\end{adjustbox}
\end{table}

\subsection{Multidimensional and Directional Diagnostics}
\label{sec:S6_5}

For coupled OU and coupled Duffing evaluations, $\mathrm{SW}_1$ ($64$ rays; $32$ in 2D) and $\mathrm{CF\text{-}RMSE}$ ($256$ wavevectors) use $8{,}192$ draws against $2 \times 10^5$-path Kanter MC (separable-modal reference errors $0.0333$ in 4D, $0.0440$ in 6D).
In Table~\ref{tab:directional_tails}, estimated directional OU coefficients $\hat{C}_k = r_{\mathrm{ref}}^{d+\alpha}\hat{p}(r_{\mathrm{ref}}\omega_k, 1)$ ($r_{\mathrm{ref}} = 65$) match Eq.~\eqref{eq:true_dir_prefactor} across $12$ coupled OU rays.
For coupled Duffing, 2D SP-Levy-DeepONet ($46{,}338$ weights, $1{,}344$ polar nodes, $160$ warmup and $180$ PIDE epochs) and 4-layer 4D SP-Levy-Flow ($69{,}531$ weights, $200$ epochs) train under AdamW (learning rate $1.5 \times 10^{-3}$), batch size $8$, and collocation budget $(K, M) = (4, 26)$. Both models use MIS draws $(N_1, N_2, \omega) = (10, 20, 0.5)$, cutoff $\varepsilon = 0.05$, and radial Huber weight $(1 + 0.08\|x\|_2^2 + 0.004\|x\|_2^4)^{-1/2}$ at $\delta = 4.0$, evaluated against $2.5 \times 10^5$-path tamed-Euler Kanter Monte Carlo ($\Delta t = 0.008$).

\section{Rare-Event Theory and Algorithms}
\label{sec:S7}

\subsection{Proof of Corollary~\ref{cor:mean_excess}}
\label{sec:S7_1}

Because Proposition~\ref{prop:arch_invariants}(ii) ensures both pointwise convergence $r^{d+\kappa}\hat{p}(r\omega, t; \Phi) \to C_t(\omega; \Phi)$ on $\mathbb{S}^{d-1}$ and the uniform large-radius envelope $0 < C_{\min} \le r^{d+\kappa}\hat{p}(r\omega, t; \Phi) \le C_{\max} < \infty$, the dominated convergence theorem over $\mathbb{S}^{d-1}$ gives $r^{\kappa + 1} f_R(r) = \int_{\mathbb{S}^{d-1}} r^{d+\kappa}\hat{p}(r\omega, t; \Phi)\,\dd \sigma(\omega) \to C_R \in (0, \infty)$.
Integrating $f_R(s)$ over $s \ge r$ via Karamata's theorem (valid for $\kappa > 1$) yields
\begin{align*}
  P(R \ge r) &\sim \frac{C_R}{\kappa}\,r^{-\kappa}, \\
  \int_r^\infty (s - r) f_R(s)\,\dd s &= \int_r^\infty P(R \ge s)\,\dd s \sim \frac{C_R}{\kappa(\kappa - 1)}\,r^{1-\kappa}.
\end{align*}
Dividing the integrated excess by $P(R \ge r)$ cancels $C_R$ and gives $\E[R - r \mid R \ge r] \sim r / (\kappa - 1)$.

\subsection{Proof of Corollary~\ref{cor:angular_moments}}
\label{sec:S7_2}

Measurability and dominated convergence over Borel subsets of $\mathbb{S}^{d-1}$ establish~(i), while Potter's regular-variation bounds yield~(ii).
\begin{enumerate}
  \item[(i)] Integrating $r^{d-1}\hat{p}(r\omega, t; \Phi)$ over $\omega \in B$ against the uniform envelope $C_{\min} \le r^{d+\kappa}\hat{p}(r\omega, t; \Phi) \le C_{\max}$ via the dominated convergence theorem yields the sector radial density $f_{R,B}(r) \sim r^{-(\kappa+1)}\int_B C_t(\omega; \Phi)\,\dd\sigma(\omega)$. Applying Karamata's theorem on $s \ge r$ gives the joint excursion tail in Eq.~\eqref{eq:angular_excursion_law}, and dividing by $P(R \ge r) \sim (C_R/\kappa) r^{-\kappa}$ establishes the limiting threshold-invariant angular measure.
  \item[(ii)] Substituting $u = r s$ rewrites the $q$-th conditional excess moment as
  \[
    \E\big[(R - r)^q \mid R \ge r\big]
    = \int_0^\infty q u^{q-1}\,\frac{P(R \ge r + u)}{P(R \ge r)}\,\dd u
    = r^q \int_0^\infty q s^{q-1}\,\frac{P(R \ge r(1 + s))}{P(R \ge r)}\,\dd s.
  \]
  Fix $\epsilon_0 \in (0, \kappa - q)$. By Potter's theorem for the regularly varying survival probability $P(R \ge r) \sim (C_R/\kappa)r^{-\kappa}$, the ratio is bounded uniformly on $s > 0$ for sufficiently large $r$ by $(1 + \epsilon_0)(1 + s)^{-(\kappa - \epsilon_0)}$. Because $\int_0^\infty q s^{q-1}(1 + s)^{-(\kappa - \epsilon_0)}\,\dd s < \infty$ whenever $0 < q < \kappa - \epsilon_0$, the dominated convergence theorem permits replacing the ratio by $(1 + s)^{-\kappa}$ to obtain the Euler Beta integral $q B(q, \kappa - q) = \Gamma(q+1)\Gamma(\kappa - q)/\Gamma(\kappa)$ in Eq.~\eqref{eq:higher_excess_moments}. At $q = 2$ ($\kappa > 2$), subtracting $(r/(\kappa - 1))^2$ from $2r^2 / ((\kappa - 1)(\kappa - 2))$ yields $\kappa\,r^2 / ((\kappa - 1)^2(\kappa - 2))$.
\end{enumerate}

\subsection{Proof of Corollary~\ref{cor:star_shaped_reliability}}
\label{sec:S7_3}

Because $g(r\omega) \ge u$ if and only if $r \ge u\,h(\omega)$, polar integration with $r = u s$ gives
\[
  u^\kappa P(\mathcal{A}_u \cap \{\Omega_X \in B\}) = \int_B \int_{h(\omega)}^\infty s^{-(\kappa + 1)} \big[(u s)^{d+\kappa}\hat{p}(u s \omega, t; \Phi)\big]\,\dd s\,\dd\sigma(\omega).
\]
For sufficiently large $u$, the scaled density satisfies $(u s)^{d+\kappa}\hat{p}(u s \omega, t; \Phi) \le C_{\max} < \infty$ uniformly on $\omega \in \mathbb{S}^{d-1}$ and $s \ge h_{\min}$ by Proposition~\ref{prop:arch_invariants}(ii), while $\int_{\mathbb{S}^{d-1}}\int_{h(\omega)}^\infty s^{-(\kappa+1)}\,\dd s\,\dd\sigma(\omega) \le \kappa^{-1}|\mathbb{S}^{d-1}| h_{\min}^{-\kappa} < \infty$. Applying the dominated convergence theorem yields $u^\kappa P(\mathcal{A}_u \cap \{\Omega_X \in B\}) \to \kappa^{-1}\int_B C_t(\omega; \Phi)\,h(\omega)^{-\kappa}\,\dd\sigma(\omega)$, which establishes both identities in Eq.~\eqref{eq:star_shaped_reliability} (taking $B = \mathbb{S}^{d-1}$ for $P(\mathcal{A}_u)$).

Next, because $u \mapsto P(g(X_t) \ge u)$ is regularly varying with index $-\kappa$, Potter's bounds and dominated convergence applied to $u^{-1}\E[g(X_t) - u \mid g(X_t) \ge u] = \int_0^\infty \big(P(\mathcal{A}_{u(1+s)})/P(\mathcal{A}_u)\big)\,\dd s$ give $\E[g(X_t) - u \mid g(X_t) \ge u] \sim u / (\kappa - 1)$. Substituting $h(\omega) = (\omega^\top Q \omega)^{-1/2}$ into Eq.~\eqref{eq:star_shaped_reliability} yields Eq.~\eqref{eq:quadratic_reliability}.

\subsection{Proof of Proposition~\ref{prop:bounded_is}}
\label{sec:S7_4}

Property~(i) follows directly from proposal domination and change of measure, after which variance bounding and Bernstein's inequality yield~(ii).
\begin{enumerate}
  \item[(i)] Because $q_{\mathrm{shell}}(z) \ge 0$ and $p_Z(z) > 0$ everywhere on $\R^d$, we have $q_{\mathrm{tail}}(z) \ge \eta_{\mathrm{def}} p_Z(z) > 0$, so $0 < w(z) = p_Z(z) / q_{\mathrm{tail}}(z) \le \eta_{\mathrm{def}}^{-1}$. Substituting this bound into the change of measure yields $\E_{q_{\mathrm{tail}}}[w(Z)^2] = \int_{\R^d} w(z) p_Z(z)\,\dd z \le \eta_{\mathrm{def}}^{-1} \int_{\R^d} p_Z(z)\,\dd z = \eta_{\mathrm{def}}^{-1}$.
  \item[(ii)] By bijectivity of $X_i = T_{\psi(\Phi, t)}(Z_i)$, the weighted indicator $Y_i := w_i \mathbf{1}_{\mathcal{A}}(X_i)$ has mean $\E_{q_{\mathrm{tail}}}[Y_i] = P(\mathcal{A})$ and second moment $\E_{q_{\mathrm{tail}}}[Y_i^2] = \int_{T^{-1}(\mathcal{A})} w(z) p_Z(z)\,\dd z \le \eta_{\mathrm{def}}^{-1} P(\mathcal{A})$; dividing $\mathrm{Var}(Y_i) \le \E[Y_i^2]$ by $N_{\mathrm{gen}}$ gives $\mathrm{Var}[\hat{P}(\mathcal{A})] \le P(\mathcal{A})/(\eta_{\mathrm{def}} N_{\mathrm{gen}})$. Because $0 \le Y_i \le \eta_{\mathrm{def}}^{-1}$ and $0 \le P(\mathcal{A}) \le 1 < \eta_{\mathrm{def}}^{-1}$, the centered summands obey $|Y_i - P(\mathcal{A})| \le \eta_{\mathrm{def}}^{-1}$ everywhere with $\mathrm{Var}(Y_i) \le P(\mathcal{A})/\eta_{\mathrm{def}}$. Applying Bernstein's inequality directly yields Eq.~\eqref{eq:bernstein_is}; setting $u = \delta\,P(\mathcal{A})$ simplifies the exponent to $N_{\mathrm{gen}}\eta_{\mathrm{def}}\delta^2 P(\mathcal{A}) / (2(1 + \delta/3))$, which bounds the failure probability below $\epsilon$ whenever Eq.~\eqref{eq:sample_complexity_is} holds.
\end{enumerate}

\subsection{Frozen-Operator Density Evaluation and Rare-Event Sampling}
\label{sec:S7_5}

Algorithm~\ref{alg:inference_rare} details both frozen-operator density evaluation and tail-conditioned rare-event estimation from weighted draws $\{X_i, w_i\}_{i=1}^{N_{\mathrm{gen}}}$.
For generative rare-event estimation, the cutoff $r_0 = \max(0.5, (0.78 r_{\min} - \|\mu_t\|_2)/\bar{\sigma}_t)$ and survival $S_t(r_0) = 1 - I_{b_0}(d/2, \nu_{\mathrm{df}}/2)$ ($b_0 = r_0^2/(\nu_{\mathrm{df}} + r_0^2)$) invert $B \sim \mathrm{Beta}(d/2, \nu_{\mathrm{df}}/2)$ on $[1 - S_t(r_0), 1]$ into shell draws $\rho = (\nu_{\mathrm{df}} B / (1 - B))^{1/2}$ under $\eta_{\mathrm{def}} = 0.05$ with $p_Z$ (incomplete Gamma for Gaussian Transition-CNF-ND).

\begin{algorithm}[!htbp]
\caption{Frozen-operator density evaluation and tail-conditioned rare-event sampling.}
\label{alg:inference_rare}
\small
\begin{list}{}{\setlength{\leftmargin}{4.4em}\setlength{\labelwidth}{4.0em}\setlength{\labelsep}{0.4em}\setlength{\itemsep}{3pt}\setlength{\topsep}{3pt}\renewcommand{\makelabel}[1]{#1\hfill}}
  \item[Input:] Trained operator parameters $\vartheta$, physical configuration $(\Phi, t)$, spatial coordinates $\{x_m\}_{m=1}^M$, rare-event threshold $r_{\mathrm{thr}}$, angular sector $B \subseteq \mathbb{S}^{d-1}$, defensive fraction $\eta_{\mathrm{def}} \in (0, 1)$, and draw count $N_{\mathrm{gen}}$.
  \item[Mode~A:] Density evaluation. For $d \le 3$ (Architecture~A), evaluate the branch vector once, compute the unit-ball normalization $\log Z_Q(t; \Phi)$ via Eq.~\eqref{eq:exact_z}, and reuse it across all $\{x_m\}_{m=1}^M$ to obtain $\hat{p}(x_m, t; \Phi) = \exp\big(\tilde{s}(x_m, t; \Phi) - \log Z_Q(t; \Phi)\big)$. For $d \ge 4$ (Architecture~B), invert Eq.~\eqref{eq:coupling_block} at each $x_m$ and evaluate the normalized log-density directly via Eq.~\eqref{eq:flow_log_prob}.
  \item[Mode~B:] Tail-conditioned rare-event sampling (Architecture~B). Map $r_{\mathrm{thr}}$ and base scale to cutoff $r_0$ and survival $S_t(r_0)$, invert the incomplete Beta distribution on $[1 - S_t(r_0), 1]$ with uniform spherical directions to draw shell radii $\rho \ge r_0$, blend with a defensive share $\eta_{\mathrm{def}}$ from Eq.~\eqref{eq:mixture_base} to form the normalized proposal $q_{\mathrm{tail}}(z)$, push latent draws forward via $X_i = T_{\psi(\Phi, t)}(Z_i)$, and assign Jacobian-free weights $w_i = p_Z(Z_i) / q_{\mathrm{tail}}(Z_i)$ by Eq.~\eqref{eq:jacobian_cancel}.
  \item[Output:] Normalized density values $\{\hat{p}(x_m, t; \Phi)\}_{m=1}^M$ (Mode~A); or over the exceeding index set $\mathcal{A} = \{i : \|X_i\|_2 \ge r_{\mathrm{thr}}\text{ and } X_i/\|X_i\|_2 \in B\}$ (Mode~B), weighted exceedance $\hat{P}(\mathcal{A}) = N_{\mathrm{gen}}^{-1}\sum_{i=1}^{N_{\mathrm{gen}}} w_i \mathbf{1}_{\mathcal{A}}(i)$, conditional severity $\widehat{\mathrm{Excess}}(\mathcal{A}) = \sum_{i \in \mathcal{A}} w_i(\|X_i\|_2 - r_{\mathrm{thr}})/\sum_{i \in \mathcal{A}} w_i$, and $\mathrm{ESS}_{\mathrm{tail}} = \big(\sum_{i \in \mathcal{A}} w_i\big)^2 / \sum_{i \in \mathcal{A}} w_i^2$.
\end{list}
\end{algorithm}

\section{Extended Reliability and Uncertainty Diagnostics}
\label{sec:S8}

Rare-event statistics in Section~\ref{subsec:rare_events} average $30$ independent replications ($N_{\mathrm{gen}} = 16{,}384$ draws, with global weight $\mathrm{ESS}$ equal to $825.8$ in 4D and $828.3$ in 6D), with $95\%$ CIs ($\pm 1.96\,\mathrm{SD}/\sqrt{30}$) describing replication means and $\mathrm{RSE}$ measuring single-run variability against binomial probability and stratified mean-excess SEs. Table~\ref{tab:rare_event_uq} summarizes the replication exceedance CIs, $\mathrm{RSE}$, tail effective sample size $\mathrm{ESS}_{\mathrm{tail}}$, dimensionless ratios ($\chi$ and $\chi_{1.25}$), and heavy-tail $m$-out-of-$n$ bootstrap diagnostics (with $m = \operatorname{round}(n^{2/3})$ over $2{,}000$ resamples at rate $n^{1-1/\kappa}$); these intervals show wider dispersion in conditional severity at more extreme thresholds. Against these IS estimates, $2 \times 10^6$-path Monte Carlo produces $7.69 \times 10^{-3} \pm 1.21 \times 10^{-4}$ and $2.33 \times 10^{-4} \pm 2.11 \times 10^{-5}$ ($\mathrm{RSE} = 4.64\%$) on 6D OU. At $r_{\mathrm{thr}} = 13.00$ on 4D Duffing, it records $2.45 \times 10^{-5} \pm 6.86 \times 10^{-6}$ ($49$ hits, $\mathrm{SE} = 3.50 \times 10^{-6}$ with $\mathrm{RSE} = 14.3\%$, and excess $2.36 \pm 0.41$ with $\mathrm{SE} = 0.21$, whereas $10^5$-path MC gives $3$ hits and $\mathrm{RSE} = 57.7\%$), where Strang $\Delta t = 0.005$ imposes $R_{\max} = (b\Delta t)^{-1/2} = 17.54$ vs.\ $24.81$ at $\Delta t = 0.0025$. Under outer collocation $r \in [5, 16]$ ($200$ epochs, vs.\ the $6$-layer baseline of $86{,}537$ weights) with $r \in \{3.50, 5.50, 8.50\}$ held out, estimated exceedance decreases from $P = 1.33 \times 10^{-2}$ at $r = 2.20$ to $5.90 \times 10^{-4}$ at $r = 5.50$ (excess $2.17 \pm 0.02$ vs.\ MC $2.06 \pm 0.16$) and $1.27 \times 10^{-4}$ at $r = 8.50$ (excess $3.35 \pm 0.06$ vs.\ MC $2.95 \pm 0.40$). Over these outer thresholds, $\chi(r) \in [0.975, 0.998]$ across $r \in \{3.50, 5.50, 8.50, 13.00\}$ and $\chi_2(r) \in [1.01, 1.05]$ across $r \in \{5.50, 8.50, 13.00\}$ (full replication rows in Table~\ref{tab:rare_event_uq}).

Reference 4D Duffing statistics (Table~\ref{tab:rare_events}) use Strang splitting with exact cubic half-steps (evaluating $\Delta t / 2$ via $X \mapsto X(1 + b\Delta t\|X\|_2^2)^{-1/2}$) around exponential--Kanter steps ($\Delta t = 0.005$ over $2 \times 10^6$ paths). Under $\Delta t = 0.0025$ refinement ($2 \times 10^6$ paths, eight workers, $204.7$\,s), $R_{\max}$ rises from $17.541$ to $24.807$ (observed $24.553$), with $(4{,}525, 865, 191, 52)$ hits and excesses $(1.353 \pm 0.030, 2.252 \pm 0.103, 3.684 \pm 0.271, 4.275 \pm 0.471)\,\mathrm{SE}$ across $r_{\mathrm{thr}} \in \{3.50, 5.50, 8.50, 13.00\}$.

For 4D directional risk (Table~\ref{tab:reliability_merged}, Panel~A, with $\kappa = 1.55$, eigenmode rates $\mu_0 = a = 1.10$ and $\mu_2 = a + 2c = 2.20$, and antipodally symmetric $45^\circ$ double cones $B_j = \{\omega \in \mathbb{S}^3 : |\langle \omega, v_j \rangle| \ge 1/\sqrt{2}\}$ of normalized uniform measure $1/2 - 1/\pi = 0.1817$ on $\mathbb{S}^3$), Corollary~\ref{cor:angular_moments} is evaluated numerically over $262{,}144$ directions. The comparison spans $30$ IS replications ($N_{\mathrm{gen}} = 16{,}384$, giving $95\%$ CIs of $\pm 7.06 \times 10^{-6}$ and $\pm 3.57 \times 10^{-6}$ at $r = 10$, and $\pm 3.00 \times 10^{-6}$ and $\pm 1.74 \times 10^{-6}$ at $r = 25$) and $2 \times 10^6$-path Kanter MC (with $\Delta t = 0.005$ in $91.0$\,s on eight workers, recording $7{,}737$ and $1{,}914$ hits).
For quadratic risk (Table~\ref{tab:reliability_merged}, Panel~B), $Q_{\mathrm{sync}} = U\operatorname{diag}(2, 1, 1/2, 1)U^\top$ and $Q_{\mathrm{alt}} = U\operatorname{diag}(1/2, 1, 2, 1)U^\top$ in the circulant eigenbasis $U$ use shell cutoff $u / \sqrt{2}$ and $262{,}144$ spherical draws. We compare $30$ IS replications ($3.08$\,s total, with $95\%$ CIs of $\pm 6.97 \times 10^{-6}$ and $\pm 4.22 \times 10^{-6}$ at $u = 10$, and $\pm 3.81 \times 10^{-6}$ and $\pm 2.21 \times 10^{-6}$ at $u = 25$) against $2 \times 10^6$-path Kanter MC ($100.7$\,s, recording $9{,}157$ and $7{,}676$ hits at $u = 10$, and $2{,}136$ and $1{,}799$ hits at $u = 25$). Double-precision autodiff log-risk sensitivities at $u = 10$ agree with common-random-number central differences ($h = 10^{-3}$) to maximum discrepancy $3.7 \times 10^{-6}$. They match Corollary~\ref{cor:star_shaped_reliability} ($h = 10^{-4}$) on $\|X_t\|_2 \ge 10$ ($-0.502, -0.401, -4.002$ vs.\ $-0.493, -0.367, -4.042$), and separate $\partial_c\log P = -0.272$ vs.\ $-0.246$ ($Q_{\mathrm{sync}}$) from $-0.540$ vs.\ $-0.496$ ($Q_{\mathrm{alt}}$).

\begin{table}[width=\linewidth,pos=!htbp]
\centering
\caption{Replication exceedance uncertainty and heavy-tail conditional-severity bootstrap diagnostics across 30 runs ($N_{\mathrm{gen}} = 16{,}384$ draws per run).}
\label{tab:rare_event_uq}
\footnotesize
\setlength{\tabcolsep}{4.0pt}
\begin{adjustbox}{max width=\linewidth}
\begin{tabular}{llcccc}
\toprule
\relax System / Configuration & $r_{\mathrm{thr}}$ & $\hat{P}(\mathcal{A}) \pm 95\%\text{ CI}$ & $\mathrm{RSE}$ & $\mathrm{ESS}_{\mathrm{tail}}$ & Severity / Ratio Diagnostic \\
\midrule
\multicolumn{6}{l}{Panel A: 30-replication exceedance CIs, single-run RSE, and dimensionless severity ratios} \\
\midrule
\relax 6D OU ($\kappa = 1.55$) & 8.00 & $7.75 \times 10^{-3} \pm 8.09 \times 10^{-6}$ & 0.29\% & 10,645 & $\chi = 0.981$, $\chi_{1.25} = 0.915$ \\
\relax 6D OU ($\kappa = 1.55$) & 75.00 & $2.39 \times 10^{-4} \pm 1.06 \times 10^{-6}$ & 1.23\% & 329 & $\chi = 0.960$, $\chi_{1.25} = 0.841$ \\
\relax 4D Duffing, 4-layer ($\kappa = 3.5$) & 3.50 & $3.79 \times 10^{-3} \pm 3.33 \times 10^{-6}$ & 0.25\% & 7,573 & --- \\
\relax 4D Duffing, 4-layer ($\kappa = 3.5$) & 13.00 & $3.58 \times 10^{-5} \pm 2.73 \times 10^{-7}$ & 2.13\% & 71.4 & excess $5.11 \pm 0.10$ \\
\relax 4D Duffing, 6-layer ($\kappa = 3.5$) & 13.00 & $3.59 \times 10^{-5} \pm 2.48 \times 10^{-7}$ & 1.93\% & --- & excess $5.10 \pm 0.10$ \\
\relax 4D Duffing, outer-colloc.\ 4-layer & 3.50 & $2.87 \times 10^{-3} \pm 2.69 \times 10^{-6}$ & --- & --- & $\chi \in [0.975, 0.998]$ (all $r$) \\
\relax 4D Duffing, outer-colloc.\ 4-layer & 13.00 & $2.85 \times 10^{-5} \pm 2.00 \times 10^{-7}$ & 1.96\% & 70.5 & excess $5.13 \pm 0.09$ \\
\bottomrule
\end{tabular}
\end{adjustbox}
\par\vspace{5pt}
\begin{adjustbox}{max width=\linewidth}
\begin{tabular}{lcccccc}
\toprule
\relax Threshold & Mean & Median & IQR & 5th--95th & 2.5th--97.5th & $m$-out-of-$n$ Bootstrap ($2{,}000$ resamples) \\
\midrule
\multicolumn{7}{l}{Panel B: 6D OU ($\kappa = 1.55$) conditional-severity quantiles and heavy-tail bootstrap ($m = \operatorname{round}(n^{2/3})$, rate $n^{1-1/\kappa}$)} \\
\midrule
\relax $r_{\mathrm{thr}} = 8.00$ & 14.27 & 14.05 & $[13.96, 14.23]$ & $[13.85, 15.02]$ & $[13.85, 15.82]$ & $[11.26, 15.43]$ ($m = 485$, $n = 10{,}673$ hits) \\
\relax $r_{\mathrm{thr}} = 75.00$ & 130.9 & 124.7 & $[121.0, 129.1]$ & $[117.7, 155.2]$ & $[117.1, 180.1]$ & $[59.0, 159.3]$ ($m = 48$, $n = 333$ hits) \\
\bottomrule
\end{tabular}
\end{adjustbox}
\par\vspace{2pt}{\footnotesize Five-threshold outer-collocation excess is $5.07 \pm 0.27$; $\chi_2(r) \in [1.01, 1.05]$ across $r \in \{5.50, 8.50, 13.00\}$.}
\end{table}

\FloatBarrier
\setlength{\bibsep}{0pt}
\AtBeginEnvironment{thebibliography}{\small\raggedright\setlength{\itemsep}{0pt}\setlength{\parskip}{0pt}}
\bibliographystyle{elsarticle-num}
\bibliography{references}

\end{document}